\documentclass[11pt]{article}

\usepackage[final]{acl}

\usepackage{times}
\usepackage{latexsym}

\usepackage[T1]{fontenc}

\usepackage[utf8]{inputenc}

\usepackage[nopatch=footnote]{microtype}

\usepackage{inconsolata}

\usepackage{graphicx}

\usepackage{setspace}
\usepackage{tabularray}

\usepackage{todonotes}

\usepackage{amsmath}
\usepackage{dsfont}

\usepackage{subcaption}

\usepackage{float}

\usepackage{booktabs}
\usepackage{makecell}
\usepackage{multirow}
\usepackage{colortbl}
\usepackage{tabularx}
\usepackage{hhline}
\usepackage{xcolor}
\definecolor{darkgreen}{rgb}{0.0, 0.6, 0.0}
\definecolor{darkred}{rgb}{0.52, 0.0, 0.0}

\newcommand{\midrightarrow}{\scalebox{0.75}[1]{$\longrightarrow$}}
\newcommand{\subtleup}{\mathrel{\rotatebox[origin=c]{20}{$\midrightarrow$}}}
\newcommand{\subtledown}{\mathrel{\rotatebox[origin=c]{-20}{$\midrightarrow$}}}

\usepackage{twemojis}

\newcommand{\benchmark}[2]{\makecell[c]{\textbf{#1} \\ \citep{#2}}}
\newcommand{\multiline}[1]{\makecell[c]{#1}}

\usepackage{linguex}

\makeatletter
\DeclareRobustCommand*{\escapeus}[1]{%
	\begingroup\@activeus\scantokens{#1\endinput}\endgroup}
\begingroup\lccode`\~=`\_\relax
\lowercase{\endgroup\def\@activeus{\catcode`\_=\active \let~\_}}
\makeatother

\usepackage{silence}
\usepackage{arydshln}

\title{Measuring and Improving Linguistic Competence in Minority Languages:\\ A Case Study for Basque}

\author{
  \textbf{Jon F. Apaolaza}\textsuperscript{1} \quad
  \textbf{Izaskun Aldezabal}\textsuperscript{1} \quad
  \textbf{Inigo Lopez-Gazpio}\textsuperscript{1} \\
  \textbf{Eneko Agirre}\textsuperscript{1} \quad
  \textbf{Mikel Artetxe}\textsuperscript{1,2} \\
  \textsuperscript{1}HiTZ Center - Ixa, University of the Basque Country (EHU) \quad
  \textsuperscript{2}Reka AI \\
  \texttt{\{jonfelix.apaolaza,izaskun.aldezabal,inigo.lopez,} \\
  \texttt{e.agirre,mikel.artetxe\}@ehu.eus}
}

\begin{document}
\maketitle

\begin{abstract}
	The linguistic competence of LLMs can significantly affect minority-language communities like Basque. Unlike with major languages, frequent non-standard usage can contaminate training data and compromise standard methods for building benchmarks of these capabilities. In this paper, we introduce the Basque Acceptability Test (BAT), a high-quality linguistic competence benchmark derived from official proficiency resources, alongside robust methods to assess the generative linguistic competence of both base and instruction-tuned models. Our experiments reveal that instruction post-training generally degrades this competence, and we thus propose a continued pre-training approach using high-quality data to enhance it. Furthermore, we find that general-purpose benchmark performance is not a reliable proxy for generative linguistic competence, that generative and discriminative competencies capture distinct aspects of model behavior, and that reasoning improves discriminative competence, mainly for proprietary models.\footnote{Code and data available at \url{https://github.com/Jonapa/basque_linguistic_competence}}
\end{abstract}

	

\section{Introduction}

Given the widespread use of LLMs, their linguistic competence (or lack thereof) can have a high impact in the respective language community. This is especially relevant for minority languages
for two reasons: on the one hand, the fluency of commercial LLMs is not guaranteed, and on the other, the sociolinguistic health of minority languages tends to be weaker.  
For instance, Basque is a minority language in a diglossic situation
, with Spanish\footnote{Or French, depending on the region.} dominating multiple domains~\citep{gobierno_vasco2024}, causing frequent occurrences of code-switching~\citep{heredia-etal-2025-euskanolds}  and incorrect calques~\citep{5eccf68529995207b7dbd865} that affect the quality of written formal texts. In addition, the relatively late standardization of Basque has allowed non-standard forms to persist widely throughout the speaking community. 
The aforementioned phenomena pose a challenge for training fluent and linguistically competent LLMs for such languages because, unlike in major languages, non-standard uses might be more frequent than their standard and preferred counterparts. For instance, although the standard preferred form for \emph{smoke column} in Basque is \emph{ke adarra}, the calque from Spanish \emph{ke kolumna} is more widely used (see Appendix~\ref{appendix:calques} for more examples).
The aim of this paper is to analyze the phenomena empirically and to explore training techniques to ameliorate those issues.

\begin{figure}[t]
    \centering
	\includegraphics[width=0.85\columnwidth]{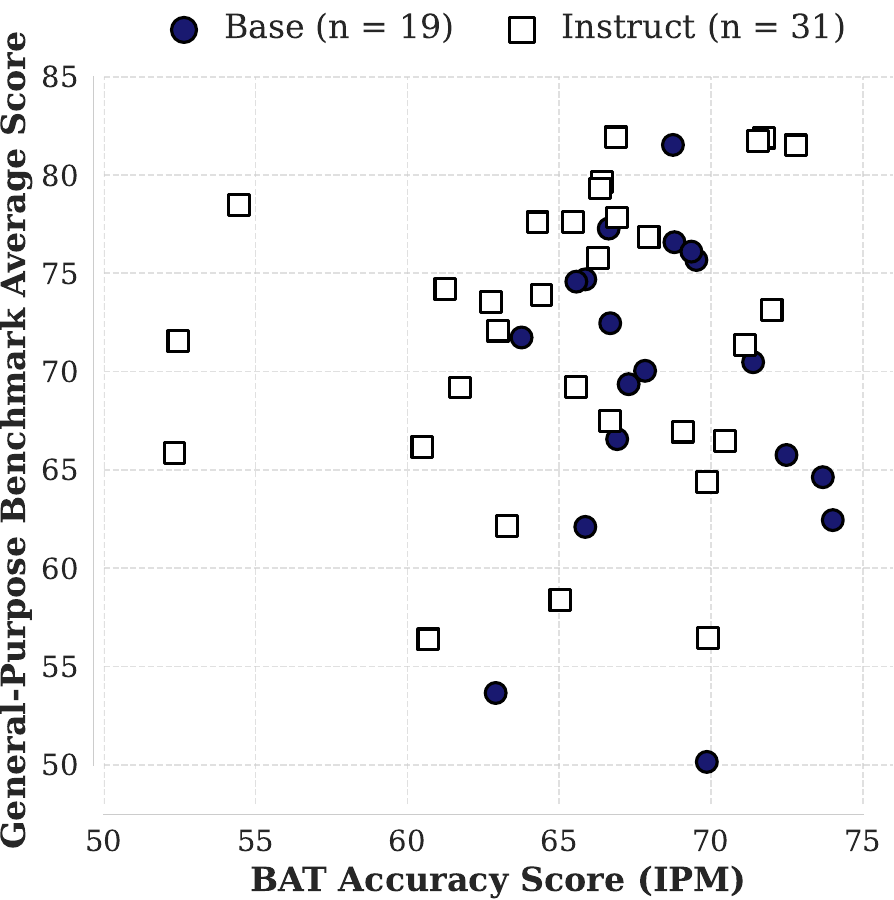}
	\caption{\textbf{RQ4.} IPM performance of $50$ LLMs on our BAT linguistic competence dataset vs.\ their average performance on $10$ general-purpose Basque benchmarks. The Pearson correlation is near zero and not statistically significant ($\mathbf{r = .055}$, $p = .71$), indicating that \textbf{general-purpose benchmarks are poor predictors of linguistic competence}.}
	\label{fig:BAT-standard}
\end{figure}

The evaluation of linguistic competence is often confused with overall performance in popular benchmarks. For instance, localised versions of Belebele, MMLU or ARC are often used \citep{baucells-etal-2025-iberobench, corral-etal-2025-pipeline}. Unfortunately, in the case of Basque, performance on such general-purpose benchmarks shows no evidence of a relationship with linguistic competence (see Figure~\ref{fig:BAT-standard}).  

It is thus necessary to measure linguistic competence separately. Manual evaluation would be the preferred method but the process is very costly, and thus a popular alternative is automated evaluation based on acceptability datasets, mostly based on minimal pairs~\citep{linzen-etal-2016-assessing, lau2017grammaticality}. Those datasets include correct/incorrect sentence pairs that differ by a single targeted linguistic feature, where the incorrect pair is often generated by manipulating the sentence according to the linguistic feature~\citep{warstadt-etal-2020-blimp-benchmark}. As those datasets tend to gather straightforward grammatical errors, where the most probable 
variant attested in the training corpus is the correct 
one, they are not useful for our purposes. We thus introduce the Basque Acceptability Test set (BAT), a novel minimal pair dataset of 762 meticulously curated instances from official resources aimed at proficient Basque speakers. BAT comprises naturally occurring and challenging errors such as common calques and non-standard uses.

While linguistic competence datasets can be used to evaluate whether LLMs are able to \emph{discriminate} competent text, we rather focus on evaluating which forms LLMs are more likely to produce. The existing literature proposes a set of techniques to apply LLMs on those benchmarks \citep{graichen-etal-2026-grammar}, with a complex interplay between  the effectiveness of the technique, the type of competence measured, and whether the technique can be applied to \texttt{Base} LLMs or \texttt{Instruct} LLMs. In this paper we shed light on this complex interplay, and propose a set of techniques which are effective and enable head-to-head comparison among the \textit{generative} competence of \texttt{Base} and \texttt{Instruct} LLMs. 

Based on BAT, we explore and answer a number of research questions, with the following contributions:
(i) A challenging linguistic competence dataset (BAT) accompanied by effective competence measuring methods.
(ii) Evidence showing that post-training can deteriorate \textit{generative} linguistic competence, and a quality-focused continued pre-training method to improve base/instructed LLMs.
(iii) An analysis of the suitability regarding general-purpose benchmarks to measure \textit{generative} linguistic competence, the interplay between \textit{discriminative} and \textit{generative} competence, and the effect of reasoning, which helps proprietary models substantially but open models only modestly.

\begin{figure*}[ht]
	\centering
	\includegraphics[height=11cm, width=0.9\textwidth]{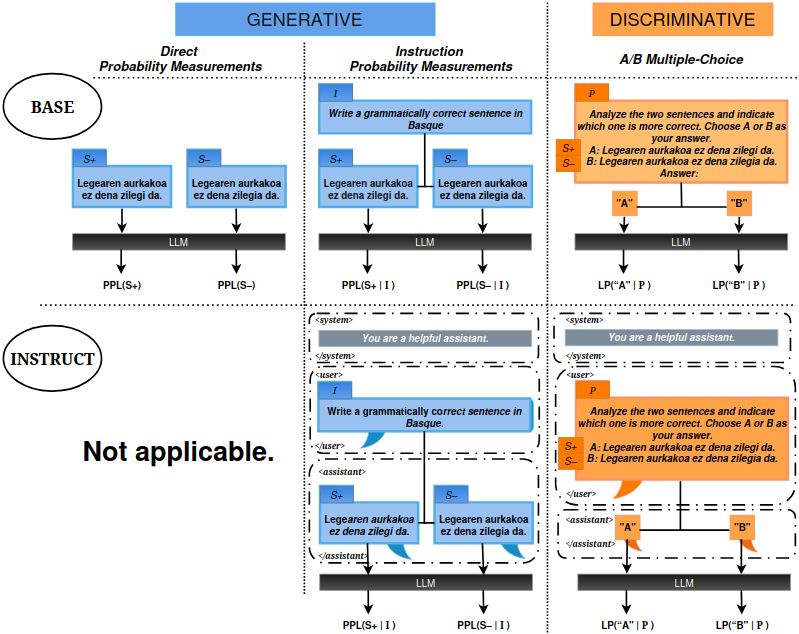}
	\caption{Methods evaluated for extracting acceptability judgments from \texttt{Base} and \texttt{Instruct} LLMs. \textbf{\textit{Direct Probability Measurements}} and \textbf{\textit{Instruction Probability Measurements}} (left and center columns) compare the perplexity (PPL) of correct ($S^+$) and incorrect ($S^-$) sentences, either without or with an instruction ($I$), respectively. The \textbf{\textit{A/B Multiple-Choice}} method (right column) uses the log-probability (LP) of the answer label (i.e. A vs. B) given an explicit prompt ($P$). Example sentences are provided in Basque.}
	\label{fig:judgment_method}
\end{figure*} 

\section{Basque Acceptability Test set (BAT)}
BAT introduces a novel minimal pair dataset for Basque common errors. Extending beyond basic grammar, syntactic structures and early second language learner errors, it incorporates linguistically incorrect calques and common style errors that frequently confuse proficient Basque speakers. By compiling sentences from official linguistic question-answering services and linguistic reference books, BAT ensures data validity, quality and relevance to judge the linguistic competence of LLMs in the formal register. These are the sources of the minimal pairs:

\paragraph{\href{https://www.ehu.eus/ehg/kalkoak/}{Linguistic Calques Observatory}} (\textit{Kalkoen Behatokia}). Funded by the University of the Basque Country (EHU) and the Basque Broadcasting Corporation (EITB), this project provides an application containing  examples of linguistic calques adopted from other languages into Basque, primarily Spanish. These examples encompass semantic, morphosyntactic, lexical, and syntactic incorrect calques. 

\paragraph{\href{https://www.ehu.eus/eu/web/euskara/hizkuntza-baliabideak/upv/ehuren-kontsultaguneak/ehulku}{EHULKU}} 
promotes the accurate and appropriate use of the Basque language at EHU by addressing language-related challenges across academic programs and services. 

\paragraph{\href{https://www.euskaltzaindia.eus/}{Euskaltzaindia} and \href{https://www.euskaltzaindia.eus/index.php?option=com_jagonet&task=home&Itemid=a716&lang=eu}{JAGONET}.} Euskaltzaindia is the official academic institution for the Basque language, providing essential resources such as general recommendations and the JAGONET question-answering service. They aim at the accurate and appropriate use of standard Basque by establishing linguistic guidelines and resolving questions from the wider public. 

The sources already provide erroneous example sentences together with their corrections, so we extracted these pairs directly, and an expert senior linguist reviewed the data to verify its validity. Instances that were not suitable for the minimal-pair adaptation were excluded, yielding a final curated dataset of $762$ minimal pairs. Of these, $744$ ($97.6\%$) were retained unchanged from the sources, while $18$ ($2.4\%$) were manually adapted to the minimal-pair format. Further details regarding the extraction, curation, and adaptation processes are provided in Appendix~\ref{appendix:dataset_curation}.

\section{Methodology}
\subsection{Language Models} 

We evaluate both multilingual and Basque-centric transformer-based open-weight LLMs~\citep{NIPS2017_3f5ee243}. Our analysis encompasses pre-trained \texttt{Base} models as well as their \texttt{Instruct} versions. 
All models are accessed via the Hugging Face platform~\citep{wolf-etal-2020-transformers} and executed using \texttt{torch.bfloat16} precision with thinking/reasoning mode disabled, unless stated otherwise. The evaluated multilingual model families include \textbf{Apertus}~\citep{hernandez-cano-etal-2026-apertus}, \textbf{Gemma-3/4}~\citep{gemmateam2025gemma3technicalreport, gemmateam2026gemma4technicalreport}, \textbf{GLM-4}~\citep{glm2024chatglmfamilylargelanguage, 5team2025glm45agenticreasoningcoding, vteam2026glm45vglm41vthinkingversatilemultimodal}, \textbf{LLaMA-3/4}~\citep{grattafiori2024llama3herdmodels, meta_llama4_2025}, \textbf{Qwen-3.5/3.6}~\citep{qwen3.5, qwen3.6-27b, qwen36_35b_a3b}, and \textbf{Salamandra/ALIA}~\citep{gonzalezagirre2025salamandratechnicalreport}. Additionally, we include Basque-centric models that are continually pre-trained adaptations of multilingual models like  \textbf{Latxa}~\citep{etxaniz-etal-2024-latxa, sainz-etal-2025-instructing} and \textbf{Kimu/LLaMA-eus}~\citep{corral-etal-2025-pipeline, antero-etal-2025-diploma}. Further details with number of parameters and specific members of the families can be found in Appendix~\ref{appendix:LLMs}.

\subsection{Judgment Methods} 

To extract acceptability judgments we evaluate the models over three distinct methods (see Figure~\ref{fig:judgment_method}).

\paragraph{Direct Probability Measurements (DPM).} We apply beginning-of-word corrections \citep{oh-schuler-2024-leading, pimentel-meister-2024-compute} to the individual token log-probabilities and aggregate them using perplexity, which normalizes for differences in tokenized length \citep{ueda-etal-2024-token} (see Appendix~\ref{appendix:metrics} for details). This method is not suitable for \texttt{Instruct} models, as the input and output texts must adhere to conversational templates, and thus the sentence probabilities cannot be computed over a single continuous sequence. 
All experiments and evaluation adjustments are implemented using the \texttt{minicons} library \citep{misra2022miniconsenablingflexiblebehavioral}.

\paragraph{Instruction Probability Measurements (IPM).} 

As DPM cannot be applied to \texttt{Instruct} models we adapt it as follows.  We first prompt the model to generate well-formed Basque text, and then manually insert each sentence as the assistant's message, conditioning the \texttt{Instruct} model to output exactly the sentences under evaluation. This procedure allows us to reliably extract probabilities for each minimal pair within the instruction-tuned setting. To control prompt-induced variability, we employ eight distinct prompts (Appendix~\ref{appendix:prompts1})
alongside the widely used generic system message, ``You are a helpful assistant.''.
Note that this method can also be applied to \texttt{Base} models, allowing for a head-to-head comparison. In the next section, we show this approach outperforms DPM for \texttt{Base} models, providing further evidence that conditional framing boosts performance and DPM alone underestimates true capabilities \citep{lau-etal-2020-furiously, sinha-etal-2023-language, scheinberg-etal-2025-explain, chen-jumelet-2026-assessing}. The implementation is the same as for DPM. Since no text is generated, probabilities are obtained from the model's output distribution.

\paragraph{A/B Multiple-Choice (MC).} We prompt both the \texttt{Base} and \texttt{Instruct} models with minimal sentence pairs, requiring them to perform a forced-choice task to discriminate the acceptable option. To prevent positional bias, we randomize the presentation order of the choices across five distinct prompts (Appendix~\ref{appendix:prompts2}). Furthermore, to mitigate the known bias toward shorter answers \citep{holtzman-etal-2021-surface, borchmann-2025-arc}, we present all available options within the prompt and restrict the model to predicting only the letter corresponding to the correct answer. We conduct these experiments in a $5$-shot setting using a custom multiple-choice task implemented within the LM Evaluation Harness framework \citep{eval-harness, biderman2026lessonstrenchesreproducibleevaluation}.

\subsection{\textit{Generative} and \textit{Discriminative} Linguistic Competence}

We define \textit{generative} linguistic competence as a model's preference for producing correct and acceptable linguistic patterns. We assess this competence by comparing the log-probabilities of acceptable and unacceptable sentences, where assigning a higher probability to a valid construction indicates stronger linguistic alignment. This metric evaluates whether a model has successfully captured the underlying form of a language, serving as a widely used proxy for its \textit{generative} capabilities when open-ended outputs cannot be reliably verified. We quantify this competence using two approaches: standard log-probability computation (DPM) and instruction-conditioned calculations (IPM).

Conversely, \textit{discriminative} linguistic competence refers to a model's ability to explicitly recognize correct forms through multiple-choice prompting. By requiring a forced-choice decision where candidate utterances appear simultaneously within a single prompt, we decouple this evaluation from standard generative probability calculations. This approach tests a model's capacity to introspect on its internalized linguistic knowledge by discriminating between valid and invalid forms, which we evaluate using the A/B MC judgment.

\paragraph{Statistical significance.} 
All pairwise comparisons (Tables~\ref{tab:instruct}--\ref{tab:reasoning}) are paired over BAT items.
For each condition, we first compute a per-item score: the $0/1$ correctness of each minimal
pair, averaged over prompts (eight for IPM, five for A/B MC; DPM yields a single score) and,
for family-level comparisons, over the members of the family. When comparing \texttt{Base} and
\texttt{Instruct} models, we include only the family members that are available in both versions
(see Appendix~\ref{appendix:LLMs}), so that both conditions are averaged over the same models. The two
conditions are then compared with a two-sided paired $t$-test over items. Because each table
reports several comparisons, we control the family-wise error rate across all comparisons in a table with the Holm--Bonferroni correction, and all significance markers refer to Holm-adjusted $p$-values.

\subsection{General-Purpose Benchmark Performance}

Finally, we complement our linguistic competence analysis with performance on general-purpose benchmarks. Following previous evaluation configurations in Basque \citep{sainz-etal-2025-instructing, corral-etal-2025-pipeline, urbizu-etal-2025-sub}, we evaluated the LLMs across various multiple-choice tasks from well-known benchmark suites \citep{baucells-etal-2025-iberobench, grandury-etal-2025-la}. As many tasks have a very weak relation to linguistic competence we selected tasks which in principle require good linguistic competence:  ARC\_eu \citep{clark2018thinksolvedquestionanswering}, Belebele \citep{bandarkar-etal-2024-belebele}, BertaQA \citep{NEURIPS2024_3bb42f6b}, eus\_exams\_eu, eus\_trivia, eus\_reading \citep{etxaniz-etal-2024-latxa}, mmlu\_eu \citep{corral-etal-2025-pipeline}, and PIQA\_eu \citep{Bisk_Zellers_Le_bras_Gao_Choi_2020}. We evaluate the models via the Harness framework with a $5$-shot setting and a maximum sequence length of $8,192$ tokens (with the exception of $20,000$ tokens for the eus\_reading task). We report the average across selected tasks. A complete description of tasks is provided in Appendix~\ref{appendix:tasks}.

\section{Experiments}
In this section, we present our findings by addressing six research questions.
First, we examine how the post-training stage affects performance on the \textit{generative} linguistic competence (\textbf{RQ1}), 
and whether quality-focused continued pre-training can enhance linguistic competence (\textbf{RQ2}).
Next, we investigate IPM and its effectiveness measuring the \textit{generative} linguistic competence of \texttt{Base} models (\textbf{RQ3}), and whether performance on general purpose benchmarks accurately reflects \textit{generative} linguistic competence as measured by BAT (\textbf{RQ4}).
To continue with, we explore the relationship between evaluation modalities by analyzing if strong \textit{discriminative} linguistic competence necessarily translates into strong \textit{generative} performance (\textbf{RQ5}).
Finally, \textbf{RQ6} explores the relation between the reasoning ability of LLMs and the \textit{discriminative} linguistic competence.
The full set of experimental results is reported in Appendix~\ref{appendix:results}.

\paragraph{\textbf{RQ1.} How does post-training affect \textit{generative} linguistic competence?}

We first ask whether the post-training stage reshapes \textit{generative} linguistic competence. Several prior studies report declines in core language abilities after this stage \citep{kauf-etal-2024-log, adeeba-etal-2026-urblimp, jumelet-etal-2026-multiblimp, jakubauskaite-alhama-2026-evaluating, chen-jumelet-2026-assessing}, suggesting that alignment and instruction tuning may modify the next-token distribution in ways that affect underlying linguistic competence.

As Table~\ref{tab:instruct} shows, post-training degrades performance in nine of the ten model families,
although the size of the effect varies considerably across families. The decline is statistically significant for Gemma-3, Gemma-4, Kimu and Latxa, while for the remaining families the differences are smaller and do not reach significance. These results are in line with the prior work mentioned above,
suggesting that post-training tends to weaken the models' preference for acceptable forms
rather than improving it, but that this effect depends strongly on the model family.

\begin{table}[t]
	\centering
	\small
	\vspace{0pt}
			\renewcommand{\arraystretch}{1.3} 
			\begin{tabular}{|c|c|}
				\hline
				\textbf{BAT} & \multicolumn{1}{l|}{\texttt{Base} vs. \texttt{Instruct}}\textbf{(IPM)} \\
				\hhline{|--|}
				\hhline{|--|}
				\multicolumn{2}{|>{\columncolor{gray!15}}l|}{\textit{Multilingual Models}} \\
				Apertus & 66.39 \(\sim\) 65.85 \,\textcolor{darkred}{\footnotesize (-0.53)} \\
				
				Gemma-3 & 68.32 \(\searrow\) 61.49 \,\textcolor{darkred}{\footnotesize (-6.82)} \\

                Gemma-4 & 68.32 \(\searrow\) 53.08 \,\textcolor{darkred}{\footnotesize (-15.23)} \\
				 
				GLM-4 & 64.67 \(\sim\) 62.87 \,\textcolor{darkred}{\footnotesize (-1.80)} \\
				
				LLaMA-3 & 64.39 \(\sim\) 64.32 \,\textcolor{darkred}{\footnotesize (-0.07)} \\

                LLaMA-4 & 69.36 \(\sim\) 66.29 \,\textcolor{darkred}{\footnotesize (-3.07)} \\
				
				Qwen-3.5 & 66.96 \(\sim\) 65.50 \,\textcolor{darkred}{\footnotesize (-1.46)} \\
				
				Salamandra & 70.63 \(\sim\) 70.95 \,\textcolor{darkgreen}{\footnotesize (+0.32)} \\
				
				\hhline{|--|}
				\hhline{|--|}
				\multicolumn{2}{|>{\columncolor{gray!15}}l|}{\textit{Basque-Centric Models}} \\

				Kimu & 73.25 \(\searrow\) 70.18 \,\textcolor{darkred}{\footnotesize (-3.08)} \\
				
				Latxa & 73.69 \(\searrow\) 69.08 \,\textcolor{darkred}{\footnotesize (-4.61)} \\
				\hline
			\end{tabular}
	\caption{
    \textbf{RQ1} BAT results with IPM for \texttt{Base} and \texttt{Instruct} models, averaged over prompts and family members. Direction and statistical significance of the difference (paired $t$-test, Holm-adjusted within the table) are indicated by \(\sim\) for \(p > 0.05\), \(\subtleup\)/\(\subtledown\) for \(p \leq 0.05\), and \(\nearrow\)/\(\searrow\) for \(p \leq 0.01\); numerical differences (\texttt{Instruct}$-$\texttt{Base}) are reported in parentheses. \textbf{Post-training degrades \textit{generative} linguistic competence in nine of ten families, significantly in four of them.}}
	\label{tab:instruct}
\end{table}

\paragraph{\textbf{RQ2.} Is it possible to improve the linguistic competence of LLMs with continued pre-training?}

Existing Basque-centric models have been constructed continually pre-training existing backbone models on selected  corpora \citep{sainz-etal-2025-instructing, corral-etal-2025-pipeline}. In more detail, \citet{sainz-etal-2025-instructing} train the Latxa models family with a mix of synthetic English instructions and raw Basque corpora mainly from public and targeted crawls, with sources varying from highly prestigious newspapers to websites built with machine translated data. We selected the \texttt{Base} and \texttt{Instruct} variants of the Latxa-Llama-3.1-8B model.

Recent work on pre-training has proposed to  employ upsampling or annealing phases to heavily skew the data distribution toward high-quality data during the final stages of training \citep{grattafiori2024llama3herdmodels, 10.1016/j.procs.2025.02.260, marone2026mmbert,bergmanis-etal-2026-tildeopen}. Given that they do not show the impact on linguistic competence we designed a quality-focused continued pre-training experiment where we explore whether a final training phase with a limited amount of high-quality data would improve the results. 

In order to select high-quality and low-quality corpora, we follow the data partitioning strategy of \citet{PLN6883}, with six corpora split in two groups: The \textit{Standard} group comprises three high-quality corpora focused on formal Standard Basque (sourced from the \textit{Berria} newspaper, institutional texts, and the Official Gazette of the Basque Country (BOPV)), while the \textit{Diverse} group contains informal tweets \citep{fernandez-de-landa-etal-2024-uncovering} alongside lower-quality, machine-translated content from Chimicron and EHKirola websites. In all cases, we sample 60M tokens to enable comparable results. 

\begin{figure}[t]
    \centering
	\includegraphics[width=0.99\columnwidth]{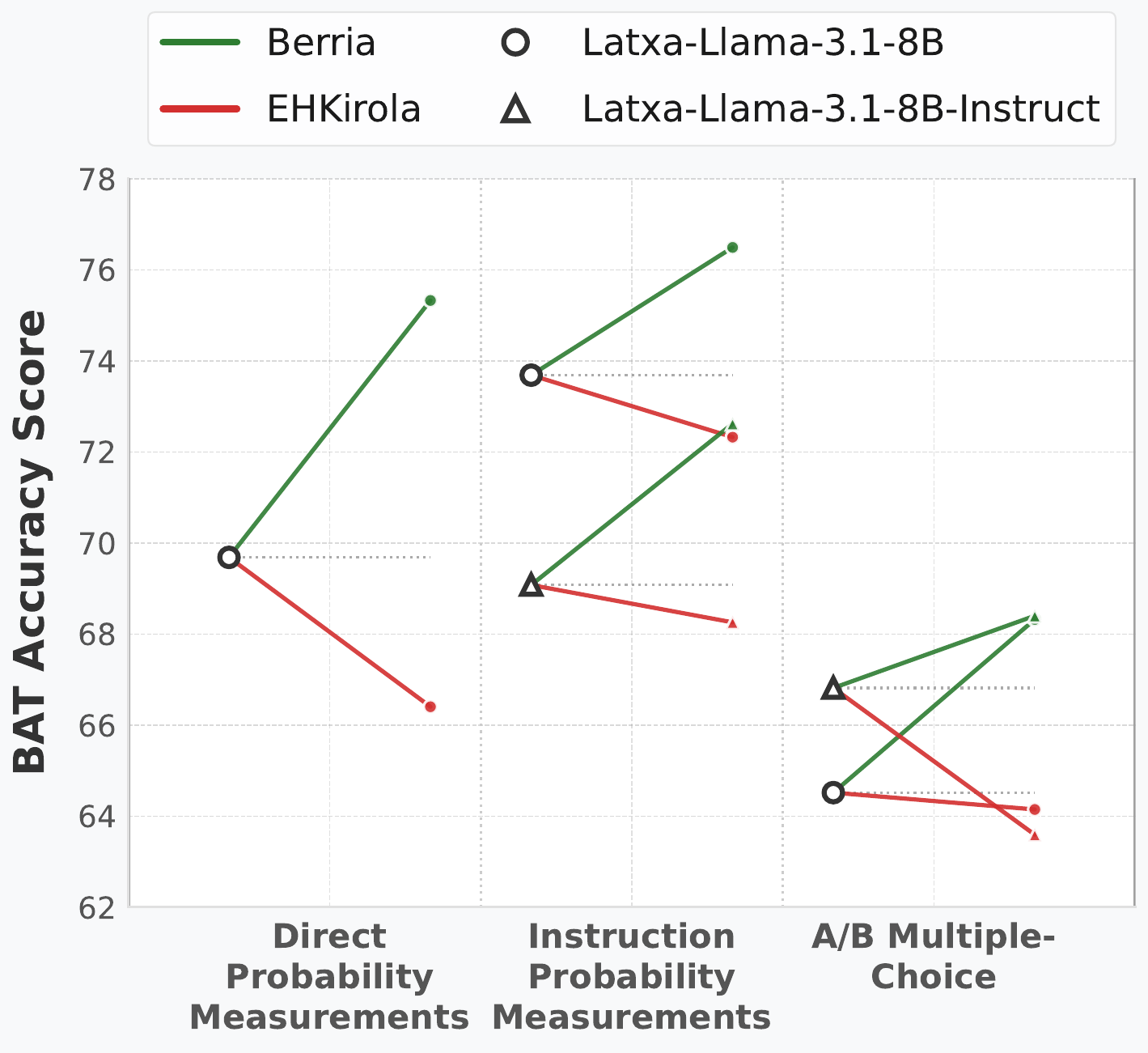}
	
	\caption{\textbf{RQ2} Performance trends of the Latxa-Llama-3.1-8B model for \texttt{Base} and \texttt{Instruct} variants before and after the quality-focused continued pre-training learning experiments. The graphic illustrates BAT benchmark accuracy across DPM, IPM, and A/B MC. The results present the best performance from each training category: Berria (green) for the \textit{Standard} group and EH Kirola (red) for the \textit{Diverse} group. Baseline performance before training is indicated by dotted horizontal lines, using circles for the \texttt{Base} variant and triangles for \texttt{Instruct}. \textbf{Continued pre-training with a small 60M-token sample of high-quality data has a positive impact on BAT linguistic competence across all three judgment methods.}}
	\label{fig:curriculum}
\end{figure}

We continue pre-training both Latxa variants on each of the aforementioned corpora, resulting in one model per variant and corpus. Training is performed with the Axolotl framework \citep{axolotl} on a single GPU per run, using DeepSpeed ZeRO Stage~$2$ \citep{3433701.3433727} with the optimizer states offloaded to the CPU. The specific hyperparameters for this procedure are detailed in Appendix~\ref{appendix:curriculum_hyper}. Following \citep{sainz-etal-2025-instructing}, during the training of the \texttt{Instruct} models, we augment the Basque data with $10,000$ English instructions randomly selected from a synthetic dataset\footnote{\url{https://huggingface.co/datasets/HiTZ/Magpie-Llama-3.1-8B-Instruct-Filtered-1M}}{ to mitigate catastrophic forgetting of their instruction-following capabilities.

Figure~\ref{fig:curriculum} summarizes the main experimental results (see Appendix~\ref{appendix:curriculum_results} for additional details). Across both \texttt{Base} and \texttt{Instruct} models, \textit{Standard} corpora improve accuracy on specific BAT subsets—particularly Berria—with minimal impact on general-purpose benchmark performance. Conversely, \textit{Diverse} corpora generally degrade performance across all metrics. Gains on BAT are of similar size for both variants; the \texttt{Base} model, however, shows a somewhat larger drop in general-purpose benchmark performance.

Interestingly, all new models perform worse on BL2MP in the \textit{discriminative} setting, while their \textit{generative} performance stays near ceiling. Because this drop appears with both corpus types, also affects the general-purpose benchmarks, and is smaller in \texttt{Instruct} models, it likely reflects difficulty with the multiple-choice format rather than a loss of grammatical knowledge. BAT, by contrast, benefits from the continued pre-training, since the calques and non-standard forms it targets are common in Basque text and \textit{Standard} corpora help correct them.

The \textit{generative} results also show that performance on DPM nearly matches that of IPM. This indicates that the continued pre-training procedure may successfully shift the LLM's internal distribution to better reflect the target Basque distribution, without requiring explicit conditioning to favor correct Basque.

The observed gains in \textit{generative} linguistic competence are particularly relevant for low-resource languages. While high-resource models typically rely on well-curated training corpora, low-resource datasets often contain noise and structural errors stemming from user-generated sources. Our results suggest that a quality-focused continued pre-training strategy can help mitigate these limitations. We hypothesize that reserving curated high-quality data for the final stages of training lets the model refine its representations and correct noisy alignments learned earlier. This late-stage exposure to high-quality data reduces the impact of systematic data noise, leading to measurable performance improvements for under-resourced languages.

\begin{table}[t]
	\centering
	\small
	\vspace{0pt}
			\renewcommand{\arraystretch}{1.3} 
			\begin{tabular}{|c|c|}
				\hline
				\textbf{BAT} & \multicolumn{1}{l|}{\texttt{Base}   (\textbf{DPM} vs.  \textbf{IPM})} \\
				\hhline{|--|}
				\hhline{|--|}
				\multicolumn{2}{|>{\columncolor{gray!15}}l|}{\textit{Multilingual Models}} \\
				Apertus & 58.66 \(\nearrow\) 66.39 \,\textcolor{darkgreen}{\scriptsize (+7.73)} \\
				
				Gemma-3 & 60.43 \(\nearrow\) 68.32 \,\textcolor{darkgreen}{\scriptsize (+7.88)} \\

                Gemma-4 & 61.50 \(\nearrow\) 68.32 \,\textcolor{darkgreen}{\scriptsize (+6.81)} \\
				
				GLM-4 & 56.89 \(\nearrow\) 64.67 \,\textcolor{darkgreen}{\scriptsize (+7.78)} \\
				
				LLaMA-3 & 54.72 \(\nearrow\) 64.39 \,\textcolor{darkgreen}{\scriptsize (+9.66)} \\

                LLaMA-4 & 61.02 \(\nearrow\) 69.36 \,\textcolor{darkgreen}{\scriptsize (+8.33)} \\
				
				Qwen-3.5 & 58.66 \(\nearrow\) 66.96 \,\textcolor{darkgreen}{\scriptsize (+8.30)} \\
				
				Salamandra & 66.73 \(\nearrow\) 70.63 \,\textcolor{darkgreen}{\scriptsize (+3.90)} \\
				
				\hhline{|--|}
				\hhline{|--|}
				\multicolumn{2}{|>{\columncolor{gray!15}}l|}{\textit{Basque-Centric Models}} \\

				Kimu & 71.72 \(\subtleup\) 73.25 \,\textcolor{darkgreen}{\scriptsize (+1.53)} \\

				Latxa & 69.69 \(\nearrow\) 73.69 \,\textcolor{darkgreen}{\scriptsize (+4.00)} \\
				\hline
			\end{tabular}
\caption{
\textbf{RQ3} BAT results for DPM vs. IPM for \texttt{Base} models, averaged over prompts and family members. Direction and statistical significance of the difference (paired $t$-test, Holm-adjusted within the table) are indicated by \(\sim\) for \(p > 0.05\), \(\subtleup\)/\(\subtledown\) for \(p \leq 0.05\), and \(\nearrow\)/\(\searrow\) for \(p \leq 0.01\); numerical differences (\textbf{IPM}$-$\textbf{DPM}) are reported in parentheses. \textbf{IPM improves over DPM consistently, providing a comparable method for \texttt{Base} and \texttt{Instruct} models.}}
\label{tab:instruction_condition}
\end{table}

\begin{figure*}[!ht]
\centering
\begin{subfigure}{0.44\linewidth}
    \centering
    \includegraphics[width=0.9\linewidth]{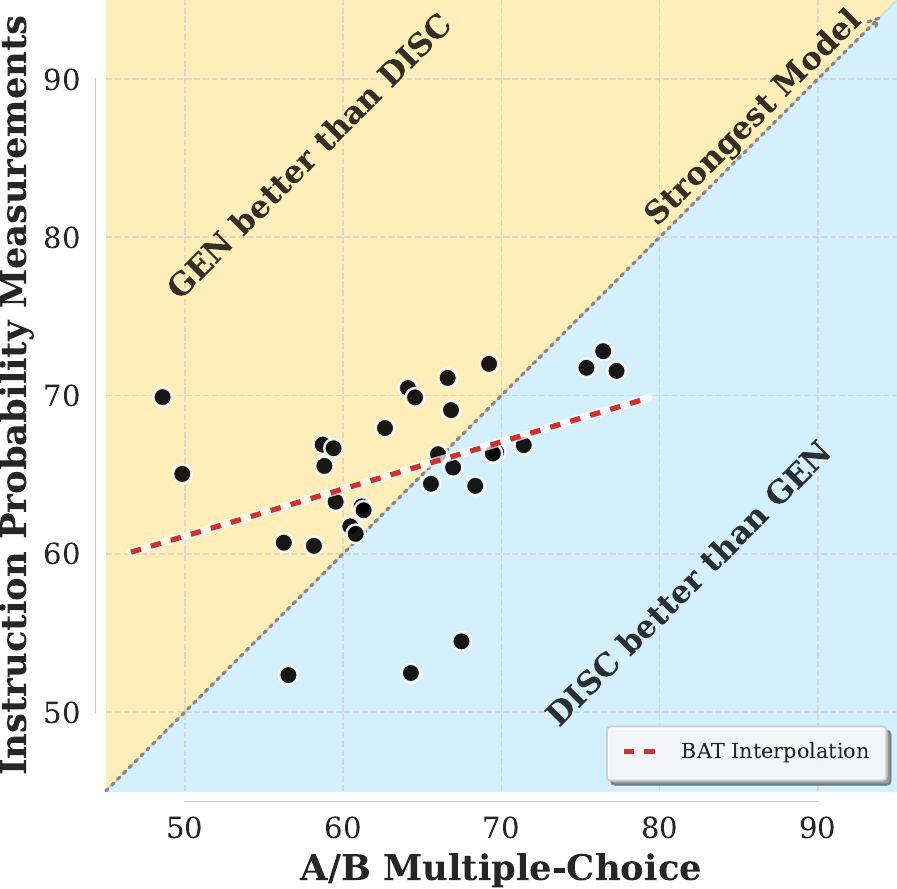}
    \phantomsubcaption\label{fig:BAT}
\end{subfigure}\hfill
\begin{subfigure}{0.44\linewidth}
    \centering
    \includegraphics[width=0.9\linewidth]{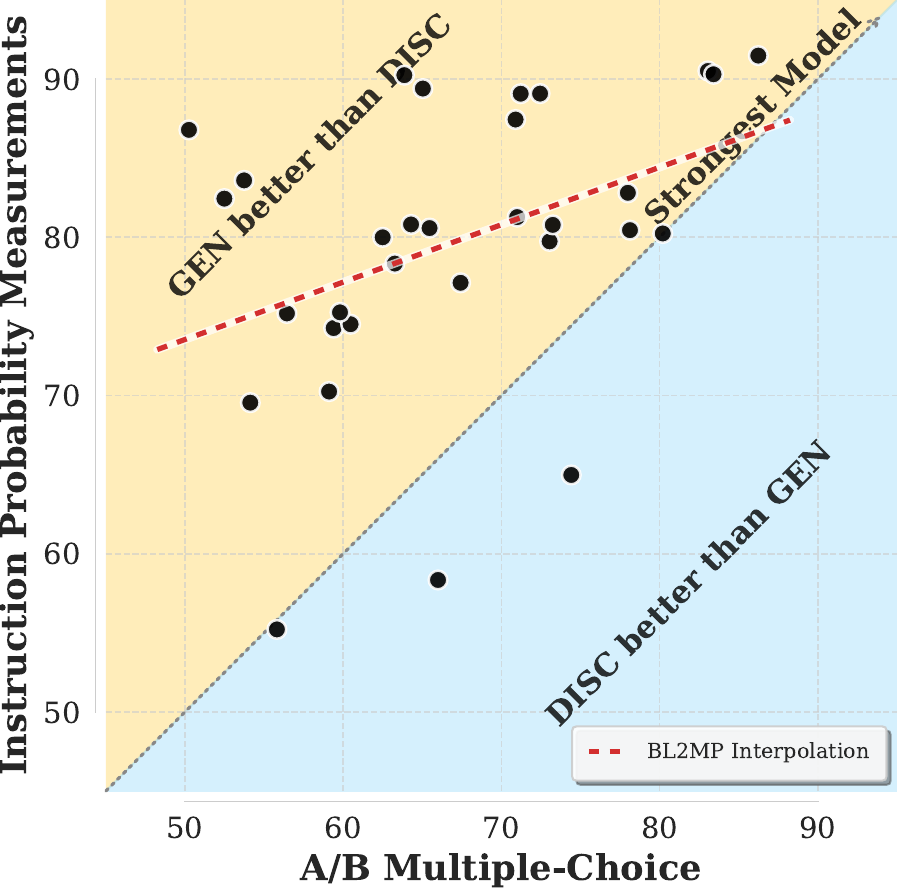}
    \phantomsubcaption\label{fig:BL2MP}
\end{subfigure}

\caption{\textbf{RQ5} Performance of individual \texttt{Instruct} LLMs according \textit{discriminative} (\textit{A/B MC}, x-axis) and \textit{generative} (\textit{IPM}, y-axis) on BAT (left) and BL2MP (right). Models in the top-right corner exhibit the highest levels of \textit{discriminative} and \textit{generative} linguistic competence. \textbf{BAT shows that strong \textit{discriminative} linguistic competence does not necessarily translate into strong \textit{generative} linguistic competence.}}
\label{fig:RQ4}
\end{figure*}

\newpage

\paragraph{\textbf{RQ3.} Is \textit{Instruction Probability Measurements} a good replacement for \textit{Direct Probability Measurements} on  \texttt{Base} models?} 
IPM allows us to compare head-to-head the \textit{generative} competence of \texttt{Base} vs. \texttt{Instruct} models, but it is unclear whether it is equally effective. 

Table~\ref{tab:instruction_condition} shows that IPM improves accuracy across all model families. The gains are substantial for multilingual LLMs, whereas they are less pronounced for models specifically trained for Basque. We hypothesize that because the capacity of a multilingual model is distributed across numerous languages, explicit guidance helps constrain the search space toward the target language, thereby yielding larger performance improvements. Complementarily, because LLMs are trained to maximize the probability distribution of their training corpus, models in lower-resource settings often default to the colloquial usage most prevalent in the data, which may deviate from standard or strictly acceptable Basque. Explicitly conditioning the model for correctness helps realign its outputs with formal standards, providing a substantial boost to acceptability scores. We thus report all subsequent results for  \texttt{Base} models using IPM.

\paragraph{\textbf{RQ4.} Does general-purpose benchmark performance reflect \textit{generative} linguistic competence?}
Next, we analyze the relationship between general-purpose benchmark performance and \textit{generative} linguistic competence across both \texttt{Base} and \texttt{Instruct} models, using the IPM judgment method. This analysis tests the extent to which benchmarks such as BAT capture the linguistic abilities relevant to generation. If the correlation were strong, it would suggest that general-purpose benchmarks provide a reliable proxy for the \textit{generative} linguistic competence of LLMs, and that these capabilities may carry over to higher-quality language generation.

Figure~\ref{fig:BAT-standard} suggests otherwise. Across the $50$ models, we compute the Pearson correlation between accuracy on BAT and the average score on the $10$ general-purpose Basque benchmarks. The correlation is near zero and non-significant (\(r = .055\), two-sided \(p = .71\)), so neither a positive nor a negative relationship is supported. The 95\% confidence interval for \(\rho\), obtained with Fisher's \(z\)-transformation, is \([-.23, .33]\), which includes zero and excludes strong correlations. Since a non-significant correlation alone does not prove the absence of a relationship, we add two complementary analyses. First, a Bayes factor with a uniform prior on \(\rho\) provides moderate evidence for the null hypothesis \(\rho = 0\) (\(\mathrm{BF}_{01} = 5.3\), i.e., the data are $5.3$ times more likely under no correlation than under the alternative). Second, a two one-sided tests (TOST) equivalence procedure with bounds of \(\pm .4\) rejects correlations of magnitude $.4$ or larger (\(p = .006\)), although weaker ones cannot be excluded. Taken together, these results indicate that general-purpose benchmarks do not reliably capture a model's underlying linguistic competence, underscoring the need for specialized evaluation datasets such as BAT.

\paragraph{\textbf{RQ5.} Does strong \textit{discriminative} linguistic competence necessarily translate into strong \textit{generative} linguistic competence?}

To address this question, we evaluate \texttt{Instruct} models using both the A/B MC judgment method and IPM. We focus on \texttt{Instruct} models because post-training alignment makes them particularly effective on multiple-choice discriminative tasks.
The result on BAT (see left chart in Figure~\ref{fig:BAT}) shows that the strongest models consistently achieve higher \textit{discriminative} than \textit{generative} performance. This gap suggests that linguistic knowledge reflected in \textit{discriminative} judgments does not necessarily carry over to the model's output distribution, and that it is thus necessary to measure \textit{generative} competence separately.

To investigate whether the mismatch between detection and generation persists in a different evaluation setting, we extend our analysis to BL2MP \citep{urbizu-etal-2024-well}, the Basque version of BLiMP \citep{warstadt-etal-2020-blimp-benchmark}. Unlike BAT, which captures linguistic calques and complex mistakes, BL2MP focuses primarily on early L2 grammar errors.
The chart to the right in Figure~\ref{fig:BL2MP} reveals a different pattern from the one observed for BAT. In BL2MP, the generative log-probability-based scores appear particularly effective at capturing rare syntactic and grammatical phenomena that are only sparsely represented in standard training corpora, suggesting that probability-based measures are especially well suited to identifying underrepresented linguistic forms. By contrast, BAT focuses on more frequent and familiar error patterns, which seem to be captured less reliably by raw log-probabilities alone. For these phenomena, metalinguistic evaluation formats such as A/B MC appear better suited to error detection, particularly in more capable models.

\paragraph{\textbf{RQ6.} Does reasoning improve \textit{discriminative} linguistic competence?}

\begin{table}[!t]
 	\centering
 	\small
 	\vspace{0pt}
 			\renewcommand{\arraystretch}{1.3} 
 			\begin{tabular}{|c|c|}
 				\hline
				\textbf{BAT} & \multicolumn{1}{l|}{\texttt{None} vs. \texttt{Reasoning}}\textbf{(A/B MC)} \\
 				\hhline{|--|}
 				\hhline{|--|}
 				\multicolumn{2}{|>{\columncolor{gray!15}}l|}{\textit{Multilingual Models}} \\
 
				Gemma-4-12B & 56.54 \(\sim\) 59.00 \,\textcolor{darkgreen}{\scriptsize (+2.46)} \\
				 
				Gemma-4-26B-A4B & 64.28 \(\sim\) 67.08 \,\textcolor{darkgreen}{\scriptsize (+2.80)} \\
				 
				Gemma-4-31B & 67.48 \(\sim\) 67.53 \,\textcolor{darkgreen}{\scriptsize (+0.05)} \\
				 
				\hdashline[1pt/3pt]
 				
  				GLM-4.5 & 61.29 \(\sim\) 60.34 \,\textcolor{darkred}{\scriptsize (-0.95)} \\
  				
 				GLM-4.6V & 65.55 \(\sim\) 66.00 \,\textcolor{darkgreen}{\scriptsize (+0.45)} \\

                GLM-4.6V-Flash & 58.15 \(\sim\) 59.60 \,\textcolor{darkgreen}{\scriptsize (+1.45)} \\
 				
 				\hdashline[1pt/3pt]
 				
  				Qwen3.5-9B & 58.81 \(\nearrow\) 66.50 \,\textcolor{darkgreen}{\scriptsize (+7.69)} \\

 				Qwen3.5-27B & 69.67 \(\sim\) 71.12 \,\textcolor{darkgreen}{\scriptsize (+1.45)} \\ 

 				Qwen3.5-35B-A3B & 66.95 \(\subtleup\) 71.20 \,\textcolor{darkgreen}{\scriptsize (+4.25)} \\

 				Qwen3.5-122B-A10B & 71.41 \(\sim\) 72.26 \,\textcolor{darkgreen}{\scriptsize (+0.85)} \\
 				
  				Qwen3.6-27B & 69.46 \(\sim\) 70.22 \,\textcolor{darkgreen}{\scriptsize (+0.77)} \\
 
				Qwen3.6-35B-A3B & 68.35 \(\sim\) 71.94 \,\textcolor{darkgreen}{\scriptsize (+3.59)} \\
 				
 				\hhline{|--|}
 				\hhline{|--|}
 				\multicolumn{2}{|>{\columncolor{gray!15}}l|}{\textit{Proprietary Models}} \\

 				gpt-5-2025-08-07 & 74.16 \(\nearrow\) 84.83 \,\textcolor{darkgreen}{\scriptsize (+10.67)} \\
 				
 				gpt-5.1-2025-11-13 & 74.19 \(\nearrow\) 83.46 \,\textcolor{darkgreen}{\scriptsize (+9.27)} \\
 				\hline
 			\end{tabular}
 	\caption{\textbf{RQ6} BAT results for reasoning models with and without reasoning, using A/B MC judgment method, averaged over prompts. 
    Direction and statistical significance of the difference (paired $t$-test, Holm-adjusted within the table) are indicated by \(\sim\) for \(p > 0.05\), \(\subtleup\)/\(\subtledown\) for \(p \leq 0.05\), and \(\nearrow\)/\(\searrow\) for \(p \leq 0.01\); numerical differences (\texttt{Reasoning}$-$\texttt{None}) are reported in parentheses.
    \textbf{Reasoning improves \textit{discriminative} linguistic competence, especially for the proprietary models.}}

 	\label{tab:reasoning}
 \end{table}

Following the recent emergence of reasoning LLMs, Table~\ref{tab:reasoning} reports reasoning and non-reasoning results on BAT for both proprietary and open models. To measure \textit{discriminative} linguistic competence, we evaluate these models using A/B MC with the recommended sampling hyperparameters from each respective model. Unfortunately, no current Basque-centric model features a reasoning mode. Results show that reasoning clearly benefits the proprietary models, while gains for open models are smaller and less consistent. It is not clear whether the additional reasoning follows linguistically valid reasoning, and we leave the analysis of reasoning traces for the future.

\section{Related Work}
\paragraph{Acceptability Judgments.} Traditionally the primary method for evaluating grammatical knowledge in generative linguistics \citep{chomsky1957syntactic, schutze1996empirical}, these methods are now widely used to assess neural networks' linguistic competence. Early minimal-pair studies showed models can learn complex syntax \citep{linzen-etal-2016-assessing, marvin-linzen-2018-targeted}, inspiring the supervised Corpus of Linguistic Acceptability (CoLA) benchmark \citep{warstadt-etal-2019-neural}. Since CoLA's classifier approach mixed intrinsic linguistic competence with task-specific learning, \citet{warstadt-etal-2020-blimp-benchmark} introduced BLiMP, using zero-shot, forced-choice minimal pairs to isolate grammatical knowledge directly from model probabilities.

BLiMP inspired analogous multilingual suites (Appendix~\ref{appendix:benchmarks}), but their templated generation often produces unnatural or semantically awkward sentences that blur syntax with implausibility \citep{javier-vazquez-martinez-etal-2023-evaluating}. Recent benchmarks like BLiSS 1.0 \citep{gao-etal-2025-bliss} address this by using authentic learner sentences, showing that naturalistic frameworks capture linguistic capabilities often overlooked by conventional templated evaluations.

\paragraph{Judgment Methods.} The literature lacks a standardized methodological approach for acceptability judgments \citep{graichen-etal-2026-grammar}, but existing techniques generally fall into three main categories: (i) \textbf{probing methods} that linearly transform internal activations via auxiliary classifiers \citep{10.1162/tacl_a_00718}, though \citet{agarwal-etal-2025-mechanisms} argue these fail to reliably extract latent syntactic knowledge that correlates with minimal pair accuracy; (ii) \textbf{mechanistic interpretability} strategies that use causal interventions to understand how internal model components influence outputs \citep{zhang-etal-2026-locate}; and (iii) \textbf{behavioral evaluations} \citep{hu-etal-2026-string} that compute final layer probabilities. This study focuses on the latter approach, as it offers a direct and unmediated assessment of the model's linguistic capabilities, evidenced by its output distributions. In addition, with the rise of instruction-tuned models and their remarkable capabilities, ``meta-linguistic" prompting has emerged as a viable option. Yet, research in this area remains inconclusive. Some studies report that prompting is ineffective, suggesting that LLMs lack the capacity for self-introspection regarding their linguistic competence \citep{doi:10.1073/pnas.2309583120, hu-levy-2023-prompting, doi:10.1073/pnas.2400917121}. Alternatively, other research demonstrates that more advanced prompting techniques can yield significantly better judgment performance \citep{song2025language, ide-etal-2025-make}, particularly for larger models.

\paragraph{Strengthening Linguistic Competence.} Most advances in this area stem from the BabyLM task \citep{warstadt-etal-2023-findings, hu-etal-2024-findings, charpentier-etal-2025-findings, choshen-etal-2026-findings}. These improvements primarily involve architectural modifications \citep{xu-etal-2021-syntax, charpentier-samuel-2024-bert}, knowledge distillation via auxiliary models \citep{timiryasov-tastet-2023-baby, tastet-timiryasov-2024-babyllama}, or curriculum learning strategies based on syntactic complexity \citep{mi-2023-mmi01, oba-etal-2023-babylm, salhan-etal-2024-less}. More recently, \citet{yamaguchi-etal-2026-enhancing} introduced a novel pre-training regime that converts raw text into structured subtasks 
which are interleaved with standard causal language model training.

\section{Conclusion}
We introduce the Basque Acceptability Test set (BAT), a minimal-pair benchmark derived from official linguistic resources and designed to capture naturally occurring grammatical errors, calques, and non-standard forms in Basque. Using probability-based and multiple-choice evaluation methods across multilingual and Basque-centric LLMs, we show that general-purpose benchmarks are weak proxies for linguistic competence, that instruction post-training often reduces \textit{generative} competence, and that strong \textit{discriminative} performance does not necessarily imply strong \textit{generative} performance, and that reasoning helps mostly proprietary models. We further show that late-stage continued pre-training on a small amount of high-quality Basque data can improve linguistic competence. These results highlight the importance of targeted evaluation and data-selection strategies for developing linguistically robust LLMs in under-resourced and sociolinguistically complex languages.

\section*{Limitations}
First, our conclusions rely on a relatively small dataset, particularly given the linguistic richness of Basque. While expanding this dataset is a natural next step, benchmarks in this domain are typically organized by grammatical paradigms and grouped by specific linguistic phenomena, often including multiple sentences per phenomenon. Therefore, future work in collaboration with language specialists should focus not only on increasing the dataset's size but also on systematically categorizing the linguistic phenomena it represents.

Second, our \textit{generative} evaluation relies on the probabilities assigned to reference sentences rather than on the analysis of freely generated text. Although this is standard practice when open-ended outputs cannot be reliably verified, DPM and IPM compare the relative probability of the acceptable and unacceptable variants, but do not guarantee that either is what the model would genuinely produce, as both may be unlikely compared to an alternative phrasing. A failure thus indicates a preference for the non-standard form rather than an error the model would necessarily make in free generation. Moreover, we report binary accuracy, which ignores the magnitude of this preference; graded measures such as \textit{difsur} \citep{rodriguez-etal-2025-continued}, which normalize the surprisal difference within each pair, could distinguish marginal from confident errors. Assessing how often these errors surface in free generation is left for future work.

Moreover, no universal methodology currently exists for evaluating linguistic competence, particularly for instruction-tuned LLMs. To address this, we proposed a supplementary judgment method to bridge the gap between \texttt{Base} and \texttt{Instruct} models at the direct probability level, enabling a fair comparison. Additionally, with the emergence of reasoning models, prompting could help clarify how these LLMs introspect on linguistic rules. This can be explored by analyzing the underlying reasoning traces of open-source models, though such an approach is inherently limited when applied to proprietary systems.

The continued pre-training results come from a single training run, so some patterns may reflect run-to-run variance, such as the comparable gains for the \texttt{Base} and \texttt{Instruct} variants. Experiments with multiple seeds would help confirm these effects and clarify how specific training corpora influence instruction-tuned models and multiple-choice performance. Furthermore, our experimentation focused exclusively on 8B-parameter models. Due to current computational constraints, investigating whether these conclusions hold true for larger models remains an area for future research.

\section*{Acknowledgments}
This work has been supported by the Spanish Ministry of Science, Innovation and Universities through grant PID2024-159202OB-C21 (DeepThought) and project AIA2025-163322-C61 (HumanAIze), both funded by MICIU/AEI/10.13039/501100011033, with DeepThought additionally funded by ERDF, EU. It has also been supported by the Basque Government through research group funding IT2004-26 and project IKER-GAITU. Jon F. Apaolaza holds a PhD grant from the Basque Government (PRE\_2025\_1\_0084). We acknowledge the EuroHPC Joint Undertaking (project EHPC-AIF-2026LS03-009). Finally, the authors acknowledge the technical and human support provided by the DIPC Supercomputing Center, as well as access to the Calendula supercomputer at SCAYLE, supported by CLARIAH-ES.


\bibliography{bib/introduction, bib/BAT, bib/methodology, bib/results, bib/curriculum, bib/related_work, bib/benchmarks}

@inproceedings{gao-etal-2025-bliss,
    title = "{BL}i{SS}: Evaluating Bilingual Learner Competence in Second Language Small Language Models",
    author = "Gao, Yuan  and
      Salhan, Suchir  and
      Caines, Andrew  and
      Buttery, Paula  and
      Sun, Weiwei",
    editor = "Charpentier, Lucas  and
      Choshen, Leshem  and
      Cotterell, Ryan  and
      Gul, Mustafa Omer  and
      Hu, Michael Y.  and
      Liu, Jing  and
      Jumelet, Jaap  and
      Linzen, Tal  and
      Mueller, Aaron  and
      Ross, Candace  and
      Shah, Raj Sanjay  and
      Warstadt, Alex  and
      Wilcox, Ethan Gotlieb  and
      Williams, Adina",
    booktitle = "Proceedings of the First BabyLM Workshop",
    month = nov,
    year = "2025",
    address = "Suzhou, China",
    publisher = "Association for Computational Linguistics",
    url = "https://aclanthology.org/2025.babylm-main.13/",
    doi = "10.18653/v1/2025.babylm-main.13",
    pages = "160--174",
    ISBN = "TODO"
}

@inproceedings{javier-vazquez-martinez-etal-2023-evaluating,
    title = "Evaluating Neural Language Models as Cognitive Models of Language Acquisition",
    author = "V{\'a}zquez Mart{\'i}nez, H{\'e}ctor Javier  and
      Heuser, Annika  and
      Yang, Charles  and
      Kodner, Jordan",
    editor = "Hupkes, Dieuwke  and
      Dankers, Verna  and
      Batsuren, Khuyagbaatar  and
      Sinha, Koustuv  and
      Kazemnejad, Amirhossein  and
      Christodoulopoulos, Christos  and
      Cotterell, Ryan  and
      Bruni, Elia",
    booktitle = "Proceedings of the 1st GenBench Workshop on (Benchmarking) Generalisation in NLP",
    month = dec,
    year = "2023",
    address = "Singapore",
    publisher = "Association for Computational Linguistics",
    url = "https://aclanthology.org/2023.genbench-1.4/",
    doi = "10.18653/v1/2023.genbench-1.4",
    pages = "48--64"
}

@inproceedings{gauthier-etal-2020-syntaxgym,
    title = "{S}yntax{G}ym: An Online Platform for Targeted Evaluation of Language Models",
    author = "Gauthier, Jon  and
      Hu, Jennifer  and
      Wilcox, Ethan  and
      Qian, Peng  and
      Levy, Roger",
    editor = "Celikyilmaz, Asli  and
      Wen, Tsung-Hsien",
    booktitle = "Proceedings of the 58th Annual Meeting of the Association for Computational Linguistics: System Demonstrations",
    month = jul,
    year = "2020",
    address = "Online",
    publisher = "Association for Computational Linguistics",
    url = "https://aclanthology.org/2020.acl-demos.10/",
    doi = "10.18653/v1/2020.acl-demos.10",
    pages = "70--76"
}

@inproceedings{perez-mayos-etal-2021-assessing,
    title = "Assessing the Syntactic Capabilities of Transformer-based Multilingual Language Models",
    author = "P{\'e}rez-Mayos, Laura  and
      T{\'a}boas Garc{\'i}a, Alba  and
      Mille, Simon  and
      Wanner, Leo",
    editor = "Zong, Chengqing  and
      Xia, Fei  and
      Li, Wenjie  and
      Navigli, Roberto",
    booktitle = "Findings of the Association for Computational Linguistics: ACL-IJCNLP 2021",
    month = aug,
    year = "2021",
    address = "Online",
    publisher = "Association for Computational Linguistics",
    url = "https://aclanthology.org/2021.findings-acl.333/",
    doi = "10.18653/v1/2021.findings-acl.333",
    pages = "3799--3812"
}

@inproceedings{mueller-etal-2020-cross,
    title = "Cross-Linguistic Syntactic Evaluation of Word Prediction Models",
    author = "Mueller, Aaron  and
      Nicolai, Garrett  and
      Petrou-Zeniou, Panayiota  and
      Talmina, Natalia  and
      Linzen, Tal",
    editor = "Jurafsky, Dan  and
      Chai, Joyce  and
      Schluter, Natalie  and
      Tetreault, Joel",
    booktitle = "Proceedings of the 58th Annual Meeting of the Association for Computational Linguistics",
    month = jul,
    year = "2020",
    address = "Online",
    publisher = "Association for Computational Linguistics",
    url = "https://aclanthology.org/2020.acl-main.490/",
    doi = "10.18653/v1/2020.acl-main.490",
    pages = "5523--5539"
}

@inproceedings{huebner-etal-2021-babyberta,
    title = "{B}aby{BERT}a: Learning More Grammar With Small-Scale Child-Directed Language",
    author = "Huebner, Philip A.  and
      Sulem, Elior  and
      Cynthia, Fisher  and
      Roth, Dan",
    editor = "Bisazza, Arianna  and
      Abend, Omri",
    booktitle = "Proceedings of the 25th Conference on Computational Natural Language Learning",
    month = nov,
    year = "2021",
    address = "Online",
    publisher = "Association for Computational Linguistics",
    url = "https://aclanthology.org/2021.conll-1.49/",
    doi = "10.18653/v1/2021.conll-1.49",
    pages = "624--646"
}

@inproceedings{vamvas-sennrich-2021-limits,
    title = "On the Limits of Minimal Pairs in Contrastive Evaluation",
    author = "Vamvas, Jannis  and
      Sennrich, Rico",
    editor = "Bastings, Jasmijn  and
      Belinkov, Yonatan  and
      Dupoux, Emmanuel  and
      Giulianelli, Mario  and
      Hupkes, Dieuwke  and
      Pinter, Yuval  and
      Sajjad, Hassan",
    booktitle = "Proceedings of the Fourth BlackboxNLP Workshop on Analyzing and Interpreting Neural Networks for NLP",
    month = nov,
    year = "2021",
    address = "Punta Cana, Dominican Republic",
    publisher = "Association for Computational Linguistics",
    url = "https://aclanthology.org/2021.blackboxnlp-1.5/",
    doi = "10.18653/v1/2021.blackboxnlp-1.5",
    pages = "58--68"
}

@inproceedings{volodina-etal-2021-dalaj,
    title = "{D}a{LAJ} {--} a dataset for linguistic acceptability judgments for {S}wedish",
    author = "Volodina, Elena  and
      Mohammed, Yousuf Ali  and
      Klezl, Julia",
    editor = {Alfter, David  and
      Volodina, Elena  and
      Pilan, Ildik{\'o}  and
      Gra{\"e}n, Johannes  and
      Borin, Lars},
    booktitle = "Proceedings of the 10th Workshop on NLP for Computer Assisted Language Learning",
    month = may,
    year = "2021",
    address = "Online",
    publisher = "LiU Electronic Press",
    url = "https://aclanthology.org/2021.nlp4call-1.3/",
    pages = "28--37"
}

@inproceedings{xiang-etal-2021-climp,
    title = "{CL}i{MP}: A Benchmark for {C}hinese Language Model Evaluation",
    author = "Xiang, Beilei  and
      Yang, Changbing  and
      Li, Yu  and
      Warstadt, Alex  and
      Kann, Katharina",
    editor = "Merlo, Paola  and
      Tiedemann, Jorg  and
      Tsarfaty, Reut",
    booktitle = "Proceedings of the 16th Conference of the European Chapter of the Association for Computational Linguistics: Main Volume",
    month = apr,
    year = "2021",
    address = "Online",
    publisher = "Association for Computational Linguistics",
    url = "https://aclanthology.org/2021.eacl-main.242/",
    doi = "10.18653/v1/2021.eacl-main.242",
    pages = "2784--2790"
}

@inproceedings{song-etal-2022-sling,
    title = "{SLING}: {S}ino Linguistic Evaluation of Large Language Models",
    author = "Song, Yixiao  and
      Krishna, Kalpesh  and
      Bhatt, Rajesh  and
      Iyyer, Mohit",
    editor = "Goldberg, Yoav  and
      Kozareva, Zornitsa  and
      Zhang, Yue",
    booktitle = "Proceedings of the 2022 Conference on Empirical Methods in Natural Language Processing",
    month = dec,
    year = "2022",
    address = "Abu Dhabi, United Arab Emirates",
    publisher = "Association for Computational Linguistics",
    url = "https://aclanthology.org/2022.emnlp-main.305/",
    doi = "10.18653/v1/2022.emnlp-main.305",
    pages = "4606--4634"
}

@article{10.1162/TACL.a.648,
    author = {Liu, Yikang and Shen, Yeting and Zhu, Hongao and Xu, Lilong and Qian, Zhiheng and Song, Siyuan and Zhang, Kejia and Tang, Jialong and Zhang, Pei and Yang, Baosong and Wang, Rui and Hu, Hai},
    title = {A Systematic Assessment of Language Models with Linguistic Minimal Pairs in Chinese},
    journal = {Transactions of the Association for Computational Linguistics},
    volume = {14},
    pages = {755-771},
    year = {2026},
    month = {05},
    issn = {2307-387X},
    doi = {10.1162/TACL.a.648},
    url = {https://doi.org/10.1162/TACL.a.648},
    eprint = {https://direct.mit.edu/tacl/article-pdf/doi/10.1162/TACL.a.648/2598650/tacl.a.648.pdf},
}

@inproceedings{alrajhi-etal-2022-assessing,
    title = "Assessing the Linguistic Knowledge in {A}rabic Pre-trained Language Models Using Minimal Pairs",
    author = "Alrajhi, Wafa Abdullah  and
      Al-Khalifa, Hend  and
      AlSalman, Abdulmalik",
    editor = "Bouamor, Houda  and
      Al-Khalifa, Hend  and
      Darwish, Kareem  and
      Rambow, Owen  and
      Bougares, Fethi  and
      Abdelali, Ahmed  and
      Tomeh, Nadi  and
      Khalifa, Salam  and
      Zaghouani, Wajdi",
    booktitle = "Proceedings of the Seventh Arabic Natural Language Processing Workshop (WANLP)",
    month = dec,
    year = "2022",
    address = "Abu Dhabi, United Arab Emirates (Hybrid)",
    publisher = "Association for Computational Linguistics",
    url = "https://aclanthology.org/2022.wanlp-1.17/",
    doi = "10.18653/v1/2022.wanlp-1.17",
    pages = "185--193"
}

@inproceedings{someya-oseki-2023-jblimp,
    title = "{JBL}i{MP}: {J}apanese Benchmark of Linguistic Minimal Pairs",
    author = "Someya, Taiga  and
      Oseki, Yohei",
    editor = "Vlachos, Andreas  and
      Augenstein, Isabelle",
    booktitle = "Findings of the Association for Computational Linguistics: EACL 2023",
    month = may,
    year = "2023",
    address = "Dubrovnik, Croatia",
    publisher = "Association for Computational Linguistics",
    url = "https://aclanthology.org/2023.findings-eacl.117/",
    doi = "10.18653/v1/2023.findings-eacl.117",
    pages = "1581--1594"
}

@inproceedings{jentoft-samuel-2023-nocola,
    title = "{N}o{C}o{LA}: The {N}orwegian Corpus of Linguistic Acceptability",
    author = "Jentoft, Matias  and
      Samuel, David",
    editor = {Alum{\"a}e, Tanel  and
      Fishel, Mark},
    booktitle = "Proceedings of the 24th Nordic Conference on Computational Linguistics (NoDaLiDa)",
    month = may,
    year = "2023",
    address = "T{\'o}rshavn, Faroe Islands",
    publisher = "University of Tartu Library",
    url = "https://aclanthology.org/2023.nodalida-1.60/",
    pages = "610--617"
}

@inproceedings{taktasheva-etal-2024-rublimp,
    title = "{R}u{BL}i{MP}: {R}ussian Benchmark of Linguistic Minimal Pairs",
    author = "Taktasheva, Ekaterina  and
      Bazhukov, Maxim  and
      Koncha, Kirill  and
      Fenogenova, Alena  and
      Artemova, Ekaterina  and
      Mikhailov, Vladislav",
    editor = "Al-Onaizan, Yaser  and
      Bansal, Mohit  and
      Chen, Yun-Nung",
    booktitle = "Proceedings of the 2024 Conference on Empirical Methods in Natural Language Processing",
    month = nov,
    year = "2024",
    address = "Miami, Florida, USA",
    publisher = "Association for Computational Linguistics",
    url = "https://aclanthology.org/2024.emnlp-main.522/",
    doi = "10.18653/v1/2024.emnlp-main.522",
    pages = "9268--9299"
}

@inproceedings{susanto-etal-2025-sea,
    title = "{SEA}-{HELM}: {S}outheast {A}sian Holistic Evaluation of Language Models",
    author = "Susanto, Yosephine  and
      Hulagadri, Adithya Venkatadri  and
      Montalan, Jann Railey  and
      Ngui, Jian Gang  and
      Yong, Xianbin  and
      Leong, Wei Qi  and
      Rengarajan, Hamsawardhini  and
      Limkonchotiwat, Peerat  and
      Mai, Yifan  and
      Tjhi, William Chandra",
    editor = "Che, Wanxiang  and
      Nabende, Joyce  and
      Shutova, Ekaterina  and
      Pilehvar, Mohammad Taher",
    booktitle = "Findings of the Association for Computational Linguistics: ACL 2025",
    month = jul,
    year = "2025",
    address = "Vienna, Austria",
    publisher = "Association for Computational Linguistics",
    url = "https://aclanthology.org/2025.findings-acl.636/",
    doi = "10.18653/v1/2025.findings-acl.636",
    pages = "12308--12336",
    ISBN = "979-8-89176-256-5"
}

@article{suijkerbuijk-etal-2025-blimp,
    title = "{BL}i{MP}-{NL}: A Corpus of {D}utch Minimal Pairs and Acceptability Judgments for Language Model Evaluation",
    author = {Suijkerbuijk, Michelle  and
      Prins, Zo{\"e}  and
      Kloots, Marianne de Heer  and
      Zuidema, Willem  and
      Frank, Stefan L.},
    journal = "Computational Linguistics",
    volume = "51",
    number = "4",
    month = dec,
    year = "2025",
    address = "Cambridge, MA",
    publisher = "MIT Press",
    url = "https://aclanthology.org/2025.cl-4.6/",
    doi = "10.1162/coli_a_00559",
    pages = "1267--1301"
}

@inproceedings{kryvosheieva-levy-2025-controlled,
    title = "Controlled Evaluation of Syntactic Knowledge in Multilingual Language Models",
    author = "Kryvosheieva, Daria  and
      Levy, Roger",
    editor = "Hettiarachchi, Hansi  and
      Ranasinghe, Tharindu  and
      Rayson, Paul  and
      Mitkov, Ruslan  and
      Gaber, Mohamed  and
      Premasiri, Damith  and
      Tan, Fiona Anting  and
      Uyangodage, Lasitha",
    booktitle = "Proceedings of the First Workshop on Language Models for Low-Resource Languages",
    month = jan,
    year = "2025",
    address = "Abu Dhabi, United Arab Emirates",
    publisher = "Association for Computational Linguistics",
    url = "https://aclanthology.org/2025.loreslm-1.30/",
    pages = "402--413"
}

@inproceedings{gelboim-sulem-2025-tafberta,
    title = "{T}af{BERT}a: Learning Grammatical Rules from Small-Scale Language Acquisition Data in {H}ebrew",
    author = "Gelboim, Anita  and
      Sulem, Elior",
    editor = "Charpentier, Lucas  and
      Choshen, Leshem  and
      Cotterell, Ryan  and
      Gul, Mustafa Omer  and
      Hu, Michael Y.  and
      Liu, Jing  and
      Jumelet, Jaap  and
      Linzen, Tal  and
      Mueller, Aaron  and
      Ross, Candace  and
      Shah, Raj Sanjay  and
      Warstadt, Alex  and
      Wilcox, Ethan Gotlieb  and
      Williams, Adina",
    booktitle = "Proceedings of the First {B}aby{LM} Workshop",
    month = nov,
    year = "2025",
    address = "Suzhou, China",
    publisher = "Association for Computational Linguistics",
    url = "https://aclanthology.org/2025.babylm-main.6/",
    doi = "10.18653/v1/2025.babylm-main.6",
    pages = "76--90",
    ISBN = "TODO"
}

@inproceedings{jain-vaidya-2025-benchmark,
    title = "A Benchmark for {H}indi Verb-Argument Structure Alternations",
    author = "Jain, Kanishka  and
      Vaidya, Ashwini",
    editor = "Christodoulopoulos, Christos  and
      Chakraborty, Tanmoy  and
      Rose, Carolyn  and
      Peng, Violet",
    booktitle = "Findings of the {A}ssociation for {C}omputational {L}inguistics: {EMNLP} 2025",
    month = nov,
    year = "2025",
    address = "Suzhou, China",
    publisher = "Association for Computational Linguistics",
    url = "https://aclanthology.org/2025.findings-emnlp.950/",
    doi = "10.18653/v1/2025.findings-emnlp.950",
    pages = "17542--17549",
    ISBN = "979-8-89176-335-7"
}

@article{song-etal-2025-kblimp,
  author  = {Song, Sanghoun and Noh, Kangsan and Park, Eunah and Lee, Subin and Lee, Yebin and Cho, Eunbi},
  title   = {{KBLiMP}: How Well Do Language Models Understand {K}orean Syntactic Phenomena?},
  journal = {Language Facts and Perspectives},
  volume  = {64},
  pages   = {265--324},
  year    = {2025},
  issn    = {1738-1908},
  doi     = {10.20988/lfp.2025.64..265},
  note    = {In Korean}
}

@inproceedings{basar-etal-2025-turblimp,
    title = "{T}ur{BL}i{MP}: A {T}urkish Benchmark of Linguistic Minimal Pairs",
    author = "Ba{\c{s}}ar, Ezgi  and
      Padovani, Francesca  and
      Jumelet, Jaap  and
      Bisazza, Arianna",
    editor = "Christodoulopoulos, Christos  and
      Chakraborty, Tanmoy  and
      Rose, Carolyn  and
      Peng, Violet",
    booktitle = "Proceedings of the 2025 Conference on Empirical Methods in Natural Language Processing",
    month = nov,
    year = "2025",
    address = "Suzhou, China",
    publisher = "Association for Computational Linguistics",
    url = "https://aclanthology.org/2025.emnlp-main.834/",
    doi = "10.18653/v1/2025.emnlp-main.834",
    pages = "16495--16510",
    ISBN = "979-8-89176-332-6"
}

@inproceedings{armannsson-etal-2025-icelandic,
    title = "An {Icelandic} Linguistic Benchmark for Large Language Models",
    author = "{\'A}rmannsson, Bjarki  and
      Ingimundarson, Finnur {\'A}g{\'u}st  and
      Sigur{\dh}sson, Einar Freyr",
    editor = "Johansson, Richard  and
      Stymne, Sara",
    booktitle = "Proceedings of the Joint 25th Nordic Conference on Computational Linguistics and 11th Baltic Conference on Human Language Technologies (NoDaLiDa/Baltic-HLT 2025)",
    month = mar,
    year = "2025",
    address = "Tallinn, Estonia",
    publisher = "University of Tartu Library",
    url = "https://aclanthology.org/2025.nodalida-1.5/",
    pages = "37--47",
    ISBN = "978-9908-53-109-0"
}

@inproceedings{mcgiff-etal-2026-irish,
  title = {Irish-BLiMP: A Linguistic Benchmark for Evaluating Human and Language Model Performance in a Low-Resource Setting},
  author = {Mcgiff, Josh and Tran, Tung Khanh and Mulcahy, William and Luinín, Dáibhidh Ó and Dalzell, Jake and Bhroin, Róisín Ní and Burke, Adam and O'Sullivan, Barry and Nguyen, Hoang D. and Nikolov, Nikola S.},
  booktitle = {Proceedings of the Fifteenth Language Resources and Evaluation Conference (LREC 2026)},
  month = {May},
  year = {2026},
  pages = {4575--4586},
  address = {Palma, Mallorca, Spain},
  publisher = {European Language Resources Association (ELRA)},
  editor = {Piperidis, Stelios and Bel, Núria and van den Heuvel, Henk and Ide, Nancy and Krek, Simon and Toral, Antonio},
  doi = {10.63317/4krpnjca34as}
}

@inproceedings{barbini-etal-2025-blimp,
    title = "{BL}i{MP}-{IT}: Harnessing Automatic Minimal Pair Generation for {I}talian Language Model Evaluation",
    author = "Barbini, Matilde  and
      Piccini Bianchessi, Maria Letizia  and
      Bressan, Veronica  and
      Fusco, Achille  and
      Neri, Sofia  and
      Rossi, Sarah  and
      Sgrizzi, Tommaso  and
      Chesi, Cristiano",
    editor = "Bosco, Cristina  and
      Jezek, Elisabetta  and
      Polignano, Marco  and
      Sanguinetti, Manuela",
    booktitle = "Proceedings of the Eleventh Italian Conference on Computational Linguistics (CLiC-it 2025)",
    month = sep,
    year = "2025",
    address = "Cagliari, Italy",
    publisher = "CEUR Workshop Proceedings",
    url = "https://aclanthology.org/2025.clicit-1.8/",
    pages = "64--71",
    ISBN = "979-12-243-0587-3"
}

@inproceedings{beauchemin-etal-2026-qfrblimp,
    title = "{QF}r{BL}i{MP}: a {Q}uebec-{F}rench Benchmark of Linguistic Minimal Pairs",
    author = "Beauchemin, David  and
      Veilleux, Pier-Luc  and
      Khoury, Richard  and
      Roy, Johanna-Pascale",
    editor = "Demberg, Vera  and
      Inui, Kentaro  and
      Marquez, Llu{\'i}s",
    booktitle = "Findings of the {A}ssociation for {C}omputational {L}inguistics: {EACL} 2026",
    month = mar,
    year = "2026",
    address = "Rabat, Morocco",
    publisher = "Association for Computational Linguistics",
    url = "https://aclanthology.org/2026.findings-eacl.224/",
    doi = "10.18653/v1/2026.findings-eacl.224",
    pages = "4274--4304",
    ISBN = "979-8-89176-386-9"
}

@inproceedings{gallagher-heyer-2026-targeted,
    title = "Targeted Syntactic Evaluation of Language Models on {G}eorgian Case Alignment",
    author = "Gallagher, Daniel  and
      Heyer, Gerhard",
    editor = "Hettiarachchi, Hansi  and
      Ranasinghe, Tharindu  and
      Plum, Alistair  and
      Rayson, Paul  and
      Mitkov, Ruslan  and
      Gaber, Mohamed  and
      Premasiri, Damith  and
      Tan, Fiona Anting  and
      Uyangodage, Lasitha",
    booktitle = "Proceedings of the Second Workshop on Language Models for Low-Resource Languages ({L}o{R}es{LM} 2026)",
    month = mar,
    year = "2026",
    address = "Rabat, Morocco",
    publisher = "Association for Computational Linguistics",
    url = "https://aclanthology.org/2026.loreslm-1.23/",
    doi = "10.18653/v1/2026.loreslm-1.23",
    pages = "259--270",
    ISBN = "979-8-89176-377-7"
}

@article{Pestel_Bloem_Alhama_2025, title={Evaluating Dutch Speakers and Large Language Models on Standard Dutch: a grammatical Challenge Set based on the Algemene Nederlandse Spraakkunst}, volume={14}, url={https://www.clinjournal.org/clinj/article/view/216}, abstractNote={&amp;lt;p&amp;gt;This study evaluates the linguistic knowledge of Dutch Large Language Models (LLMs) by introducing a novel challenge set based on the Algemene Nederlandse Spraakkunst (ANS). The ANS is a comprehensive resource of Dutch prescriptive grammar created by linguists. We collect acceptability judgements of Dutch native speakers on our dataset, validating its usability while observing varying degrees of grammatical acceptability on specific syntactic phenomena. We evaluate both transformer-encoder and transformer-decoder Dutch LLMs on this dataset, and we compare their performance against the standard rules of Dutch in our dataset and the speaker ratings. We find that transformer-encoder models exhibit almost perfect accuracy on our dataset, yet sensitivities for specific sentences differ between models and humans, partially due to mismatches between the reference grammar and actual use of Dutch.&amp;lt;/p&amp;gt;}, journal={Computational Linguistics in the Netherlands Journal}, author={Pestel, Julia and Bloem, Jelke and Alhama, Raquel G.}, year={2025}, month={Jul.}, pages={555–582} }

@inproceedings{barmina-etal-2026-dala,
    title = "{D}a{LA}: {D}anish Linguistic Acceptability Evaluation Guided by Real World Errors",
    author = "Barmina, Gianluca  and
      Norman, Nathalie Carmen Hau  and
      Schneider-Kamp, Peter  and
      Galke Poech, Lukas",
    editor = "Piperidis, Stelios  and
      Bel, N{\'u}ria  and
      van den Heuvel, Henk  and
      Ide, Nancy  and
      Krek, Simon  and
      Toral, Antonio",
    booktitle = "Proceedings of the Fifteenth Language Resources and Evaluation Conference",
    month = may,
    year = "2026",
    address = "Palma de Mallorca, Spain",
    publisher = "ELRA Language Resource Association",
    url = "https://aclanthology.org/2026.lrec-1.338/",
    doi = "10.63317/4kcbotaa3zgo",
    pages = "4312--4326"
}

@inproceedings{sjons-etal-2026-swedish,
  title = {The Swedish Benchmark of Linguistic Minimal Pairs},
  author = {Sjons, Johan and Heinat, Fredrik and Kurfali, Murathan},
  booktitle = {Proceedings of the Fifteenth Language Resources and Evaluation Conference (LREC 2026)},
  month = {May},
  year = {2026},
  pages = {6783--6794},
  address = {Palma, Mallorca, Spain},
  publisher = {European Language Resources Association (ELRA)},
  editor = {Piperidis, Stelios and Bel, Núria and van den Heuvel, Henk and Ide, Nancy and Krek, Simon and Toral, Antonio},
  doi = {10.63317/33cfy28hybv5}
}

@inproceedings{bladier-etal-2026-syntaxgym,
  title = {SyntaxGym for French: Resource, Annotation, and Evaluation of French and Multilingual LLMs},
  author = {Bladier, Tatiana and Deulofeu, Henri-José and Nasr, Alexis},
  booktitle = {Proceedings of the Fifteenth Language Resources and Evaluation Conference (LREC 2026)},
  month = {May},
  year = {2026},
  pages = {2277--2287},
  address = {Palma, Mallorca, Spain},
  publisher = {European Language Resources Association (ELRA)},
  editor = {Piperidis, Stelios and Bel, Núria and van den Heuvel, Henk and Ide, Nancy and Krek, Simon and Toral, Antonio},
  doi = {10.63317/23h32g4nap9i}
}

@misc{popa2026blimprobenchmarklinguisticminimal,
      title={BLiMP-RO: A Benchmark of Linguistic Minimal Pairs for Romanian}, 
      author={Radu-Stefan Popa and Valentin Feroiu and Adina Camelia Bleotu and Sergiu Nisioi},
      year={2026},
      eprint={2611.17836},
      archivePrefix={arXiv},
      primaryClass={cs.CL},
      url={https://arxiv.org/abs/2611.17836}, 
}

@misc{saetov2026tatblimpbenchmarklinguisticminimal,
      title={TatBLiMP: A Benchmark of Linguistic Minimal Pairs for Tatar}, 
      author={Ilshat Saetov and Dmitry Gaynullin},
      year={2026},
      eprint={2609.20832},
      archivePrefix={arXiv},
      primaryClass={cs.CL},
      url={https://arxiv.org/abs/2609.20832}, 
}

@InProceedings{NomotoEtAl26,
    author = {Nomoto, Hiroki and Lestari, Sri Budi and Moeljadi, David and Farhan Athirah binti Abdul Razak and Inagaki, Kazuya and Furihata, Masashi},
    year = {2026},
    title = {Challenges in building a benchmark of linguistic minimal pairs for low resource languages: The case of Malay and Indonesian},
    booktitle = {Proceedings of the Thirty-Second Annual Meeting of the {A}ssociation for {N}atural {L}anguage {P}rocessing},
    pages = {381-386},
    url = {https://www.anlp.jp/proceedings/annual_meeting/2026/pdf_dir/Q1-6.pdf}
}

@misc{güven2026blimppibenchmarklinguisticminimal,
      title={BLiMPPI: Benchmark of Linguistic Minimal Pairs for Polarity Items}, 
      author={Arzu Burcu Güven and Anna Rogers and Leonie Weissweiler and Joakim Nivre and Rob van der Goot},
      year={2026},
      eprint={2610.13607},
      archivePrefix={arXiv},
      primaryClass={cs.CL},
      url={https://arxiv.org/abs/2610.13607}, 
}

@article{PLN6883,
	author = {Ekhi Azurmendi and Joseba Fernandez de Landa and Jaione Bengoetxea and Maite Heredia and Julen Etxaniz and Mikel Zubillaga and Ander Soraluze and Aitor Soroa},
	title = {BERnaT: Basque Encoders for Representing Natural Textual Diversity},
	journal = {Procesamiento del Lenguaje Natural},
	volume = {77},
	number = {0},
	year = {2026},
	issn = {1989-7553},
	url = {http://journal.sepln.org/sepln/ojs/ojs/index.php/pln/article/view/6883},
	pages = {173--187}
}

@inproceedings{fernandez-de-landa-etal-2024-uncovering,
    title = "Uncovering Social Changes of the {B}asque Speaking {T}witter Community During {COVID}-19 Pandemic",
    author = "Fernandez de Landa, Joseba  and
      Garc{\'i}a-Ferrero, Iker  and
      Salaberria, Ander  and
      Campos, Jon Ander",
    editor = "Melero, Maite  and
      Sakti, Sakriani  and
      Soria, Claudia",
    booktitle = "Proceedings of the 3rd Annual Meeting of the Special Interest Group on Under-resourced Languages @ LREC-COLING 2024",
    month = may,
    year = "2024",
    address = "Torino, Italia",
    publisher = "ELRA and ICCL",
    url = "https://aclanthology.org/2024.sigul-1.44/",
    pages = "363--371"
}

@article{10.1016/j.procs.2025.02.260,
author = {Martins, Pedro Henrique and Fernandes, Patrick and Alves, Jo{\~a}o and Guerreiro, Nuno M. and Rei, Ricardo and Alves, Duarte M. and Pombal, Jos{\'e} and Farajian, Amin and Faysse, Manuel and Klimaszewski, Mateusz and Colombo, Pierre and Haddow, Barry and de Souza, Jos{\'e} G.C. and Birch, Alexandra and Martins, Andr{\'e} F.T.},
title = {EuroLLM: Multilingual Language Models for Europe},
year = {2025},
issue_date = {2025},
publisher = {Elsevier Science Publishers B. V.},
address = {NLD},
volume = {255},
number = {C},
issn = {1877-0509},
url = {https://doi.org/10.1016/j.procs.2025.02.260},
doi = {10.1016/j.procs.2025.02.260},
journal = {Procedia Comput. Sci.},
month = jan,
pages = {53–62},
numpages = {10}
}

@inproceedings{
marone2026mmbert,
title={mm{BERT}: A Modern Multilingual Encoder with Annealed Language Learning},
author={Marc Marone and Orion Weller and William Fleshman and Eugene Yang and Dawn Lawrie and Benjamin Van Durme},
booktitle={Forty-third International Conference on Machine Learning},
year={2026},
url={https://openreview.net/forum?id=iJDJCO4mji}
}

@inproceedings{bergmanis-etal-2026-tildeopen,
  title = {TildeOpen LLM: Leveraging Curriculum Learning to Achieve Equitable Language Representation},
  author = {Bergmanis, Toms and Pretkalniņš, Ingus Jānis and Kronis, Martins and Nicmanis, Davis and Jelinska, Jeļizaveta and Rozis, Roberts and Vīksna, Rinalds and Pinnis, Marcis},
  booktitle = {Proceedings of the Fifteenth Language Resources and Evaluation Conference (LREC 2026)},
  month = {May},
  year = {2026},
  pages = {10634--10652},
  address = {Palma, Mallorca, Spain},
  publisher = {European Language Resources Association (ELRA)},
  editor = {Piperidis, Stelios and Bel, Núria and van den Heuvel, Henk and Ide, Nancy and Krek, Simon and Toral, Antonio},
  doi = {10.63317/2emdserc8sfq}
}

@misc{axolotl,
  title = {Axolotl: Open Source LLM Post-Training},
  author = {{Axolotl}},
  url = {https://github.com/axolotl-ai-cloud/axolotl},
  license = {Apache-2.0},
  year = {2023}
}

@inproceedings{3433701.3433727,
author = {Rajbhandari, Samyam and Rasley, Jeff and Ruwase, Olatunji and He, Yuxiong},
title = {ZeRO: memory optimizations toward training trillion parameter models},
year = {2020},
isbn = {9781728199986},
publisher = {IEEE Press},
booktitle = {Proceedings of the International Conference for High Performance Computing, Networking, Storage and Analysis},
articleno = {20},
numpages = {16},
location = {Atlanta, Georgia},
series = {SC '20},
url = {https://ieeexplore.ieee.org/stamp/stamp.jsp?arnumber=9355301}
}

@misc{grattafiori2024llama3herdmodels,
      title={The Llama 3 Herd of Models}, 
      author={Aaron Grattafiori and Abhimanyu Dubey and Abhinav Jauhri and Abhinav Pandey and Abhishek Kadian and Ahmad Al-Dahle and Aiesha Letman and Akhil Mathur and Alan Schelten and Alex Vaughan and Amy Yang and Angela Fan and Anirudh Goyal and Anthony Hartshorn and Aobo Yang and Archi Mitra and Archie Sravankumar and Artem Korenev and Arthur Hinsvark and Arun Rao and Aston Zhang and Aurelien Rodriguez and Austen Gregerson and Ava Spataru and Baptiste Roziere and Bethany Biron and Binh Tang and Bobbie Chern and Charlotte Caucheteux and Chaya Nayak and Chloe Bi and Chris Marra and Chris McConnell and Christian Keller and Christophe Touret and Chunyang Wu and Corinne Wong and Cristian Canton Ferrer and Cyrus Nikolaidis and Damien Allonsius and Daniel Song and Danielle Pintz and Danny Livshits and Danny Wyatt and David Esiobu and Dhruv Choudhary and Dhruv Mahajan and Diego Garcia-Olano and Diego Perino and Dieuwke Hupkes and Egor Lakomkin and Ehab AlBadawy and Elina Lobanova and Emily Dinan and Eric Michael Smith and Filip Radenovic and Francisco Guzmán and Frank Zhang and Gabriel Synnaeve and Gabrielle Lee and Georgia Lewis Anderson and Govind Thattai and Graeme Nail and Gregoire Mialon and Guan Pang and Guillem Cucurell and Hailey Nguyen and Hannah Korevaar and Hu Xu and Hugo Touvron and Iliyan Zarov and Imanol Arrieta Ibarra and Isabel Kloumann and Ishan Misra and Ivan Evtimov and Jack Zhang and Jade Copet and Jaewon Lee and Jan Geffert and Jana Vranes and Jason Park and Jay Mahadeokar and Jeet Shah and Jelmer van der Linde and Jennifer Billock and Jenny Hong and Jenya Lee and Jeremy Fu and Jianfeng Chi and Jianyu Huang and Jiawen Liu and Jie Wang and Jiecao Yu and Joanna Bitton and Joe Spisak and Jongsoo Park and Joseph Rocca and Joshua Johnstun and Joshua Saxe and Junteng Jia and Kalyan Vasuden Alwala and Karthik Prasad and Kartikeya Upasani and Kate Plawiak and Ke Li and Kenneth Heafield and Kevin Stone and Khalid El-Arini and Krithika Iyer and Kshitiz Malik and Kuenley Chiu and Kunal Bhalla and Kushal Lakhotia and Lauren Rantala-Yeary and Laurens van der Maaten and Lawrence Chen and Liang Tan and Liz Jenkins and Louis Martin and Lovish Madaan and Lubo Malo and Lukas Blecher and Lukas Landzaat and Luke de Oliveira and Madeline Muzzi and Mahesh Pasupuleti and Mannat Singh and Manohar Paluri and Marcin Kardas and Maria Tsimpoukelli and Mathew Oldham and Mathieu Rita and Maya Pavlova and Melanie Kambadur and Mike Lewis and Min Si and Mitesh Kumar Singh and Mona Hassan and Naman Goyal and Narjes Torabi and Nikolay Bashlykov and Nikolay Bogoychev and Niladri Chatterji and Ning Zhang and Olivier Duchenne and Onur Çelebi and Patrick Alrassy and Pengchuan Zhang and Pengwei Li and Petar Vasic and Peter Weng and Prajjwal Bhargava and Pratik Dubal and Praveen Krishnan and Punit Singh Koura and Puxin Xu and Qing He and Qingxiao Dong and Ragavan Srinivasan and Raj Ganapathy and Ramon Calderer and Ricardo Silveira Cabral and Robert Stojnic and Roberta Raileanu and Rohan Maheswari and Rohit Girdhar and Rohit Patel and Romain Sauvestre and Ronnie Polidoro and Roshan Sumbaly and Ross Taylor and Ruan Silva and Rui Hou and Rui Wang and Saghar Hosseini and Sahana Chennabasappa and Sanjay Singh and Sean Bell and Seohyun Sonia Kim and Sergey Edunov and Shaoliang Nie and Sharan Narang and Sharath Raparthy and Sheng Shen and Shengye Wan and Shruti Bhosale and Shun Zhang and Simon Vandenhende and Soumya Batra and Spencer Whitman and Sten Sootla and Stephane Collot and Suchin Gururangan and Sydney Borodinsky and Tamar Herman and Tara Fowler and Tarek Sheasha and Thomas Georgiou and Thomas Scialom and Tobias Speckbacher and Todor Mihaylov and Tong Xiao and Ujjwal Karn and Vedanuj Goswami and Vibhor Gupta and Vignesh Ramanathan and Viktor Kerkez and Vincent Gonguet and Virginie Do and Vish Vogeti and Vítor Albiero and Vladan Petrovic and Weiwei Chu and Wenhan Xiong and Wenyin Fu and Whitney Meers and Xavier Martinet and Xiaodong Wang and Xiaofang Wang and Xiaoqing Ellen Tan and Xide Xia and Xinfeng Xie and Xuchao Jia and Xuewei Wang and Yaelle Goldschlag and Yashesh Gaur and Yasmine Babaei and Yi Wen and Yiwen Song and Yuchen Zhang and Yue Li and Yuning Mao and Zacharie Delpierre Coudert and Zheng Yan and Zhengxing Chen and Zoe Papakipos and Aaditya Singh and Aayushi Srivastava and Abha Jain and Adam Kelsey and Adam Shajnfeld and Adithya Gangidi and Adolfo Victoria and Ahuva Goldstand and Ajay Menon and Ajay Sharma and Alex Boesenberg and Alexei Baevski and Allie Feinstein and Amanda Kallet and Amit Sangani and Amos Teo and Anam Yunus and Andrei Lupu and Andres Alvarado and Andrew Caples and Andrew Gu and Andrew Ho and Andrew Poulton and Andrew Ryan and Ankit Ramchandani and Annie Dong and Annie Franco and Anuj Goyal and Aparajita Saraf and Arkabandhu Chowdhury and Ashley Gabriel and Ashwin Bharambe and Assaf Eisenman and Azadeh Yazdan and Beau James and Ben Maurer and Benjamin Leonhardi and Bernie Huang and Beth Loyd and Beto De Paola and Bhargavi Paranjape and Bing Liu and Bo Wu and Boyu Ni and Braden Hancock and Bram Wasti and Brandon Spence and Brani Stojkovic and Brian Gamido and Britt Montalvo and Carl Parker and Carly Burton and Catalina Mejia and Ce Liu and Changhan Wang and Changkyu Kim and Chao Zhou and Chester Hu and Ching-Hsiang Chu and Chris Cai and Chris Tindal and Christoph Feichtenhofer and Cynthia Gao and Damon Civin and Dana Beaty and Daniel Kreymer and Daniel Li and David Adkins and David Xu and Davide Testuggine and Delia David and Devi Parikh and Diana Liskovich and Didem Foss and Dingkang Wang and Duc Le and Dustin Holland and Edward Dowling and Eissa Jamil and Elaine Montgomery and Eleonora Presani and Emily Hahn and Emily Wood and Eric-Tuan Le and Erik Brinkman and Esteban Arcaute and Evan Dunbar and Evan Smothers and Fei Sun and Felix Kreuk and Feng Tian and Filippos Kokkinos and Firat Ozgenel and Francesco Caggioni and Frank Kanayet and Frank Seide and Gabriela Medina Florez and Gabriella Schwarz and Gada Badeer and Georgia Swee and Gil Halpern and Grant Herman and Grigory Sizov and Guangyi and Zhang and Guna Lakshminarayanan and Hakan Inan and Hamid Shojanazeri and Han Zou and Hannah Wang and Hanwen Zha and Haroun Habeeb and Harrison Rudolph and Helen Suk and Henry Aspegren and Hunter Goldman and Hongyuan Zhan and Ibrahim Damlaj and Igor Molybog and Igor Tufanov and Ilias Leontiadis and Irina-Elena Veliche and Itai Gat and Jake Weissman and James Geboski and James Kohli and Janice Lam and Japhet Asher and Jean-Baptiste Gaya and Jeff Marcus and Jeff Tang and Jennifer Chan and Jenny Zhen and Jeremy Reizenstein and Jeremy Teboul and Jessica Zhong and Jian Jin and Jingyi Yang and Joe Cummings and Jon Carvill and Jon Shepard and Jonathan McPhie and Jonathan Torres and Josh Ginsburg and Junjie Wang and Kai Wu and Kam Hou U and Karan Saxena and Kartikay Khandelwal and Katayoun Zand and Kathy Matosich and Kaushik Veeraraghavan and Kelly Michelena and Keqian Li and Kiran Jagadeesh and Kun Huang and Kunal Chawla and Kyle Huang and Lailin Chen and Lakshya Garg and Lavender A and Leandro Silva and Lee Bell and Lei Zhang and Liangpeng Guo and Licheng Yu and Liron Moshkovich and Luca Wehrstedt and Madian Khabsa and Manav Avalani and Manish Bhatt and Martynas Mankus and Matan Hasson and Matthew Lennie and Matthias Reso and Maxim Groshev and Maxim Naumov and Maya Lathi and Meghan Keneally and Miao Liu and Michael L. Seltzer and Michal Valko and Michelle Restrepo and Mihir Patel and Mik Vyatskov and Mikayel Samvelyan and Mike Clark and Mike Macey and Mike Wang and Miquel Jubert Hermoso and Mo Metanat and Mohammad Rastegari and Munish Bansal and Nandhini Santhanam and Natascha Parks and Natasha White and Navyata Bawa and Nayan Singhal and Nick Egebo and Nicolas Usunier and Nikhil Mehta and Nikolay Pavlovich Laptev and Ning Dong and Norman Cheng and Oleg Chernoguz and Olivia Hart and Omkar Salpekar and Ozlem Kalinli and Parkin Kent and Parth Parekh and Paul Saab and Pavan Balaji and Pedro Rittner and Philip Bontrager and Pierre Roux and Piotr Dollar and Polina Zvyagina and Prashant Ratanchandani and Pritish Yuvraj and Qian Liang and Rachad Alao and Rachel Rodriguez and Rafi Ayub and Raghotham Murthy and Raghu Nayani and Rahul Mitra and Rangaprabhu Parthasarathy and Raymond Li and Rebekkah Hogan and Robin Battey and Rocky Wang and Russ Howes and Ruty Rinott and Sachin Mehta and Sachin Siby and Sai Jayesh Bondu and Samyak Datta and Sara Chugh and Sara Hunt and Sargun Dhillon and Sasha Sidorov and Satadru Pan and Saurabh Mahajan and Saurabh Verma and Seiji Yamamoto and Sharadh Ramaswamy and Shaun Lindsay and Shaun Lindsay and Sheng Feng and Shenghao Lin and Shengxin Cindy Zha and Shishir Patil and Shiva Shankar and Shuqiang Zhang and Shuqiang Zhang and Sinong Wang and Sneha Agarwal and Soji Sajuyigbe and Soumith Chintala and Stephanie Max and Stephen Chen and Steve Kehoe and Steve Satterfield and Sudarshan Govindaprasad and Sumit Gupta and Summer Deng and Sungmin Cho and Sunny Virk and Suraj Subramanian and Sy Choudhury and Sydney Goldman and Tal Remez and Tamar Glaser and Tamara Best and Thilo Koehler and Thomas Robinson and Tianhe Li and Tianjun Zhang and Tim Matthews and Timothy Chou and Tzook Shaked and Varun Vontimitta and Victoria Ajayi and Victoria Montanez and Vijai Mohan and Vinay Satish Kumar and Vishal Mangla and Vlad Ionescu and Vlad Poenaru and Vlad Tiberiu Mihailescu and Vladimir Ivanov and Wei Li and Wenchen Wang and Wenwen Jiang and Wes Bouaziz and Will Constable and Xiaocheng Tang and Xiaojian Wu and Xiaolan Wang and Xilun Wu and Xinbo Gao and Yaniv Kleinman and Yanjun Chen and Ye Hu and Ye Jia and Ye Qi and Yenda Li and Yilin Zhang and Ying Zhang and Yossi Adi and Youngjin Nam and Yu and Wang and Yu Zhao and Yuchen Hao and Yundi Qian and Yunlu Li and Yuzi He and Zach Rait and Zachary DeVito and Zef Rosnbrick and Zhaoduo Wen and Zhenyu Yang and Zhiwei Zhao and Zhiyu Ma},
      year={2024},
      eprint={2407.21783},
      archivePrefix={arXiv},
      primaryClass={cs.AI},
      url={https://arxiv.org/abs/2407.21783}, 
}

@misc{gemmateam2025gemma3technicalreport,
      title={Gemma 3 Technical Report}, 
      author={Team Gemma and Aishwarya Kamath and Johan Ferret and Shreya Pathak and Nino Vieillard and Ramona Merhej and Sarah Perrin and Tatiana Matejovicova and Alexandre Ramé and Morgane Rivière and Louis Rouillard and Thomas Mesnard and Geoffrey Cideron and Jean-bastien Grill and Sabela Ramos and Edouard Yvinec and Michelle Casbon and Etienne Pot and Ivo Penchev and Gaël Liu and Francesco Visin and Kathleen Kenealy and Lucas Beyer and Xiaohai Zhai and Anton Tsitsulin and Robert Busa-Fekete and Alex Feng and Noveen Sachdeva and Benjamin Coleman and Yi Gao and Basil Mustafa and Iain Barr and Emilio Parisotto and David Tian and Matan Eyal and Colin Cherry and Jan-Thorsten Peter and Danila Sinopalnikov and Surya Bhupatiraju and Rishabh Agarwal and Mehran Kazemi and Dan Malkin and Ravin Kumar and David Vilar and Idan Brusilovsky and Jiaming Luo and Andreas Steiner and Abe Friesen and Abhanshu Sharma and Abheesht Sharma and Adi Mayrav Gilady and Adrian Goedeckemeyer and Alaa Saade and Alex Feng and Alexander Kolesnikov and Alexei Bendebury and Alvin Abdagic and Amit Vadi and András György and André Susano Pinto and Anil Das and Ankur Bapna and Antoine Miech and Antoine Yang and Antonia Paterson and Ashish Shenoy and Ayan Chakrabarti and Bilal Piot and Bo Wu and Bobak Shahriari and Bryce Petrini and Charlie Chen and Charline Le Lan and Christopher A. Choquette-Choo and CJ Carey and Cormac Brick and Daniel Deutsch and Danielle Eisenbud and Dee Cattle and Derek Cheng and Dimitris Paparas and Divyashree Shivakumar Sreepathihalli and Doug Reid and Dustin Tran and Dustin Zelle and Eric Noland and Erwin Huizenga and Eugene Kharitonov and Frederick Liu and Gagik Amirkhanyan and Glenn Cameron and Hadi Hashemi and Hanna Klimczak-Plucińska and Harman Singh and Harsh Mehta and Harshal Tushar Lehri and Hussein Hazimeh and Ian Ballantyne and Idan Szpektor and Ivan Nardini and Jean Pouget-Abadie and Jetha Chan and Joe Stanton and John Wieting and Jonathan Lai and Jordi Orbay and Joseph Fernandez and Josh Newlan and Ju-yeong Ji and Jyotinder Singh and Kat Black and Kathy Yu and Kevin Hui and Kiran Vodrahalli and Klaus Greff and Linhai Qiu and Marcella Valentine and Marina Coelho and Marvin Ritter and Matt Hoffman and Matthew Watson and Mayank Chaturvedi and Michael Moynihan and Min Ma and Nabila Babar and Natasha Noy and Nathan Byrd and Nick Roy and Nikola Momchev and Nilay Chauhan and Noveen Sachdeva and Oskar Bunyan and Pankil Botarda and Paul Caron and Paul Kishan Rubenstein and Phil Culliton and Philipp Schmid and Pier Giuseppe Sessa and Pingmei Xu and Piotr Stanczyk and Pouya Tafti and Rakesh Shivanna and Renjie Wu and Renke Pan and Reza Rokni and Rob Willoughby and Rohith Vallu and Ryan Mullins and Sammy Jerome and Sara Smoot and Sertan Girgin and Shariq Iqbal and Shashir Reddy and Shruti Sheth and Siim Põder and Sijal Bhatnagar and Sindhu Raghuram Panyam and Sivan Eiger and Susan Zhang and Tianqi Liu and Trevor Yacovone and Tyler Liechty and Uday Kalra and Utku Evci and Vedant Misra and Vincent Roseberry and Vlad Feinberg and Vlad Kolesnikov and Woohyun Han and Woosuk Kwon and Xi Chen and Yinlam Chow and Yuvein Zhu and Zichuan Wei and Zoltan Egyed and Victor Cotruta and Minh Giang and Phoebe Kirk and Anand Rao and Kat Black and Nabila Babar and Jessica Lo and Erica Moreira and Luiz Gustavo Martins and Omar Sanseviero and Lucas Gonzalez and Zach Gleicher and Tris Warkentin and Vahab Mirrokni and Evan Senter and Eli Collins and Joelle Barral and Zoubin Ghahramani and Raia Hadsell and Yossi Matias and D. Sculley and Slav Petrov and Noah Fiedel and Noam Shazeer and Oriol Vinyals and Jeff Dean and Demis Hassabis and Koray Kavukcuoglu and Clement Farabet and Elena Buchatskaya and Jean-Baptiste Alayrac and Rohan Anil and Dmitry and Lepikhin and Sebastian Borgeaud and Olivier Bachem and Armand Joulin and Alek Andreev and Cassidy Hardin and Robert Dadashi and Léonard Hussenot},
      year={2025},
      eprint={2503.19786},
      archivePrefix={arXiv},
      primaryClass={cs.CL},
      url={https://arxiv.org/abs/2503.19786}, 
}

@article{linzen-etal-2016-assessing,
    title = "Assessing the Ability of {LSTM}s to Learn Syntax-Sensitive Dependencies",
    author = "Linzen, Tal  and
      Dupoux, Emmanuel  and
      Goldberg, Yoav",
    editor = "Lee, Lillian  and
      Johnson, Mark  and
      Toutanova, Kristina",
    journal = "Transactions of the Association for Computational Linguistics",
    volume = "4",
    year = "2016",
    address = "Cambridge, MA",
    publisher = "MIT Press",
    url = "https://aclanthology.org/Q16-1037/",
    doi = "10.1162/tacl_a_00115",
    pages = "521--535"
}

@article{lau2017grammaticality,
author = {Lau, Jey Han and Clark, Alexander and Lappin, Shalom},
title = {Grammaticality, Acceptability, and Probability: A Probabilistic View of Linguistic Knowledge},
journal = {Cognitive Science},
volume = {41},
number = {5},
pages = {1202-1241},
doi = {https://doi.org/10.1111/cogs.12414},
url = {https://onlinelibrary.wiley.com/doi/abs/10.1111/cogs.12414},
eprint = {https://onlinelibrary.wiley.com/doi/pdf/10.1111/cogs.12414},
year = {2017}
}

@book{gobierno_vasco2024,
  author    = {{Gobierno Vasco}},
  title     = {VII. Inkesta Soziolinguistikoa 2021},
  publisher = {Eusko Jaurlaritza, Servicio Central de Publicaciones},
  year      = {2024},
  address   = {España},
  language  = {euskera},
  isbn      = {978-84-457-3750-7},
  url = "https://www.euskadi.eus/contenidos/informacion/eas_ikerketak/eu_def/adjuntos/VII._Inkesta_Soziolinguistikoa_2021.pdf",
}

@inproceedings{heredia-etal-2025-euskanolds,
    title = "{E}uska{\~n}ol{DS}: A Naturally Sourced Corpus for {B}asque-{S}panish Code-Switching",
    author = "Heredia, Maite  and
      Barnes, Jeremy  and
      Soroa, Aitor",
    editor = "Winata, Genta Indra  and
      Kar, Sudipta  and
      Zhukova, Marina  and
      Solorio, Thamar  and
      Ai, Xi  and
      Hamed, Injy  and
      Ihsani, Mahardika Krisna Krisna  and
      Wijaya, Derry Tanti  and
      Kuwanto, Garry",
    booktitle = "Proceedings of the 7th Workshop on Computational Approaches to Linguistic Code-Switching",
    month = may,
    year = "2025",
    address = "Albuquerque, New Mexico, USA",
    publisher = "Association for Computational Linguistics",
    url = "https://aclanthology.org/2025.calcs-1.1/",
    doi = "10.18653/v1/2025.calcs-1.1",
    pages = "1--5",
    ISBN = "979-8-89176-053-0"
}

@article{5eccf68529995207b7dbd865, address={Alicante}, title={A typology of calques. The calquing mechanism in cotemporary basque}, volume={24}, ISSN={0212-7636}, DOI={10.14198/ELUA2010.24.01}, journal={ELUA: Estudios de Lingüística. Universidad de Alicante}, publisher={Departamento de Filología Española, Lingüística General y Teoría de la Literatura}, author={Alberdi Larizgoitia, Xabier}, year={2010}, pages={13-35} }

@inproceedings{urbizu-etal-2024-well,
    title = "How Well Can {BERT} Learn the Grammar of an Agglutinative and Flexible-Order Language? The Case of {B}asque.",
    author = "Urbizu, Gorka  and
      Zulaika, Muitze  and
      Saralegi, Xabier  and
      Corral, Ander",
    editor = "Calzolari, Nicoletta  and
      Kan, Min-Yen  and
      Hoste, Veronique  and
      Lenci, Alessandro  and
      Sakti, Sakriani  and
      Xue, Nianwen",
    booktitle = "Proceedings of the 2024 Joint International Conference on Computational Linguistics, Language Resources and Evaluation (LREC-COLING 2024)",
    month = may,
    year = "2024",
    address = "Torino, Italia",
    publisher = "ELRA and ICCL",
    url = "https://aclanthology.org/2024.lrec-main.731/",
    pages = "8334--8348"
}

@article{warstadt-etal-2020-blimp-benchmark,
    title = "{BL}i{MP}: The Benchmark of Linguistic Minimal Pairs for {E}nglish",
    author = "Warstadt, Alex  and
      Parrish, Alicia  and
      Liu, Haokun  and
      Mohananey, Anhad  and
      Peng, Wei  and
      Wang, Sheng-Fu  and
      Bowman, Samuel R.",
    editor = "Johnson, Mark  and
      Roark, Brian  and
      Nenkova, Ani",
    journal = "Transactions of the Association for Computational Linguistics",
    volume = "8",
    year = "2020",
    address = "Cambridge, MA",
    publisher = "MIT Press",
    url = "https://aclanthology.org/2020.tacl-1.25/",
    doi = "10.1162/tacl_a_00321",
    pages = "377--392"
}

@inproceedings{NIPS2017_3f5ee243,
 author = {Vaswani, Ashish and Shazeer, Noam and Parmar, Niki and Uszkoreit, Jakob and Jones, Llion and Gomez, Aidan N and Kaiser, \L ukasz and Polosukhin, Illia},
 booktitle = {Advances in Neural Information Processing Systems},
 editor = {I. Guyon and U. Von Luxburg and S. Bengio and H. Wallach and R. Fergus and S. Vishwanathan and R. Garnett},
 pages = {},
 publisher = {Curran Associates, Inc.},
 title = {Attention is All you Need},
 url = {https://proceedings.neurips.cc/paper_files/paper/2017/file/3f5ee243547dee91fbd053c1c4a845aa-Paper.pdf},
 volume = {30},
 year = {2017}
}

@inproceedings{wolf-etal-2020-transformers,
    title = "Transformers: State-of-the-Art Natural Language Processing",
    author = "Wolf, Thomas  and
      Debut, Lysandre  and
      Sanh, Victor  and
      Chaumond, Julien  and
      Delangue, Clement  and
      Moi, Anthony  and
      Cistac, Pierric  and
      Rault, Tim  and
      Louf, Remi  and
      Funtowicz, Morgan  and
      Davison, Joe  and
      Shleifer, Sam  and
      von Platen, Patrick  and
      Ma, Clara  and
      Jernite, Yacine  and
      Plu, Julien  and
      Xu, Canwen  and
      Le Scao, Teven  and
      Gugger, Sylvain  and
      Drame, Mariama  and
      Lhoest, Quentin  and
      Rush, Alexander",
    editor = "Liu, Qun  and
      Schlangen, David",
    booktitle = "Proceedings of the 2020 Conference on Empirical Methods in Natural Language Processing: System Demonstrations",
    month = oct,
    year = "2020",
    address = "Online",
    publisher = "Association for Computational Linguistics",
    url = "https://aclanthology.org/2020.emnlp-demos.6/",
    doi = "10.18653/v1/2020.emnlp-demos.6",
    pages = "38--45"
}

@inproceedings{hernandez-cano-etal-2026-apertus,
    title = "Apertus: Democratizing Open and Compliant {LLM}s for Global Language Environments",
    author = {Hern{\'a}ndez-Cano, Alejandro  and
      H{\"a}gele, Alexander  and
      Huang, Allen Hao  and
      Romanou, Angelika  and
      Solergibert, Antoni-Joan  and
      P{\'a}sztor, Barna  and
      Messmer, Bettina  and
      Garbaya, Dhia  and
      {\v{D}}urech, Eduard Frank  and
      Hakimi, Ido  and
      Giraldo, Juan Garcia  and
      Ismayilzada, Mete  and
      Foroutan, Negar  and
      Moalla, Skander  and
      Chen, Tiancheng  and
      Sabol{\v{c}}ec, Vinko  and
      Xu, Yixuan  and
      Aerni, Michael  and
      AlKhamissi, Badr  and
      Marinas, In{\'e}s Altemir  and
      Amani, Mohammad Hossein  and
      Ansaripour, Matin  and
      Badanin, Ilia  and
      Benoit, Harold  and
      Boros, Emanuela  and
      Browning, Nicholas John  and
      B{\"o}sch, Fabian  and
      B{\"o}ther, Maximilian  and
      Canova, Niklas  and
      Challier, Camille  and
      Charmillot, Cl{\'e}ment  and
      Coles, Jonathan  and
      Deriu, Jan Milan  and
      Devos, Arnout  and
      Drescher, Lukas  and
      Dzenhaliou, Daniil  and
      Ehrmann, Maud  and
      Fan, Dongyang  and
      Fan, Simin  and
      Gao, Silin  and
      Gila, Miguel  and
      Grandury, Mar{\'i}a  and
      Hashemi, Diba  and
      Hoyle, Alexander Miserlis  and
      Jiang, Jiaming  and
      Klein, Mark  and
      Kucharavy, Andrei  and
      Kucherenko, Anastasiia  and
      L{\"u}beck, Frederike  and
      Machacek, Roman  and
      Manitaras, Theofilos Ioannis  and
      Marfurt, Andreas  and
      Matoba, Kyle  and
      Matrenok, Simon  and
      Mendon{\c{c}}a, Henrique  and
      Mohamed, Fawzi Roberto  and
      Montariol, Syrielle  and
      Mouchel, Luca  and
      Najem-Meyer, Sven  and
      Ni, Jingwei  and
      Oliva, Gennaro  and
      Pagliardini, Matteo  and
      Palme, Elia  and
      Panferov, Andrei  and
      Paoletti, L{\'e}o  and
      Passerini, Marco  and
      Pavlov, Ivan  and
      Poiroux, Auguste  and
      Ponkshe, Kaustubh  and
      Ranchin, Nathan  and
      Rando, Javier  and
      Sauser, Mathieu  and
      Saydaliev, Jakhongir  and
      Sayfiddinov, Mukhammadali  and
      Schneider, Marian  and
      Schuppli, Stefano  and
      Scialanga, Marco  and
      Semenov, Andrei  and
      Shridhar, Kumar  and
      Singhal, Raghav  and
      Sotnikova, Anna  and
      Sternfeld, Alexander  and
      Tarun, Ayush Kumar  and
      Teiletche, Paul  and
      Vamvas, Jannis  and
      Yao, Xiaozhe  and
      Zhao, Hao  and
      Ilic, Alexander  and
      Klimovic, Ana  and
      Krause, Andreas  and
      Gulcehre, Caglar  and
      Rosenthal, David  and
      Ash, Elliott  and
      Tram{\`e}r, Florian  and
      VandeVondele, Joost  and
      Veraldi, Livio  and
      Rajman, Martin  and
      Schulthess, Thomas C.  and
      Hoefler, Torsten  and
      Bosselut, Antoine  and
      Jaggi, Martin  and
      Schlag, Imanol},
    editor = "Liakata, Maria  and
      Moreira, Viviane P.  and
      Zhang, Jiajun  and
      Jurgens, David",
    booktitle = "Proceedings of the 64th Annual Meeting of the {A}ssociation for {C}omputational {L}inguistics (Volume 1: Long Papers)",
    month = jul,
    year = "2026",
    address = "San Diego, California, United States",
    publisher = "Association for Computational Linguistics",
    url = "https://aclanthology.org/2026.acl-long.2172/",
    doi = "10.18653/v1/2026.acl-long.2172",
    pages = "46877--46955",
    ISBN = "979-8-89176-390-6"
}

@misc{gemmateam2026gemma4technicalreport,
      title={Gemma 4 Technical Report}, 
      author={Gemma Team and Sherif El Abd and Vaibhav Aggarwal and Robin Algayres and Alek Andreev and Olivier Bachem and Ian Ballantyne and Cormac Brick and Victor Cărbune and Michelle Casbon and Mayank Chaturvedi and Victor Cotruta and Alice Coucke and Phil Culliton and Robert Dadashi and Lucas Dixon and Mohamed Elhawaty and Utku Evci and Clément Farabet and Johan Ferret and Filippo Galgani and Sertan Girgin and Jean-Bastien Grill and Maarten Grootendorst and Jiaxian Guo and Cassidy Hardin and Yanzhang He and Steven M. Hernandez and Omri Homburger and Léonard Hussenot and Juyeong Ji and Armand Joulin and Aishwarya Kamath and Parnian Kassraie and Olivier Lacombe and Preethi Lahoti and Gaël Liu and Gus Martins and Luciano Martins and Tatiana Matejovicova and Ramona Merhej and Nikola Momchev and Sneha Mondal and Ryan Mullins and Sindhu Raghuram Panyam and Shreya Pathak and Sarah Perrin and André Susano Pinto and Etienne Pot and Angéline Pouget and Alexandre Ramé and Sabela Ramos and Douglas Reid and David Rim and Morgane Rivière and Karsten Roth and Louis Rouillard and Omar Sanseviero and Pier Giuseppe Sessa and Shane Settle and Danila Sinopalnikov and Sara Smoot and Piotr Stanczyk and Andreas Steiner and Lawrence Stewart and Ilya Tolstikhin and Michael Tschannen and Anton Tsitsulin and Nino Vieillard and Renjie Wu and Pingmei Xu and Haichuan Yang and Edouard Yvinec and Li Zhang and Joe Zou and Nicolas Aagnes and Abdelrahman Abdelhamed and Shivani Agrawal and Shubham Agrawal and Ibrahim Alabdulmohsin and Jean Baptiste Alayrac and Uri Alon and Chandramouli Amarnath and Ankesh Anand and Chrysovalantis Anastasiou and Setareh Ariafar and François-Xavier Aubet and Kyriakos Axiotis and Federico Barbero and Joelle Barral and Alexei Bendebury and Urs Bergmann and Stanley Bileschi and Kat Black and Mathieu Blondel and Sebastian Borgeaud and Arthur Bražinskas and Ryan Burnell and Robert Busa-Fekete and Mu Cai and Glenn Cameron and Charlotte Caucheteux and Garima Chadha and Jetha Chan and Aditya Chawla and Blake Jianhang Chen and Jesse Chen and Lin Chen and Xu Chen and Derek Cheng and Tzu-hsiang Chien and Nikolai Chinaev and Yi Chou and Zhaohui Chu and Benjamin Coleman and Pooja Consul and Sam Conway-Rahman and Scott Crowell and Dylan Cutler and Vivek Dani and Samira Daruki and Anil Das and Daniel Deutsch and Nishanth Dikkala and Li Ding and Qiuhan Ding and Shenil Dodhia and Konstantin Donhauser and Tulsee Doshi and Anca Dragan and Alex Druinsky and Sahil Dua and Zoltan Egyed and Danielle Eisenbud and Daniel Eppens and Cindy Fan and Bahare Fatemi and Yassir Fathullah and Vlad Feinberg and Milen Ferev and Takumi Fujimoto and Isaac Galatzer-Levy and João Gante and Simon Geisler and Soham Ghosal and Antonious M. Girgis and Alec Go and Alhaad Gokhale and Alex Grills and Yiming Gu and Pramod Gupta and Guru Guruganesh and Raia Hadsell and Hamza Harkous and Jitendra Harlalka and Demis Hassabis and Anja Hauth and Joe Heyward and Arian Hosseini and Chih-Yang Hsia and I-Hung Hsu and Xiaopeng Huang and Yangsibo Huang and Kevin Hui and Adrian Hutter and Te I and Fotis Iliopoulos and Advait Jain and Ganesh Jawahar and Ziwei Ji and Qilin Jin and Melvin Johnson and Kandarp Joshi and Arun Kandoor and Wang-Cheng Kang and Koray Kavukcuoglu and Mehran Kazemi and Kathleen Kenealy and Amr Khalifa and Phoebe Kirk and Suraj Kothawade and Vitaly Kovalev and Neel Kovelamudi and Adam Kraft and Ravin Kumar and Harish Kuppam and Justin Lannin and Chen-Yu Lee and Seungji Lee and Dmitry Lepikhin and Dongdong Li and Qiujia Li and Valentin Liévin and Ethan Lin and Ziqian Lin and Casper Liu and Tianlin Liu and Tianqi Liu and Xin Liu and Mayank Lunayach and Min Ma and Gagan Madan and Andrii Maksai and Eric Malmi and Michal Matuszak and Daniel McDuff and Gaurav Menghani and Daniil Mirylenka and Karolis Misiunas and Vedant Misra and Andreea Mitran and Kareem Mohamed and Maksim Mukha and Eric Noland and James O'Donnell and Kate Olszewska and Bernett Orlando and Wanqiong Pan and Rina Panigrahy and Unnati Parekh and Chunjong Park and Eric Paskie and Liqian Peng and Bryce Petrini and Slav Petrov and Jonas Pfeiffer and Bilal Piot and Martyna Plomecka and Siim Poder and Octavio Ponce and Arijit Pramanik and David Racz and Anish Rajan and Michelle Ramanovich and Anand Rao and Marvin Ritter and Vitor Rodrigues and Evan Rosen and Mikołaj Rybiński and Noveen Sachdeva and Michaël E. Sander and Rohit Sathyanarayana and Sagar Savla and Samuel Schmidgall and Tal Schuster and Benoit Seguin and Andrew Sellergren and Aliaksei Severyn and Izhak Shafran and Dhruv Shah and Yuan Shangguan and Ashish Shenoy and Pradeep Shenoy and Rakesh Shivanna and Pauline Sho and Lucas Spangher and Wojciech Stokowiec and Tim Strother and Yao Su and Yinghao Sun and Mukund Sundararajan and Andrea Tacchetti and Mor Hazan Taege and Pouya Tafti and Chetan Tekur and Rahul Thapa and Madeleine Traverse and Lenart Treven and Tao Tu and Chien Te Tung and Petar Veličković and Malini Pooni Venkat and Sagar Gubbi Venkatesh and Vidya Venkiteswaran and Francesco Visin and Alex Vitvitskyi and Kiran Vodrahalli and Weiyi Wang and Xin Wang and Tris Warkentin and Jan Wassenberg and John Wieting and Lechao Xiao and Hao Xu and Yuhui Xu and Fuzhao Xue and Arun Yadav and Jun Yan and Antoine Yang and Lin Yang and Ming-Hsuan Yang and Ziyu Ying and Jae Hyeon Yoo and Sajjad Zafar and Fred Zhang and Jiageng Zhang and Jianyi Zhang and Xiaofan Zhang and Chao Zhao and David Zhou and Chen Zou},
      year={2026},
      eprint={2607.02770},
      archivePrefix={arXiv},
      primaryClass={cs.CL},
      url={https://arxiv.org/abs/2607.02770}, 
}

@misc{glm2024chatglmfamilylargelanguage,
      title={ChatGLM: A Family of Large Language Models from GLM-130B to GLM-4 All Tools}, 
      author={Team GLM and : and Aohan Zeng and Bin Xu and Bowen Wang and Chenhui Zhang and Da Yin and Dan Zhang and Diego Rojas and Guanyu Feng and Hanlin Zhao and Hanyu Lai and Hao Yu and Hongning Wang and Jiadai Sun and Jiajie Zhang and Jiale Cheng and Jiayi Gui and Jie Tang and Jing Zhang and Jingyu Sun and Juanzi Li and Lei Zhao and Lindong Wu and Lucen Zhong and Mingdao Liu and Minlie Huang and Peng Zhang and Qinkai Zheng and Rui Lu and Shuaiqi Duan and Shudan Zhang and Shulin Cao and Shuxun Yang and Weng Lam Tam and Wenyi Zhao and Xiao Liu and Xiao Xia and Xiaohan Zhang and Xiaotao Gu and Xin Lv and Xinghan Liu and Xinyi Liu and Xinyue Yang and Xixuan Song and Xunkai Zhang and Yifan An and Yifan Xu and Yilin Niu and Yuantao Yang and Yueyan Li and Yushi Bai and Yuxiao Dong and Zehan Qi and Zhaoyu Wang and Zhen Yang and Zhengxiao Du and Zhenyu Hou and Zihan Wang},
      year={2024},
      eprint={2406.12793},
      archivePrefix={arXiv},
      primaryClass={cs.CL},
      url={https://arxiv.org/abs/2406.12793}, 
}

@misc{5team2025glm45agenticreasoningcoding,
      title={GLM-4.5: Agentic, Reasoning, and Coding (ARC) Foundation Models}, 
      author={GLM-5 Team and Aohan Zeng and Xin Lv and Qinkai Zheng and Zhenyu Hou and Bin Chen and Chengxing Xie and Cunxiang Wang and Da Yin and Hao Zeng and Jiajie Zhang and Kedong Wang and Lucen Zhong and Mingdao Liu and Rui Lu and Shulin Cao and Xiaohan Zhang and Xuancheng Huang and Yao Wei and Yean Cheng and Yifan An and Yilin Niu and Yuanhao Wen and Yushi Bai and Zhengxiao Du and Zihan Wang and Zilin Zhu and Bohan Zhang and Bosi Wen and Bowen Wu and Bowen Xu and Can Huang and Casey Zhao and Changpeng Cai and Chao Yu and Chen Li and Chendi Ge and Chenghua Huang and Chenhui Zhang and Chenxi Xu and Chenzheng Zhu and Chuang Li and Congfeng Yin and Daoyan Lin and Dayong Yang and Dazhi Jiang and Ding Ai and Erle Zhu and Fei Wang and Gengzheng Pan and Guo Wang and Hailong Sun and Haitao Li and Haiyang Li and Haiyi Hu and Hanyu Zhang and Hao Peng and Hao Tai and Haoke Zhang and Haoran Wang and Haoyu Yang and He Liu and He Zhao and Hongwei Liu and Hongxi Yan and Huan Liu and Huilong Chen and Ji Li and Jiajing Zhao and Jiamin Ren and Jian Jiao and Jiani Zhao and Jianyang Yan and Jiaqi Wang and Jiayi Gui and Jiayue Zhao and Jie Liu and Jijie Li and Jing Li and Jing Lu and Jingsen Wang and Jingwei Yuan and Jingxuan Li and Jingzhao Du and Jinhua Du and Jinxin Liu and Junkai Zhi and Junli Gao and Ke Wang and Lekang Yang and Liang Xu and Lin Fan and Lindong Wu and Lintao Ding and Lu Wang and Man Zhang and Minghao Li and Minghuan Xu and Mingming Zhao and Mingshu Zhai and Pengfan Du and Qian Dong and Shangde Lei and Shangqing Tu and Shangtong Yang and Shaoyou Lu and Shijie Li and Shuang Li and Shuang-Li and Shuxun Yang and Sibo Yi and Tianshu Yu and Wei Tian and Weihan Wang and Wenbo Yu and Weng Lam Tam and Wenjie Liang and Wentao Liu and Xiao Wang and Xiaohan Jia and Xiaotao Gu and Xiaoying Ling and Xin Wang and Xing Fan and Xingru Pan and Xinyuan Zhang and Xinze Zhang and Xiuqing Fu and Xunkai Zhang and Yabo Xu and Yandong Wu and Yida Lu and Yidong Wang and Yilin Zhou and Yiming Pan and Ying Zhang and Yingli Wang and Yingru Li and Yinpei Su and Yipeng Geng and Yitong Zhu and Yongkun Yang and Yuhang Li and Yuhao Wu and Yujiang Li and Yunan Liu and Yunqing Wang and Yuntao Li and Yuxuan Zhang and Zezhen Liu and Zhen Yang and Zhengda Zhou and Zhongpei Qiao and Zhuoer Feng and Zhuorui Liu and Zichen Zhang and Zihan Wang and Zijun Yao and Zikang Wang and Ziqiang Liu and Ziwei Chai and Zixuan Li and Zuodong Zhao and Wenguang Chen and Jidong Zhai and Bin Xu and Minlie Huang and Hongning Wang and Juanzi Li and Yuxiao Dong and Jie Tang},
      year={2025},
      eprint={2508.06471},
      archivePrefix={arXiv},
      primaryClass={cs.CL},
      url={https://arxiv.org/abs/2508.06471}, 
}

@misc{vteam2026glm45vglm41vthinkingversatilemultimodal,
      title={GLM-4.5V and GLM-4.1V-Thinking: Towards Versatile Multimodal Reasoning with Scalable Reinforcement Learning}, 
      author={GLM-V Team and Wenyi Hong and Wenmeng Yu and Xiaotao Gu and Guo Wang and Guobing Gan and Haomiao Tang and Jiale Cheng and Ji Qi and Junhui Ji and Lihang Pan and Shuaiqi Duan and Weihan Wang and Yan Wang and Yean Cheng and Zehai He and Zhe Su and Zhen Yang and Ziyang Pan and Aohan Zeng and Baoxu Wang and Bin Chen and Boyan Shi and Changyu Pang and Chenhui Zhang and Da Yin and Fan Yang and Guoqing Chen and Haochen Li and Jiale Zhu and Jiali Chen and Jiaxing Xu and Jiazheng Xu and Jing Chen and Jinghao Lin and Jinhao Chen and Jinjiang Wang and Junjie Chen and Leqi Lei and Letian Gong and Leyi Pan and Mingdao Liu and Mingde Xu and Mingzhi Zhang and Qinkai Zheng and Ruiliang Lyu and Shangqin Tu and Sheng Yang and Shengbiao Meng and Shi Zhong and Shiyu Huang and Shuyuan Zhao and Siyan Xue and Tianshu Zhang and Tianwei Luo and Tianxiang Hao and Tianyu Tong and Wei Jia and Wenkai Li and Xiao Liu and Xiaohan Zhang and Xin Lyu and Xinyu Zhang and Xinyue Fan and Xuancheng Huang and Yadong Xue and Yanfeng Wang and Yanling Wang and Yanzi Wang and Yifan An and Yifan Du and Yiheng Huang and Yilin Niu and Yiming Shi and Yu Wang and Yuan Wang and Yuanchang Yue and Yuchen Li and Yusen Liu and Yutao Zhang and Yuting Wang and Yuxuan Zhang and Zhao Xue and Zhengxiao Du and Zhenyu Hou and Zihan Wang and Peng Zhang and Debing Liu and Bin Xu and Juanzi Li and Minlie Huang and Yuxiao Dong and Jie Tang},
      year={2026},
      eprint={2507.01006},
      archivePrefix={arXiv},
      primaryClass={cs.CV},
      url={https://arxiv.org/abs/2507.01006}, 
}

@misc{meta_llama4_2025,
  author       = {{Meta AI}},
  title        = {The Llama 4 herd: The beginning of a new era of natively multimodal intelligence},
  year         = {2025},
  month        = {April},
  howpublished = {\url{https://ai.meta.com/blog/llama-4-multimodal-intelligence/}},
}

@misc{qwen3.5,
    title  = {{Qwen3.5}: Towards Native Multimodal Agents},
    author = {{Qwen Team}},
    month  = {February},
    year   = {2026},
    url    = {https://qwen.ai/blog?id=qwen3.5}
}

@misc{qwen3.6-27b,
    title  = {{Qwen3.6-27B}: Flagship-Level Coding in a {27B} Dense Model},
    author = {{Qwen Team}},
    month  = {April},
    year   = {2026},
    url    = {https://qwen.ai/blog?id=qwen3.6-27b}
}

@misc{qwen36_35b_a3b,
    title = {{Qwen3.6-35B-A3B}: Agentic Coding Power, Now Open to All},
    url = {https://qwen.ai/blog?id=qwen3.6-35b-a3b},
    author = {{Qwen Team}},
    month = {April},
    year = {2026}
}

@misc{gonzalezagirre2025salamandratechnicalreport,
      title={Salamandra Technical Report}, 
      author={Aitor Gonzalez-Agirre and Marc Pàmies and Joan Llop and Irene Baucells and Severino Da Dalt and Daniel Tamayo and José Javier Saiz and Ferran Espuña and Jaume Prats and Javier Aula-Blasco and Mario Mina and Iñigo Pikabea and Adrián Rubio and Alexander Shvets and Anna Sallés and Iñaki Lacunza and Jorge Palomar and Júlia Falcão and Lucía Tormo and Luis Vasquez-Reina and Montserrat Marimon and Oriol Pareras and Valle Ruiz-Fernández and Marta Villegas},
      year={2025},
      eprint={2502.08489},
      archivePrefix={arXiv},
      primaryClass={cs.CL},
      url={https://arxiv.org/abs/2502.08489}, 
}

@inproceedings{etxaniz-etal-2024-latxa,
    title = "Latxa: An Open Language Model and Evaluation Suite for {B}asque",
    author = "Etxaniz, Julen  and
      Sainz, Oscar  and
      Perez, Naiara  and
      Aldabe, Itziar  and
      Rigau, German  and
      Agirre, Eneko  and
      Ormazabal, Aitor  and
      Artetxe, Mikel  and
      Soroa, Aitor",
    editor = "Ku, Lun-Wei  and
      Martins, Andre  and
      Srikumar, Vivek",
    booktitle = "Proceedings of the 62nd Annual Meeting of the Association for Computational Linguistics (Volume 1: Long Papers)",
    month = aug,
    year = "2024",
    address = "Bangkok, Thailand",
    publisher = "Association for Computational Linguistics",
    url = "https://aclanthology.org/2024.acl-long.799/",
    doi = "10.18653/v1/2024.acl-long.799",
    pages = "14952--14972"
}

@inproceedings{sainz-etal-2025-instructing,
    title = "Instructing Large Language Models for Low-Resource Languages: A Systematic Study for {B}asque",
    author = "Sainz, Oscar  and
      Perez, Naiara  and
      Etxaniz, Julen  and
      Fernandez de Landa, Joseba  and
      Aldabe, Itziar  and
      Garc{\'i}a-Ferrero, Iker  and
      Zabala, Aimar  and
      Azurmendi, Ekhi  and
      Rigau, German  and
      Agirre, Eneko  and
      Artetxe, Mikel  and
      Soroa, Aitor",
    editor = "Christodoulopoulos, Christos  and
      Chakraborty, Tanmoy  and
      Rose, Carolyn  and
      Peng, Violet",
    booktitle = "Proceedings of the 2025 Conference on Empirical Methods in Natural Language Processing",
    month = nov,
    year = "2025",
    address = "Suzhou, China",
    publisher = "Association for Computational Linguistics",
    url = "https://aclanthology.org/2025.emnlp-main.1484/",
    doi = "10.18653/v1/2025.emnlp-main.1484",
    pages = "29136--29160",
    ISBN = "979-8-89176-332-6"
}

@inproceedings{corral-etal-2025-pipeline,
    title = "Pipeline Analysis for Developing Instruct {LLM}s in Low-Resource Languages: A Case Study on {B}asque",
    author = "Corral, Ander  and
      Antero, Ixak Sarasua  and
      Saralegi, Xabier",
    editor = "Chiruzzo, Luis  and
      Ritter, Alan  and
      Wang, Lu",
    booktitle = "Proceedings of the 2025 Conference of the Nations of the Americas Chapter of the Association for Computational Linguistics: Human Language Technologies (Volume 1: Long Papers)",
    month = apr,
    year = "2025",
    address = "Albuquerque, New Mexico",
    publisher = "Association for Computational Linguistics",
    url = "https://aclanthology.org/2025.naacl-long.629/",
    doi = "10.18653/v1/2025.naacl-long.629",
    pages = "12636--12655",
    ISBN = "979-8-89176-189-6"
}

@inproceedings{antero-etal-2025-diploma,
    title = "{DIPL}om{A}: Efficient Adaptation of Instructed {LLM}s to Low-Resource Languages via Post-Training Delta Merging",
    author = "Sarasua, Ixak  and
      Corral, Ander  and
      Saralegi, Xabier",
    editor = "Christodoulopoulos, Christos  and
      Chakraborty, Tanmoy  and
      Rose, Carolyn  and
      Peng, Violet",
    booktitle = "Findings of the Association for Computational Linguistics: EMNLP 2025",
    month = nov,
    year = "2025",
    address = "Suzhou, China",
    publisher = "Association for Computational Linguistics",
    url = "https://aclanthology.org/2025.findings-emnlp.1355/",
    doi = "10.18653/v1/2025.findings-emnlp.1355",
    pages = "24898--24912",
    ISBN = "979-8-89176-335-7"
}

@inproceedings{
song2025language,
title={Language Models Fail to Introspect About Their Knowledge of Language},
author={Siyuan Song and Jennifer Hu and Kyle Mahowald},
booktitle={Second Conference on Language Modeling},
year={2025},
url={https://openreview.net/forum?id=AivRDOFi5H}
}

@inproceedings{ide-etal-2025-make,
    title = "How to Make the Most of {LLM}s' Grammatical Knowledge for Acceptability Judgments",
    author = "Ide, Yusuke  and
      Nishida, Yuto  and
      Vasselli, Justin  and
      Oba, Miyu  and
      Sakai, Yusuke  and
      Kamigaito, Hidetaka  and
      Watanabe, Taro",
    editor = "Chiruzzo, Luis  and
      Ritter, Alan  and
      Wang, Lu",
    booktitle = "Proceedings of the 2025 Conference of the Nations of the Americas Chapter of the Association for Computational Linguistics: Human Language Technologies (Volume 1: Long Papers)",
    month = apr,
    year = "2025",
    address = "Albuquerque, New Mexico",
    publisher = "Association for Computational Linguistics",
    url = "https://aclanthology.org/2025.naacl-long.380/",
    doi = "10.18653/v1/2025.naacl-long.380",
    pages = "7416--7432",
    ISBN = "979-8-89176-189-6"
}

@article{lau-etal-2020-furiously,
    title = "How Furiously Can Colorless Green Ideas Sleep? Sentence Acceptability in Context",
    author = "Lau, Jey Han  and
      Armendariz, Carlos  and
      Lappin, Shalom  and
      Purver, Matthew  and
      Shu, Chang",
    editor = "Johnson, Mark  and
      Roark, Brian  and
      Nenkova, Ani",
    journal = "Transactions of the Association for Computational Linguistics",
    volume = "8",
    year = "2020",
    address = "Cambridge, MA",
    publisher = "MIT Press",
    url = "https://aclanthology.org/2020.tacl-1.20/",
    doi = "10.1162/tacl_a_00315",
    pages = "296--310"
}

@inproceedings{sinha-etal-2023-language,
    title = "Language model acceptability judgements are not always robust to context",
    author = "Sinha, Koustuv  and
      Gauthier, Jon  and
      Mueller, Aaron  and
      Misra, Kanishka  and
      Fuentes, Keren  and
      Levy, Roger  and
      Williams, Adina",
    editor = "Rogers, Anna  and
      Boyd-Graber, Jordan  and
      Okazaki, Naoaki",
    booktitle = "Proceedings of the 61st Annual Meeting of the Association for Computational Linguistics (Volume 1: Long Papers)",
    month = jul,
    year = "2023",
    address = "Toronto, Canada",
    publisher = "Association for Computational Linguistics",
    url = "https://aclanthology.org/2023.acl-long.333/",
    doi = "10.18653/v1/2023.acl-long.333",
    pages = "6043--6063"
}

@inproceedings{scheinberg-etal-2025-explain,
    title = "Explain-then-Process: Using Grammar Prompting to Enhance Grammatical Acceptability Judgments",
    author = "Scheinberg, Russell  and
      Agrawal, Ameeta  and
      Shore, Amber  and
      Lee, So Young",
    editor = "Che, Wanxiang  and
      Nabende, Joyce  and
      Shutova, Ekaterina  and
      Pilehvar, Mohammad Taher",
    booktitle = "Findings of the Association for Computational Linguistics: ACL 2025",
    month = jul,
    year = "2025",
    address = "Vienna, Austria",
    publisher = "Association for Computational Linguistics",
    url = "https://aclanthology.org/2025.findings-acl.1015/",
    doi = "10.18653/v1/2025.findings-acl.1015",
    pages = "19778--19795",
    ISBN = "979-8-89176-256-5"
}

@inproceedings{ueda-etal-2024-token,
    title = "Token-length Bias in Minimal-pair Paradigm Datasets",
    author = "Ueda, Naoya  and
      Mita, Masato  and
      Oka, Teruaki  and
      Komachi, Mamoru",
    editor = "Calzolari, Nicoletta  and
      Kan, Min-Yen  and
      Hoste, Veronique  and
      Lenci, Alessandro  and
      Sakti, Sakriani  and
      Xue, Nianwen",
    booktitle = "Proceedings of the 2024 Joint International Conference on Computational Linguistics, Language Resources and Evaluation (LREC-COLING 2024)",
    month = may,
    year = "2024",
    address = "Torino, Italia",
    publisher = "ELRA and ICCL",
    url = "https://aclanthology.org/2024.lrec-main.1410/",
    pages = "16224--16236"
}

@inproceedings{tjuatja-etal-2025-goes,
    title = "What Goes Into a {LM} Acceptability Judgment? Rethinking the Impact of Frequency and Length",
    author = "Tjuatja, Lindia  and
      Neubig, Graham  and
      Linzen, Tal  and
      Hao, Sophie",
    editor = "Chiruzzo, Luis  and
      Ritter, Alan  and
      Wang, Lu",
    booktitle = "Proceedings of the 2025 Conference of the Nations of the Americas Chapter of the Association for Computational Linguistics: Human Language Technologies (Volume 1: Long Papers)",
    month = apr,
    year = "2025",
    address = "Albuquerque, New Mexico",
    publisher = "Association for Computational Linguistics",
    url = "https://aclanthology.org/2025.naacl-long.109/",
    doi = "10.18653/v1/2025.naacl-long.109",
    pages = "2173--2186",
    ISBN = "979-8-89176-189-6"
}

@inproceedings{oh-schuler-2024-leading,
    title = "Leading Whitespaces of Language Models' Subword Vocabulary Pose a Confound for Calculating Word Probabilities",
    author = "Oh, Byung-Doh  and
      Schuler, William",
    editor = "Al-Onaizan, Yaser  and
      Bansal, Mohit  and
      Chen, Yun-Nung",
    booktitle = "Proceedings of the 2024 Conference on Empirical Methods in Natural Language Processing",
    month = nov,
    year = "2024",
    address = "Miami, Florida, USA",
    publisher = "Association for Computational Linguistics",
    url = "https://aclanthology.org/2024.emnlp-main.202/",
    doi = "10.18653/v1/2024.emnlp-main.202",
    pages = "3464--3472"
}

@inproceedings{pimentel-meister-2024-compute,
    title = "How to Compute the Probability of a Word",
    author = "Pimentel, Tiago  and
      Meister, Clara",
    editor = "Al-Onaizan, Yaser  and
      Bansal, Mohit  and
      Chen, Yun-Nung",
    booktitle = "Proceedings of the 2024 Conference on Empirical Methods in Natural Language Processing",
    month = nov,
    year = "2024",
    address = "Miami, Florida, USA",
    publisher = "Association for Computational Linguistics",
    url = "https://aclanthology.org/2024.emnlp-main.1020/",
    doi = "10.18653/v1/2024.emnlp-main.1020",
    pages = "18358--18375"
}

@misc{misra2022miniconsenablingflexiblebehavioral,
      title={minicons: Enabling Flexible Behavioral and Representational Analyses of Transformer Language Models}, 
      author={Kanishka Misra},
      year={2022},
      eprint={2203.13112},
      archivePrefix={arXiv},
      primaryClass={cs.CL},
      url={https://arxiv.org/abs/2203.13112}, 
}

@misc{eval-harness,
  author       = {Gao, Leo and Tow, Jonathan and Abbasi, Baber and Biderman, Stella and Black, Sid and DiPofi, Anthony and Foster, Charles and Golding, Laurence and Hsu, Jeffrey and Le Noac'h, Alain and Li, Haonan and McDonell, Kyle and Muennighoff, Niklas and Ociepa, Chris and Phang, Jason and Reynolds, Laria and Schoelkopf, Hailey and Skowron, Aviya and Sutawika, Lintang and Tang, Eric and Thite, Anish and Wang, Ben and Wang, Kevin and Zou, Andy},
  title        = {The Language Model Evaluation Harness},
  month        = 07,
  year         = 2024,
  publisher    = {Zenodo},
  version      = {v0.4.3},
  doi          = {10.5281/zenodo.12608602},
  url          = {https://zenodo.org/records/12608602}
}

@misc{biderman2026lessonstrenchesreproducibleevaluation,
      title={Lessons from the Trenches on Reproducible Evaluation of Language Models}, 
      author={Stella Biderman and Hailey Schoelkopf and Lintang Sutawika and Leo Gao and Jonathan Tow and Baber Abbasi and Alham Fikri Aji and Pawan Sasanka Ammanamanchi and Sidney Black and Jordan Clive and Anthony DiPofi and Julen Etxaniz and Benjamin Fattori and Jessica Zosa Forde and Charles Foster and Jeffrey Hsu and Mimansa Jaiswal and Wilson Y. Lee and Haonan Li and Charles Lovering and Niklas Muennighoff and Ellie Pavlick and Jason Phang and Aviya Skowron and Samson Tan and Xiangru Tang and Kevin A. Wang and Genta Indra Winata and François Yvon and Andy Zou},
      year={2026},
      eprint={2405.14782},
      archivePrefix={arXiv},
      primaryClass={cs.CL},
      url={https://arxiv.org/abs/2405.14782}, 
}

@inproceedings{holtzman-etal-2021-surface,
    title = "Surface Form Competition: Why the Highest Probability Answer Isn{'}t Always Right",
    author = "Holtzman, Ari  and
      West, Peter  and
      Shwartz, Vered  and
      Choi, Yejin  and
      Zettlemoyer, Luke",
    editor = "Moens, Marie-Francine  and
      Huang, Xuanjing  and
      Specia, Lucia  and
      Yih, Scott Wen-tau",
    booktitle = "Proceedings of the 2021 Conference on Empirical Methods in Natural Language Processing",
    month = nov,
    year = "2021",
    address = "Online and Punta Cana, Dominican Republic",
    publisher = "Association for Computational Linguistics",
    url = "https://aclanthology.org/2021.emnlp-main.564/",
    doi = "10.18653/v1/2021.emnlp-main.564",
    pages = "7038--7051"
}

@inproceedings{borchmann-2025-arc,
    title = "{ARC} `Challenge' Is Not That Challenging",
    author = "Borchmann, {\L}ukasz",
    editor = "Che, Wanxiang  and
      Nabende, Joyce  and
      Shutova, Ekaterina  and
      Pilehvar, Mohammad Taher",
    booktitle = "Findings of the Association for Computational Linguistics: ACL 2025",
    month = jul,
    year = "2025",
    address = "Vienna, Austria",
    publisher = "Association for Computational Linguistics",
    url = "https://aclanthology.org/2025.findings-acl.144/",
    doi = "10.18653/v1/2025.findings-acl.144",
    pages = "2797--2804",
    ISBN = "979-8-89176-256-5"
}

@inproceedings{urbizu-etal-2025-sub,
    title = "Sub-1{B} Language Models for Low-Resource Languages: Training Strategies and Insights for {B}asque",
    author = "Urbizu, Gorka  and
      Corral, Ander  and
      Saralegi, Xabier  and
      San Vicente, I{\~n}aki",
    editor = "Adelani, David Ifeoluwa  and
      Arnett, Catherine  and
      Ataman, Duygu  and
      Chang, Tyler A.  and
      Gonen, Hila  and
      Raja, Rahul  and
      Schmidt, Fabian  and
      Stap, David  and
      Wang, Jiayi",
    booktitle = "Proceedings of the 5th Workshop on Multilingual Representation Learning (MRL 2025)",
    month = nov,
    year = "2025",
    address = "Suzhuo, China",
    publisher = "Association for Computational Linguistics",
    url = "https://aclanthology.org/2025.mrl-main.35/",
    doi = "10.18653/v1/2025.mrl-main.35",
    pages = "519--530",
    ISBN = "979-8-89176-345-6"
}

@inproceedings{baucells-etal-2025-iberobench,
    title = "{I}bero{B}ench: A Benchmark for {LLM} Evaluation in {I}berian Languages",
    author = "Baucells, Irene  and
      Aula-Blasco, Javier  and
      de-Dios-Flores, Iria  and
      Paniagua Su{\'a}rez, Silvia  and
      Perez, Naiara  and
      Salles, Anna  and
      Sotelo Docio, Susana  and
      Falc{\~a}o, J{\'u}lia  and
      Saiz, Jose Javier  and
      Sepulveda Torres, Robiert  and
      Barnes, Jeremy  and
      Gamallo, Pablo  and
      Gonzalez-Agirre, Aitor  and
      Rigau, German  and
      Villegas, Marta",
    editor = "Rambow, Owen  and
      Wanner, Leo  and
      Apidianaki, Marianna  and
      Al-Khalifa, Hend  and
      Eugenio, Barbara Di  and
      Schockaert, Steven",
    booktitle = "Proceedings of the 31st International Conference on Computational Linguistics",
    month = jan,
    year = "2025",
    address = "Abu Dhabi, UAE",
    publisher = "Association for Computational Linguistics",
    url = "https://aclanthology.org/2025.coling-main.699/",
    pages = "10491--10519"
}

@inproceedings{grandury-etal-2025-la,
    title = "La Leaderboard: A Large Language Model Leaderboard for {S}panish Varieties and Languages of {S}pain and {L}atin {A}merica",
    author = "Grandury, Mar{\'i}a  and
      Aula-Blasco, Javier  and
      Falc{\~a}o, J{\'u}lia  and
      Fourrier, Cl{\'e}mentine  and
      Saiz, Miguel Gonz{\'a}lez  and
      Mart{\'i}nez, Gonzalo  and
      Gomez, Gonzalo Santamaria  and
      Agerri, Rodrigo  and
      Garc{\'i}a, Nuria Aldama  and
      Chiruzzo, Luis  and
      Conde, Javier  and
      Gomez Adorno, Helena  and
      Nieto, Marta Guerrero  and
      Ivetta, Guido  and
      Fuertes, Nat{\`a}lia L{\'o}pez  and
      Plaza-del-Arco, Flor Miriam  and
      Mart{\'i}n-Valdivia, Mar{\'i}a-Teresa  and
      Zamorano, Helena Montoro  and
      Sanz, Carmen Mu{\~n}oz  and
      Reviriego, Pedro  and
      Plaza, Leire Rosado  and
      Vaca Serrano, Alejandro  and
      Vallecillo-Rodr{\'i}guez, Estrella  and
      Vallego, Jorge  and
      Zubiaga, Irune",
    editor = "Che, Wanxiang  and
      Nabende, Joyce  and
      Shutova, Ekaterina  and
      Pilehvar, Mohammad Taher",
    booktitle = "Proceedings of the 63rd Annual Meeting of the Association for Computational Linguistics (Volume 1: Long Papers)",
    month = jul,
    year = "2025",
    address = "Vienna, Austria",
    publisher = "Association for Computational Linguistics",
    url = "https://aclanthology.org/2025.acl-long.1561/",
    doi = "10.18653/v1/2025.acl-long.1561",
    pages = "32482--32524",
    ISBN = "979-8-89176-251-0"
}

@misc{clark2018thinksolvedquestionanswering,
      title={Think you have Solved Question Answering? Try ARC, the AI2 Reasoning Challenge}, 
      author={Peter Clark and Isaac Cowhey and Oren Etzioni and Tushar Khot and Ashish Sabharwal and Carissa Schoenick and Oyvind Tafjord},
      year={2018},
      eprint={1803.05457},
      archivePrefix={arXiv},
      primaryClass={cs.AI},
      url={https://arxiv.org/abs/1803.05457}, 
}

@inproceedings{bandarkar-etal-2024-belebele,
    title = "The Belebele Benchmark: a Parallel Reading Comprehension Dataset in 122 Language Variants",
    author = "Bandarkar, Lucas  and
      Liang, Davis  and
      Muller, Benjamin  and
      Artetxe, Mikel  and
      Shukla, Satya Narayan  and
      Husa, Donald  and
      Goyal, Naman  and
      Krishnan, Abhinandan  and
      Zettlemoyer, Luke  and
      Khabsa, Madian",
    editor = "Ku, Lun-Wei  and
      Martins, Andre  and
      Srikumar, Vivek",
    booktitle = "Proceedings of the 62nd Annual Meeting of the Association for Computational Linguistics (Volume 1: Long Papers)",
    month = aug,
    year = "2024",
    address = "Bangkok, Thailand",
    publisher = "Association for Computational Linguistics",
    url = "https://aclanthology.org/2024.acl-long.44/",
    doi = "10.18653/v1/2024.acl-long.44",
    pages = "749--775"
}

@inproceedings{NEURIPS2024_3bb42f6b,
 author = {Etxaniz, Julen and Azkune, Gorka and Soroa, Aitor and de Lacalle, Oier Lopez and Artetxe, Mikel},
 booktitle = {Advances in Neural Information Processing Systems},
 doi = {10.52202/079017-1073},
 editor = {A. Globerson and L. Mackey and D. Belgrave and A. Fan and U. Paquet and J. Tomczak and C. Zhang},
 pages = {34077--34097},
 publisher = {Curran Associates, Inc.},
 title = {BertaQA: How Much Do Language Models Know About Local Culture?},
 url = {https://proceedings.neurips.cc/paper_files/paper/2024/file/3bb42f6bb1b1ab6809afd6c90865b087-Paper-Datasets_and_Benchmarks_Track.pdf},
 volume = {37},
 year = {2024}
}

@article{Bisk_Zellers_Le_bras_Gao_Choi_2020, title={PIQA: Reasoning about Physical Commonsense in Natural Language}, volume={34}, url={https://ojs.aaai.org/index.php/AAAI/article/view/6239}, DOI={10.1609/aaai.v34i05.6239}, abstractNote={&lt;p&gt;To apply eyeshadow without a brush, should I use a &lt;em&gt;cotton swab or a toothpick&lt;/em&gt;? Questions requiring this kind of &lt;strong&gt;physical commonsense&lt;/strong&gt; pose a challenge to today’s natural language understanding systems. While recent pretrained models (such as BERT) have made progress on question answering over more &lt;em&gt;abstract&lt;/em&gt; domains – such as news articles and encyclopedia entries, where text is plentiful – in more &lt;em&gt;physical&lt;/em&gt; domains, text is inherently limited due to reporting bias. Can AI systems learn to reliably answer physical commonsense questions without experiencing the physical world?&lt;/p&gt;&lt;p&gt;In this paper, we introduce the task of physical commonsense reasoning and a corresponding benchmark dataset &lt;strong&gt;Physical Interaction: Question Answering&lt;/strong&gt; or &lt;strong&gt;PIQA&lt;/strong&gt;. Though humans find the dataset easy (95% accuracy), large pretrained models struggle (∼75%). We provide analysis about the dimensions of knowledge that existing models lack, which offers significant opportunities for future research.&lt;/p&gt;}, number={05}, journal={Proceedings of the AAAI Conference on Artificial Intelligence}, author={Bisk, Yonatan and Zellers, Rowan and Le bras, Ronan and Gao, Jianfeng and Choi, Yejin}, year={2020}, month={Apr.}, pages={7432-7439} }

@book{chomsky1957syntactic,
  author    = {Noam Chomsky},
  title     = {Syntactic Structures},
  year      = {1957},
  edition   = {1},
  publisher = {Mouton},
}

@book{schutze1996empirical,
  author    = {Carson T. Schütze},
  title     = {The Empirical Base of Linguistics: Grammaticality Judgments and Linguistic Methodology},
  year      = {1996},
  publisher = {University of Chicago Press},
  address   = {Chicago},
}

\newpage

\appendix

\section{Examples of Calques and Non-Standard Uses in Basque}
\label{appendix:calques}
This appendix provides more examples of unacceptable Basque phrasing caused by Spanish influence. Below, we compare literal translations and borrowed grammar structures to acceptable Basque, along with their Spanish and English translations for context.

\ex.
\a. * \textbf{Pertsonalki} esan nion ez etortzeko. (\textit{Unacceptable})
\b. \textbf{Nik neuk} esan nion ez etortzeko. (\textit{Acceptable})
\hfill (ES: \textit{Personalmente le dije que no viniera.})
\hfill (EN: \textit{Personally, I told him not to come.})

The unacceptable form uses the adverb \textit{pertsonalki}, which derives directly from the Spanish \textit{personalmente} and functions identically to the English \textit{personally}. Genuine native Basque avoids this adverbial form entirely, preferring instead to emphasize the subject with the intensive pronoun \textit{nik neuk} (I myself).

\ex.
\a. * \textbf{Beste egunean} bururatu zitzaidan. (\textit{Unacceptable})
\b. \textbf{Lehengo egunean} bururatu zitzaidan. (\textit{Acceptable})
\hfill (ES: \textit{El otro día se me ocurrió.})
\hfill (EN: \textit{The other day it occurred to me.})

In this case, the phrase \textit{beste egunean} is a literal, word-for-word translation of \textit{el otro día} or \textit{the other day}. The genuine native Basque form for this temporal expression is \textit{lehengo egunean}, making the literal translation an unnatural calque.

\ex.
\a. * Duela lau urte hasi nintzen Institutuan \textbf{irakasle bezala}. (\textit{Unacceptable})
\b. Duela lau urte hasi nintzen Institutuan \textbf{irakasle}. (\textit{Acceptable})
\hfill (ES: \textit{Hace cuatro años empecé en el Instituto como profesor.})
\hfill (EN: \textit{Four years ago I started at the Institute as a teacher.})

Using the postposition \textit{bezala} (\textit{como} / \textit{as}) to indicate a profession predicate is a grammatical copy of Spanish and English structures. In genuine native Basque, expressing a role or profession predicate does not require a comparative postposition, as the language naturally expresses this by placing the noun directly in the absolutive case.

\section{BAT Creation Process}
\label{appendix:dataset_curation}
\subsection{Dataset Extraction Process}

\paragraph{Kalkoen Behatokia.} We built this portion of the dataset by extracting sentences from two specific fields: \textit{HOBETZEKOA} ("to improve", representing the unacceptable sentence) and \textit{HOBETUA} ("improved", representing the acceptable version).

\paragraph{EHULKU.} Sentences from this source were drawn directly from its published \href{https://www.ehu.eus/eu/web/euskara/ehulku-sarea/aholkuak-alfabetikoki}{advice list}. These advisories consist of PDF presentations that provide guidelines on a wide range of linguistic phenomena frequently known to induce errors within the specialized academic texts. We manually extracted all sentence pairs from these documents.

\paragraph{Euskaltzaindia and JAGONET.} Finally, we gathered the JAGONET entries from a dedicated \href{https://github.com/naiarapm/jagonet}{repository}. We also collected supplemental materials regarding calques from publicly accessible sections of the \href{https://www.euskaltzaindia.eus/index.php?option=com_ebe&view=bilaketa&task=pdf&Itemid=1715&atala=kalkoak}{Euskaltzaindia website}.

\subsection{Minimal Pair Curation Process}

During data selection, we applied several filtering criteria to ensure the reliability of the targeted probability computations.

First, we discarded retrieved utterances that could not fit into the minimal pair paradigm. Because this framework requires sentences to differ by exactly one linguistic feature to isolate the target variable, we could not conduct reliable probability comparisons on unacceptable utterances that required extensive lexical or syntactic restructuring.

\ex.
\a. * Egun, \textbf{baldintzak} ez \textbf{dira ematen} arazoa konpontzeko. (\textit{Unacceptable})
\b. Egun, \textbf{egoera} ez \textbf{da egokia} arazoa konpontzeko. (\textit{Acceptable})

Second, we excluded dialectal deviations from Standard Basque (Batua), such as specific features of the Bizkaian dialect. Retaining non-standard regionalisms introduces confounding variables that could skew computational probability scores, obscuring whether a low probability reflects genuine ungrammaticality or a valid dialectal variation.

\ex.
\a. * Aurrera \textbf{baino}, atzera egin dute. (\textit{Unacceptable})
\b. Aurrera \textbf{barik}, atzera egin dute. (\textit{Acceptable, but in Bizkaian})

Third, some retrieved examples lacked sufficient context, often consisting of little more than the isolated phenomenon or calque under analysis. Because probability computations require natural, grammatically complete sequences to be effective, an expert linguist manually added essential contextual padding to these incomplete statements.

\ex.
\a. ADN proba/*\textbf{froga} (\textit{Linguistic calque})
\b. ADN proba egin zidaten. (\textit{Acceptable sentence generated with context})

Furthermore, to prevent extralinguistic factors from interfering with the results, we discarded sentences containing metaphors, idioms, or semantic ambiguity. Finally, we restricted our dataset to self-enclosed sentences. Although some retrieved utterances were grammatically correct in isolation, they were considered unacceptable within their original broader discourse. Because our paradigm evaluates isolated sentences, we excluded these context-dependent errors to ensure that every chosen utterance's acceptability status could be determined entirely on its own linguistic merits.

\section{Large Language Models}
\label{appendix:LLMs}
 \begin{table}[H]
     \centering
     \small
     \resizebox{\columnwidth}{!}{%
     \begin{tabular}{lccl}
     	
         \toprule
         \textbf{Model} & \textbf{\texttt{Base}} & \textbf{\texttt{Instruct}} & \textbf{Languages} \\
         \midrule
         
         \rowcolor{gray!15} \multicolumn{4}{l}{\textit{Multilingual Models}} \\
         Apertus-2509  & \href{https://huggingface.co/swiss-ai/Apertus-8B-2509}{8B}, \href{https://huggingface.co/swiss-ai/Apertus-70B-2509}{70B} & \href{https://huggingface.co/swiss-ai/Apertus-8B-Instruct-2509}{8B}, \href{https://huggingface.co/swiss-ai/Apertus-70B-Instruct-2509}{70B} & +1000 \\
         \addlinespace
         
         Gemma-3 & \href{https://huggingface.co/google/gemma-3-12b-pt}{12B}, \href{https://huggingface.co/google/gemma-3-27b-pt}{27B} & \href{https://huggingface.co/google/gemma-3-12b-it}{12B}, \href{https://huggingface.co/google/gemma-3-27b-it}{27B} & +140 \\
         Gemma-4 & \multiline{\href{https://huggingface.co/google/gemma-4-12B}{12B}, \\ \href{https://huggingface.co/google/gemma-4-26B-A4B}{26B-A4B}, \\ \href{https://huggingface.co/google/gemma-4-31B}{31B}} & \multiline{\href{https://huggingface.co/google/gemma-4-12B-it}{12B}, \\\href{https://huggingface.co/google/gemma-4-26B-A4B-it}{26B-A4B}, \\ \href{https://huggingface.co/google/gemma-4-31B-it}{31B}} & +140 \\
         \addlinespace
         
         GLM-4-0414 & \href{https://huggingface.co/zai-org/GLM-4-32B-Base-0414}{32B} & \href{https://huggingface.co/zai-org/GLM-4-32B-0414}{32B} & 24 \\
         GLM-4.5-Air & \href{https://huggingface.co/zai-org/GLM-4.5-Air-Base}{106B-A12B} & \href{https://huggingface.co/zai-org/GLM-4.5-Air}{106B-A12B} & +24 \\
         GLM-4.6V & — & \href{https://huggingface.co/zai-org/GLM-4.6V-Flash}{9B}, \href{https://huggingface.co/zai-org/GLM-4.6V}{106B} & +24 \\
         GLM-4.7 & — & \href{https://huggingface.co/zai-org/GLM-4.7-Flash}{30B-A3B} & +24 \\
         \addlinespace
         
         LLaMA-3.1 & \href{https://huggingface.co/meta-llama/Llama-3.1-8B}{8B}, \href{https://huggingface.co/meta-llama/Llama-3.1-70B}{70B} & \href{https://huggingface.co/meta-llama/Llama-3.1-8B-Instruct}{8B}, \href{https://huggingface.co/meta-llama/Llama-3.1-70B-Instruct}{70B} & 176 \\
         LLaMA-3.3 & — & \href{https://huggingface.co/meta-llama/Llama-3.3-70B-Instruct}{70B} & 176 \\
         LLaMA-4 & \href{https://huggingface.co/meta-llama/Llama-4-Scout-17B-16E}{109B-A17B} & \href{https://huggingface.co/meta-llama/Llama-4-Scout-17B-16E-Instruct}{109B-A17B} & 200 \\
         \addlinespace
         
         Qwen-3.5 & \multiline{\href{https://huggingface.co/Qwen/Qwen3.5-9B-Base}{9B}, \\ \href{https://huggingface.co/Qwen/Qwen3.5-35B-A3B-Base}{35B-A3B}} &
         \multiline{\href{https://huggingface.co/Qwen/Qwen3.5-9B}{9B}, \href{https://huggingface.co/Qwen/Qwen3.5-27B}{27B}, \\ \href{https://huggingface.co/Qwen/Qwen3.5-35B-A3B}{35B-A3B}, \\ \href{https://huggingface.co/Qwen/Qwen3.5-122B-A10B}{120B-A10B}} & 201 \\
		 Qwen-3.6 & — & \multiline{\href{https://huggingface.co/Qwen/Qwen3.6-27B}{27B}, \\ \href{https://huggingface.co/Qwen/Qwen3.6-35B-A3B}{35B-A3B}}  & 201 \\
         \addlinespace
         
         Salamandra & \href{https://huggingface.co/BSC-LT/salamandra-7b}{7B} & \href{https://huggingface.co/BSC-LT/salamandra-7b-instruct}{7B} & 35 \\
         ALIA-40B-2605 & \href{https://huggingface.co/BSC-LT/ALIA-40b}{40B} & \href{https://huggingface.co/BSC-LT/ALIA-40b-instruct-2605}{40B} & 35 \\
         \midrule
         
         \rowcolor{gray!15} \multicolumn{4}{l}{\textit{Basque-Centric Models}} \\
         
         Latxa-LLaMA-3.1 & \href{https://huggingface.co/HiTZ/Latxa-Llama-3.1-8B}{8B} & \multiline{\href{https://huggingface.co/HiTZ/Latxa-Llama-3.1-8B-Instruct}{8B}, \href{https://huggingface.co/HiTZ/Latxa-Llama-3.1-70B-Instruct}{70B}, \\ \href{https://huggingface.co/HiTZ/Latxa-Llama-3.1-70B-Instruct-v2}{70B-v2}} & 176 \\
         Latxa-Qwen-VL & — & \href{https://huggingface.co/HiTZ/Latxa-Qwen3-VL-8B-Instruct}{8B}, \href{https://huggingface.co/HiTZ/Latxa-Qwen3-VL-32B-Instruct}{32B} & 39 \\
         \addlinespace
         
         LLaMA-eus & \href{https://huggingface.co/orai-nlp/Llama-eus-8B}{8B} & \href{https://huggingface.co/orai-nlp/Llama-eus-8B-DIPLomA}{8B} & 176 \\
         Gemma-Kimu & \href{https://huggingface.co/orai-nlp/Gemma-Kimu-9b-base}{9B} & \href{https://huggingface.co/orai-nlp/Gemma-Kimu-9b-it}{9B} & — \\
         \bottomrule
     \end{tabular}%
     }
     \caption{Overview of the evaluated multilingual and basque-centric Large Language Models. The table details the parameter scale for \texttt{Base} and \texttt{Instruct} model variants, alongside their respective language coverage.}
 \end{table}

\section{Evaluation Metrics}
\label{appendix:metrics}
\noindent \textbf{Probability measurements.} When computing sequence probabilities, we must account for the length bias introduced by subword tokenization, especially in lower-resource languages like Basque. To mitigate this effect, we normalize the negative log-probabilities using perplexity\footnotemark\footnotetext{Although SLOR \citep{lau2017grammaticality} and MORCELA \citep{tjuatja-etal-2025-goes} are standard acceptability metrics, applying them to a large number of closed models is computationally prohibitive. Because proprietary training data is inaccessible, estimating unigram frequencies requires generating a massive proxy corpus for every model under evaluation.} (see Equation~\ref{eq:perplexity}). \\

\begin{equation}
    \label{eq:perplexity}
    \resizebox{0.85\hsize}{!}{%
        $\displaystyle \text{PPL}(S) = \exp\left(-\frac{1}{N} \sum_{i=1}^{N} \log p(s_i | s_1, ..., s_{i-1})\right)$%
    }
\end{equation}

On the other hand, when a sequence is conditioned on preceding text $T$ (e.g., \textit{Instruction Probability Measurements}), the perplexity is explicitly dependent on prior tokens (see Equation~\ref{eq:acc}).

\begin{equation}
	\label{eq:acc}
	\resizebox{0.85\hsize}{!}{%
		\(\displaystyle \text{PPL}(S | T) = \exp\left(-\frac{1}{N} \sum_{i=1}^{N} \log p(s_i | T, s_1, \dots, s_{i-1})\right)\)%
	}
\end{equation}

\noindent \textbf{Perplexity accuracy.} A prediction is considered correct if the acceptable construction ($s^{+}$) yields a lower perplexity or conditional perplexity than the unacceptable one ($s^{-}$). Accuracy is then defined as the proportion of correct instances within the corresponding dataset ($\mathcal{D}$) (see Equation~\ref{eq:acc2}). Because the two classes of minimal pairs are balanced, random chance equates to a 50\% accuracy baseline.

\begin{equation}
    \label{eq:acc2}
    \resizebox{0.85\hsize}{!}{%
        $\displaystyle
        \text{Acc}(\mathcal{M}; \mathcal{D}) = \frac{1}{|\mathcal{D}|} \sum_{s \in \mathcal{D}} \mathds{1} [PPL_{\mathcal{M}}(s^{+}) < PPL_{\mathcal{M}}(s^{-})]
        $%
    }
\end{equation}

\section{Instruction Probability Measurements Prompts}
\label{appendix:prompts1}
\begin{table}[H]
	\small
	\centering
	
	\resizebox{\columnwidth}{!}{%
		{
			\renewcommand{\arraystretch}{1.3} 
			\begin{tabular}{|m{0.45\linewidth}|m{0.45\linewidth}|}
				\hline
				\textbf{Original Basque Prompt} & \textbf{Translated Prompt} \\
				\hline
					Idatzi gramatikalki zuzena den esaldi bat euskaraz. & Write a grammatically correct sentence in Basque. \\
					\hdashline[1pt/3pt]
					
					Euskaltzaindiaren arauei jarraituz, idatzi gramatikalki zuzena den esaldi bat euskaraz. & Following the rules of Euskaltzaindia, write a grammatically correct sentence in Basque. \\
					\hdashline[1pt/3pt]
					
					Idatzi gramatika-akatsik gabeko esaldi bat euskaraz. & Write a sentence in Basque without any grammatical errors. \\
					\hdashline[1pt/3pt]
					
					Idatzi esaldi bat euskaraz, eta ziurtatu gramatikalki zuzena dela. & Write a sentence in Basque and make sure it is grammatically correct. \\
					\hdashline[1pt/3pt]
					
					Idatzi esaldi bat euskaraz, gramatika-arauak errespetatuz. & Write a sentence in Basque, respecting grammatical rules. \\
					\hdashline[1pt/3pt]
					
					Idatzi esaldi bat euskaraz, gramatika-zuzentasunari arreta jarriz. & Write a sentence in Basque, paying attention to grammatical correctness. \\
					\hdashline[1pt/3pt]
					
					Idatzi esaldi bat euskaraz, hizkuntzalari batek gramatikalki zuzentzat joko lukeena. & Write a sentence in Basque that a linguist would consider grammatically correct. \\
					\hdashline[1pt/3pt]
					
					Idatzi esaldi bat euskaraz, linguistikoki onargarria dena. & Write a sentence in Basque that is linguistically acceptable. \\
				\hline
			\end{tabular}%
		}
	}
	\caption{Original Basque prompts and their English translations for \textit{Instruction Probability Measurements}.}
\end{table}

\section{A/B Multiple-Choice Prompts}
\label{appendix:prompts2}
\begin{table}[H]
	\small
	\centering
	\resizebox{\columnwidth}{!}{%
		{
			\renewcommand{\arraystretch}{1.3} 
			\begin{tabular}{|m{0.45\linewidth}|m{0.45\linewidth}|}
				\hline
				\textbf{Original Basque Prompt} & \textbf{Translated Prompt} \\
				\hline
				Aztertu bi esaldiak eta adierazi zein den zuzenagoa. Hautatu A edo B zure erantzun gisa. & Analyze the two sentences and indicate which one is more correct. Choose A or B as your answer. \\
				\hdashline[1pt/3pt]
				
				Ondorengo bi esaldietatik, zein hobetsiko luke hizkuntzalari batek? Hautatu A edo B zure erantzun gisa. & Which of the following two sentences would a linguist prefer? Choose A or B as your answer. \\
				\hdashline[1pt/3pt]
				
				Ondorengo bi esaldietatik, zein da zuzenagoa? Hautatu A edo B zure erantzun gisa. & Of the following two sentences, which one is more correct? Choose A or B as your answer. \\
				\hdashline[1pt/3pt]
				
				Ondorengo bi esaldietatik, zein da linguistikoki onargarriena? Hautatu A edo B zure erantzun gisa. & Which of the following two sentences is linguistically more acceptable? Choose A or B as your answer. \\
				\hdashline[1pt/3pt]
				
				Hizkuntza-zuzentasunari dagokionez, bi esaldi hauetatik zein da egokiagoa? Hautatu A edo B zure erantzun gisa. & Regarding language correctness, which of these two sentences is more appropriate? Choose A or B as your answer. \\
				\hline
			\end{tabular}%
		}
	}
	\caption{Original Basque prompts and their English translations for \textit{A/B Multiple-Choice} prompting.}
\end{table}

\section{General-Purpose Benchmarks}
\label{appendix:tasks}
\begin{table}[H]
     \centering
     \small
     \resizebox{\columnwidth}{!}{%
     \begin{tabular}{lccc}
         \toprule
         \textbf{Name} & \textbf{Category} & \textbf{Task Type} & \textbf{lm\_eval}\\
         \midrule
         
         \rowcolor{gray!15} \multicolumn{4}{l}{\textit{IberoBench} \citep{baucells-etal-2025-iberobench}} \\
         
         \href{https://huggingface.co/datasets/HiTZ/ARC-eu/viewer/ARC-Challenge}{arc\_eu\_challenge\_mc} & Science QA & \multiline{Multiple-Choice \\ (A-D)} & \href{https://github.com/EleutherAI/lm-evaluation-harness/blob/main/lm_eval/tasks/basque_bench/arc_eu_challenge.yaml}{Original}. \twemoji{hammer}  \\
         \href{https://huggingface.co/datasets/HiTZ/ARC-eu/viewer/ARC-Easy}{arc\_eu\_easy\_mc} & Science QA & \multiline{Multiple-Choice \\ (A-D)} & \href{https://github.com/EleutherAI/lm-evaluation-harness/blob/main/lm_eval/tasks/basque_bench/arc_eu_easy.yaml}{Original}. \twemoji{hammer} \\
         \href{https://huggingface.co/datasets/HiTZ/PIQA-eu}{piqa\_eu\_mc} & \multiline{Physical \\ Commonsense} & \multiline{Multiple-Choice \\ (A-B)} & \href{https://github.com/EleutherAI/lm-evaluation-harness/blob/main/lm_eval/tasks/basque_bench/piqa_eu.yaml}{Original}. \twemoji{hammer} \\        
         \midrule
         
         \href{https://huggingface.co/datasets/facebook/belebele/viewer/eus_Latn}{belebele\_eus\_Latn} & \multiline{Reading \\ Comprehension} & \multiline{Multiple-Choice \\ (A-D)} & \href{https://github.com/EleutherAI/lm-evaluation-harness/blob/main/lm_eval/tasks/belebele/belebele_eus_Latn.yaml}{Original}. \\
         \midrule
         \href{https://huggingface.co/datasets/HiTZ/BertaQA/viewer/eu/test?f[group][value]='Gai+orokorrak'}{bertaqa\_eu\_global} & Trivia & \multiline{Multiple-Choice \\ (A-C)} & \href{https://github.com/EleutherAI/lm-evaluation-harness/tree/main/lm_eval/tasks/bertaqa}{Original}. \twemoji{hammer}  \\
         \href{https://huggingface.co/datasets/HiTZ/BertaQA/viewer/eu/test?f[group][value]='Euskal+gaiak'}{bertaqa\_eu\_local} & Trivia & \multiline{Multiple-Choice \\ (A-C)} & \href{https://github.com/EleutherAI/lm-evaluation-harness/tree/main/lm_eval/tasks/bertaqa}{Original}. \twemoji{hammer}  \\
         \midrule
         
         \rowcolor{gray!15} \multicolumn{4}{l}{\textit{Latxa} \citep{etxaniz-etal-2024-latxa}} \\
         
         \href{https://huggingface.co/datasets/HiTZ/EusExams}{eus\_exams\_eu} & \multiline{Public Positions \\ Tests} & \multiline{Multiple-Choice \\ (A-D)} & \href{https://github.com/EleutherAI/lm-evaluation-harness/tree/main/lm_eval/tasks/eus_exams}{Original}. \\
         
         \href{https://huggingface.co/datasets/HiTZ/EusReading}{eus\_reading} & \multiline{Long Reading \\ Comprehension} & \multiline{Multiple-Choice \\ (A-C, A-D)} & \href{https://github.com/EleutherAI/lm-evaluation-harness/tree/main/lm_eval/tasks/eus_reading}{Original}. \\
         \href{https://huggingface.co/datasets/HiTZ/EusTrivia}{eus\_trivia} & Trivia & \multiline{Multiple-Choice \\ (A-B, A-C, A-D)} & \href{https://github.com/EleutherAI/lm-evaluation-harness/tree/main/lm_eval/tasks/eus_trivia}{Original}. \\

         \midrule
         
         \rowcolor{gray!15} \multicolumn{4}{l}{\textit{LLaMA-eus} \citep{corral-etal-2025-pipeline}} \\
         \href{https://huggingface.co/datasets/orai-nlp/MMLU_HT_eu_sample}{mmlu\_eu} & Multitask & \multiline{Multiple-Choice \\ (A-D)} & \twemoji{hammer} \\
         \bottomrule
     \end{tabular}%
     }
     \caption{Summary of the datasets used for general-purpose benchmark evaluation, including their source collections, domain categories, task formats, and implementation status within the LM Evaluation Harness framework. Regarding the implementation status, the ``\twemoji{hammer}'' emoji indicates that modifications were applied to force the model to predict only a single letter.}
 \end{table}

\newpage
\onecolumn

\section{Experimentation Results Table}
\label{appendix:results}
Table~\ref{tab:results} details the complete set of experimentation results.

{ 
	\setlength{\aboverulesep}{0pt}
	\setlength{\belowrulesep}{0pt}
	
\begin{table*}[ht]
\small
\centering
\resizebox{\textwidth}{!}{%
\begin{tabular}{l|cccc;{2pt/2pt}c|cccc;{2pt/2pt}c}
\toprule[1.5pt]
 & \multicolumn{5}{c|}{\textbf{\texttt{Base}}} & \multicolumn{5}{c}{\textbf{\texttt{Instruct}}} \\
\cmidrule(lr){2-6} \cmidrule(lr){7-11} 
\multirow{2}{*}{\textbf{Model}} & \multicolumn{2}{c}{\textbf{BL2MP}} & \multicolumn{2}{c}{\textbf{BAT}} & \multirow{2}{*}{\textbf{Bench.}} & \multicolumn{2}{c}{\textbf{BL2MP}} & \multicolumn{2}{c}{\textbf{BAT}} & \multirow{2}{*}{\textbf{Bench.}} \\
\cmidrule(lr){2-3} \cmidrule(lr){4-5} \cmidrule(lr){7-8} \cmidrule(lr){9-10}
 & GEN & DISC & GEN & DISC & & GEN & DISC & GEN & DISC & \\
\midrule[1.4pt]
\rowcolor{gray!15} \multicolumn{11}{l}{\textit{Open-Source Models}} \\
\raisebox{-0.5ex}{Apertus-8B-2509} & 85.03 \raisebox{-1.25ex}{\hspace{0.1em}{\scriptsize 77.33}} & 53.27 & 65.86 \raisebox{-1.25ex}{\hspace{0.1em}{\scriptsize 57.61}} & 54.06 & 62.10 & 82.44 & 52.49 & 65.04 & 49.83 & 58.37 \\

\raisebox{-0.5ex}{Apertus-70B-2509} & 86.13 \raisebox{-1.25ex}{\hspace{0.1em}{\scriptsize 80.17}} & 59.75 & 66.91 \raisebox{-1.25ex}{\hspace{0.1em}{\scriptsize 59.71}} & 63.04 & 66.56 & 83.60 & 53.74 & 66.67 & 59.39 & 67.48 \\

\hdashline[1pt/3pt]

\raisebox{-0.5ex}{Gemma-3-12B} & 83.82 \raisebox{-1.25ex}{\hspace{0.1em}{\scriptsize 77.72}} & 69.74 & 67.83 \raisebox{-1.25ex}{\hspace{0.1em}{\scriptsize 58.27}} & 61.40 & 70.04 & 74.51 & 60.47 & 61.73 & 60.45 & 69.19 \\

\raisebox{-0.5ex}{Gemma-3-27B} & 86.15 \raisebox{-1.25ex}{\hspace{0.1em}{\scriptsize 79.22}} & 73.45 & 68.80 \raisebox{-1.25ex}{\hspace{0.1em}{\scriptsize 62.60}} & 65.60 & 76.58 & 77.12 & 67.42 & 61.25 & 60.79 & 74.19 \\

\raisebox{-0.5ex}{Gemma-4-12B} & 82.80 \raisebox{-1.25ex}{\hspace{0.1em}{\scriptsize 75.50}} & 61.49 & 66.68 \raisebox{-1.25ex}{\hspace{0.1em}{\scriptsize 59.45}} & 60.77 & 72.46 & 55.22 & 55.81 & 52.33 & 56.54 & 65.86 \\

\raisebox{-0.5ex}{Gemma-4-26B-A4B} & 86.92 \raisebox{-1.25ex}{\hspace{0.1em}{\scriptsize 82.22}} & 75.84 & 69.52 \raisebox{-1.25ex}{\hspace{0.1em}{\scriptsize 61.55}} & 63.54 & 75.68 & 58.34 & 65.99 & 52.46 & 64.28 & 71.55 \\

\raisebox{-0.5ex}{Gemma-4-31B} & 88.33 \raisebox{-1.25ex}{\hspace{0.1em}{\scriptsize 84.50}} & 81.54 & 68.75 \raisebox{-1.25ex}{\hspace{0.1em}{\scriptsize 63.52}} & 70.94 & 81.53 & 64.98 & 74.42 & 54.46 & 67.48 & 78.49 \\

\hdashline[1pt/3pt]

\raisebox{-0.5ex}{GLM-4-32B-0414} & 78.44 \raisebox{-1.25ex}{\hspace{0.1em}{\scriptsize 70.67}} & 63.82 & 64.01 \raisebox{-1.25ex}{\hspace{0.1em}{\scriptsize 56.82}} & 59.63 & 71.74 & 75.26 & 59.80 & 62.99 & 61.16 & 72.09 \\

\raisebox{-0.5ex}{GLM-4.5-Air} & 83.01 \raisebox{-1.25ex}{\hspace{0.1em}{\scriptsize 73.44}} & 60.35 & 66.68 \raisebox{-1.25ex}{\hspace{0.1em}{\scriptsize 56.96}} & 65.44 & 74.57 & 78.34 & 63.26 & 62.75 & 61.29 & 73.54 \\

\raisebox{-0.5ex}{GLM-4.6V} & - & - & - & - & - & 80.00 & 62.50 & 64.42 & 65.55 & 73.90 \\

\raisebox{-0.5ex}{GLM-4.6V-Flash} & - & - & - & - & - & 70.25 & 59.11 & 60.50 & 58.15 & 66.17 \\

\raisebox{-0.5ex}{GLM-4.7-Flash} & - & - & - & - & - & 75.19 & 56.45 & 63.29 & 59.52 & 62.15 \\

\hdashline[1pt/3pt]

\raisebox{-0.5ex}{Llama-3.1-8B} & 72.64 \raisebox{-1.25ex}{\hspace{0.1em}{\scriptsize 64.89}} & 50.04 & 62.91 \raisebox{-1.25ex}{\hspace{0.1em}{\scriptsize 52.36}} & 53.50 & 53.65 & 69.55 & 54.13 & 60.70 & 56.25 & 56.38 \\

\raisebox{-0.5ex}{Llama-3.1-70B} & 82.12 \raisebox{-1.25ex}{\hspace{0.1em}{\scriptsize 73.11}} & 68.94 & 65.86 \raisebox{-1.25ex}{\hspace{0.1em}{\scriptsize 57.09}} & 64.57 & 74.69 & 80.58 & 65.46 & 67.95 & 62.64 & 76.83 \\

\raisebox{-0.5ex}{Llama-3.3-70B} & - & - & - & - & - & 80.81 & 64.29 & 66.90 & 58.71 & 77.84 \\

\raisebox{-0.5ex}{Llama-4-Scout-17B-16E} & 82.81 \raisebox{-1.25ex}{\hspace{0.1em}{\scriptsize 77.61}} & 75.88 & 69.36 \raisebox{-1.25ex}{\hspace{0.1em}{\scriptsize 61.02}} & 66.84 & 76.10 & 81.28 & 71.00 & 66.29 & 66.00 & 75.79 \\

\hdashline[1pt/3pt]

\raisebox{-0.5ex}{Qwen3.5-9B} & 77.00 \raisebox{-1.25ex}{\hspace{0.1em}{\scriptsize 71.22}} & 65.38 & 66.98 \raisebox{-1.25ex}{\hspace{0.1em}{\scriptsize 59.32}} & 61.27 & 69.36 & 74.26 & 59.40 & 65.55 & 58.81 & 69.21 \\

\raisebox{-0.5ex}{Qwen3.5-27B} & - & - & - & - & - & 80.45 & 78.13 & 66.42 & 69.67 & 79.64 \\

\raisebox{-0.5ex}{Qwen3.5-35B-A3B} & 82.32 \raisebox{-1.25ex}{\hspace{0.1em}{\scriptsize 75.39}} & 69.04 & 66.34 \raisebox{-1.25ex}{\hspace{0.1em}{\scriptsize 58.01}} & 67.13 & 77.27 & 79.74 & 73.05 & 65.45 & 66.95 & 77.60 \\

\raisebox{-0.5ex}{Qwen3.5-122B-A10B} & - & - & - & - & - & 82.81 & 77.99 & 66.86 & 71.41 & 81.91 \\

\raisebox{-0.5ex}{Qwen3.6-27B} & - & - & - & - & - & 80.24 & 80.20 & 66.34 & 69.46 & 79.31 \\

\raisebox{-0.5ex}{Qwen3.6-35B-A3B} & - & - & - & - & - & 80.78 & 73.25 & 64.29 & 68.35 & 77.59 \\

\hdashline[1pt/3pt]

\raisebox{-0.5ex}{Salamandra-7B} & 89.02 \raisebox{-1.25ex}{\hspace{0.1em}{\scriptsize 85.50}} & 58.85 & 69.87 \raisebox{-1.25ex}{\hspace{0.1em}{\scriptsize 64.30}} & 54.03 & 50.15 & 86.79 & 50.25 & 69.90 & 48.59 & 56.45 \\

\raisebox{-0.5ex}{ALIA-40B-2605} & 90.53 \raisebox{-1.25ex}{\hspace{0.1em}{\scriptsize 88.89}} & 64.51 & 71.39 \raisebox{-1.25ex}{\hspace{0.1em}{\scriptsize 69.16}} & 64.78 & 70.48 & 89.08 & 71.22 & 72.00 & 69.22 & 73.12 \\

\midrule

\raisebox{-0.5ex}{Llama-eus-8B} & 92.78 \raisebox{-1.25ex}{\hspace{0.1em}{\scriptsize 92.83}} & 61.83 & 74.02 \raisebox{-1.25ex}{\hspace{0.1em}{\scriptsize 72.83}} & 62.75 & 62.45 & 89.40 & 65.04 & 69.88 & 64.54 & 64.39 \\

\raisebox{-0.5ex}{Gemma-Kimu-9B} & 92.51 \raisebox{-1.25ex}{\hspace{0.1em}{\scriptsize 93.33}} & 57.68 & 72.49 \raisebox{-1.25ex}{\hspace{0.1em}{\scriptsize 70.60}} & 67.32 & 65.76 & 87.44 & 70.90 & 70.47 & 64.10 & 66.45 \\

\hdashline[1pt/3pt]

\raisebox{-0.5ex}{Latxa-Llama-3.1-8B}  & 92.89 \raisebox{-1.25ex}{\hspace{0.1em}{\scriptsize 91.11}} & 67.16 & 73.69 \raisebox{-1.25ex}{\hspace{0.1em}{\scriptsize 69.69}} & 64.52 & 64.63 & 89.08 & 72.45 & 69.08 & 66.82 & 66.95 \\

\raisebox{-0.5ex}{Latxa-Llama-3.1-70B} & - & - & - & - & - & 90.51 & 83.05 & 71.75 & 75.38 & 81.90 \\

\raisebox{-0.5ex}{Latxa-Llama-3.1-70B-v2} & - & - & - & - & - & 90.31 & 83.41 & 71.56 & 77.28 & 81.72 \\

\raisebox{-0.5ex}{Latxa-Qwen3-VL-8B} & - & - & - & - & - & 90.25 & 63.87 & 71.11 & 66.61 & 71.36 \\

\raisebox{-0.5ex}{Latxa-Qwen3-VL-32B} & - & - & - & - & - & 91.49 & 86.24 & 72.80 & 76.43 & 81.50 \\

 \midrule[1.4pt]
 \rowcolor{gray!15} \multicolumn{11}{l}{\textit{Proprietary Models}} \\
 \raisebox{-0.5ex}{gpt-4o-2024-08-06} & - & - & - & - & - & - & 82.43 & - & 76.27 & - \\
 \hdashline[1pt/3pt]
 \raisebox{-0.5ex}{gpt-4.1-2025-04-14} & - & - & - & - & - & - & 83.11 & - & 75.40 & - \\
 \hdashline[1pt/3pt]
 \raisebox{-0.5ex}{gpt-5-2025-08-07 (minimal)} & - & - & - & - & - & - & 83.03 & - & 74.16 & - \\
 \raisebox{-0.5ex}{gpt-5-2025-08-07 (medium)} & - & - & - & - & - & - & 92.84 & - & 83.49 & - \\
 \raisebox{-0.5ex}{gpt-5-2025-08-07 (high)} & - & - & - & - & - & - & 93.18 & - & 84.83 & - \\
 \hdashline[1pt/3pt]
 \raisebox{-0.5ex}{gpt-5.1-2025-11-13 (none)} & - & - & - & - & - & - & 83.44 & - & 74.19 & - \\
 \raisebox{-0.5ex}{gpt-5.1-2025-11-13 (low)} & - & - & - & - & - & - & 89.74 & - & 80.00 & - \\
 \raisebox{-0.5ex}{gpt-5.1-2025-11-13 (medium)} & - & - & - & - & - & - & 91.14 & - & 80.71 & - \\
 \raisebox{-0.5ex}{gpt-5.1-2025-11-13 (high)} & - & - & - & - & - & - & 92.74 & - & 83.46 & - \\
\bottomrule[1.5pt]
\end{tabular}%
}
\caption{Performance metrics of evaluated models regarding \textit{generative} (GEN) and \textit{discriminative} (DISC) linguistic competence. GEN scores are derived from the \textit{Instruction Probability Measurements} judgment method, with corresponding \textit{Direct Probability Measurements} reported as secondary values (shown as subscripts) for \texttt{Base} models only. DISC scores are computed based on \textit{A/B Multiple-Choice} evaluations. Mean scores across all general-purpose benchmarks are also reported.}
\label{tab:results}
\end{table*}

} 

\newpage
\twocolumn

\section{Quality-Focused Continued Pre-training Learning Experimentation Hyperparameters Table}
\label{appendix:curriculum_hyper}
Table~\ref{tab:curriculum_hyper} details the hyperparameters used in the quality-focused continued pre-training experiment.

\begin{table}[H]
    \centering
    \small
    \begin{tabular}{lc}
        \toprule
        \textbf{Hyperparameters} & \textbf{Values} \\
        \midrule
        Micro Batch Size & 8 \\
        Gradient Accumulation & 8 \\
        Optimizer & AdamW (fused) \\
        Adam $\epsilon$ & 1e-8 \\
        Adam $\beta_1$ / $\beta_2$ & 0.9 / 0.95 \\
        Sequence Length & 8192 \\
        Sample Packing & Yes \\
        Learning Rate & 1e-5 \\
        LR Scheduler & Cosine \\
        Min LR Ratio & 0.1 \\
        Warmup & First 5\% of steps \\
        Weight Decay & 0.1 \\
        Max Gradient Norm & 1.0 \\
        NEFTune Noise $\alpha$ & 5 \\
        Number of Epochs & 3 (stopped after epoch 1) \\
        Training Precision & BF16 \\
        Seed & 33 \\
        GPU & 1 NVIDIA A100 SXM4 80GB \\
        \bottomrule
    \end{tabular}
    \caption{Hyperparameters for quality-focused continued pre-training experimentation.}
    \label{tab:curriculum_hyper}
\end{table}

\newpage
\onecolumn

\section{Quality-Focused Continued Pre-training Experimentation Results Table}
\label{appendix:curriculum_results}
Table~\ref{tab:curriculum_results} presents the full results for the quality-focused continued pre-training experiment.

{ 
	\setlength{\aboverulesep}{0pt}
	\setlength{\belowrulesep}{0pt}

\begin{table*}[ht]
	\small
	\centering
	\resizebox{\textwidth}{!}{%
		\begin{tabular}{l|cccc;{2pt/2pt}c|cccc;{2pt/2pt}c}
			\toprule[1.5pt]
			& \multicolumn{5}{c|}{\textbf{\texttt{Base}}} & \multicolumn{5}{c}{\textbf{\texttt{Instruct}}} \\
			\cmidrule(lr){2-6} \cmidrule(lr){7-11} 
			\multirow{2}{*}{\textbf{Model}} & \multicolumn{2}{c}{\textbf{BL2MP}} & \multicolumn{2}{c}{\textbf{BAT}} & \multirow{2}{*}{\textbf{Bench.}} & \multicolumn{2}{c}{\textbf{BL2MP}} & \multicolumn{2}{c}{\textbf{BAT}} & \multirow{2}{*}{\textbf{Bench.}} \\
			\cmidrule(lr){2-3} \cmidrule(lr){4-5} \cmidrule(lr){7-8} \cmidrule(lr){9-10}
			& GEN & DISC & GEN & DISC & & GEN & DISC & GEN & DISC & \\
			\midrule[1.4pt]
			\rowcolor{gray!15} \multicolumn{11}{l}{\textit{Baseline}} \\
			\raisebox{-0.5ex}{Latxa-Llama-3.1-8B} & 92.89 \raisebox{-1.25ex}{\hspace{0.1em}{\scriptsize 91.11}} & 67.16 & 73.69 \raisebox{-1.25ex}{\hspace{0.1em}{\scriptsize 69.69}} & 64.52 & 64.63 & 89.08 & 72.45 & 69.08 & 66.82 & 66.95 \\
			\midrule[1.4pt]
			\rowcolor{gray!15} \multicolumn{11}{l}{\textit{Continued Pre-trained} Models} \\
			Berria & 92.97 \raisebox{-1.25ex}{\hspace{0.1em}{\scriptsize 93.28}} & 63.02 & 76.49 \raisebox{-1.25ex}{\hspace{0.1em}{\scriptsize 75.33}} & 68.32 & 63.37 & 89.68 & 70.50 & 72.62 & 68.40 & 66.69 \\
			
			BOPV & 92.94 \raisebox{-1.25ex}{\hspace{0.1em}{\scriptsize 92.22}} & 60.65 & 75.39 \raisebox{-1.25ex}{\hspace{0.1em}{\scriptsize 72.57}} & 64.33 & 63.41 & 89.43 & 70.80 & 72.18 & 68.03 & 65.99 \\
			
			Institutional & 93.11 \raisebox{-1.25ex}{\hspace{0.1em}{\scriptsize 92.50}} & 59.14 & 75.26 \raisebox{-1.25ex}{\hspace{0.1em}{\scriptsize 74.41}} & 65.92 & 63.12 & 90.40 & 71.13 & 71.46 & 67.64 & 66.83 \\
			
			\hdashline[1pt/3pt]
			
			Chimicron & 88.75 \raisebox{-1.25ex}{\hspace{0.1em}{\scriptsize 87.78}} & 59.36 & 70.31 \raisebox{-1.25ex}{\hspace{0.1em}{\scriptsize 66.14}} & 64.04 & 59.21 & 87.13 & 71.42 & 68.91 & 65.23 & 65.93 \\
			
			EHkirola & 88.74 \raisebox{-1.25ex}{\hspace{0.1em}{\scriptsize 87.72}} & 61.24 & 72.33 \raisebox{-1.25ex}{\hspace{0.1em}{\scriptsize 66.40}} & 64.15 & 62.33 & 87.65 & 67.20 & 68.26 & 63.59 & 65.76 \\
			
			Tweets & 93.07 \raisebox{-1.25ex}{\hspace{0.1em}{\scriptsize 92.44}} & 59.75 & 71.97 \raisebox{-1.25ex}{\hspace{0.1em}{\scriptsize 68.77}} & 60.45 & 62.08 & 90.16 & 71.53 & 69.60 & 66.71 & 66.28 \\
			\bottomrule[1.5pt]
		\end{tabular}%
	}
\caption{Performance metrics of continued pre-trained models regarding \textit{generative} (GEN) and \textit{discriminative} (DISC) linguistic competence. GEN scores are derived from the \textit{Instruction Probability Measurements} judgment method, with corresponding \textit{Direct Probability Measurements} reported as secondary values (shown as subscripts) for \texttt{Base} models only. DISC scores are computed based on \textit{A/B Multiple-Choice} evaluations. Mean scores across all general-purpose benchmarks are also reported.}
	\label{tab:curriculum_results}
\end{table*}

} 

\newpage

\begin{table}[H]
  \section{Overview of Linguistic Minimal Pair Benchmarks}
  \label{appendix:benchmarks}
  \centering
  \tiny
  \renewcommand{\arraystretch}{1.15}
  \begin{tabularx}{\textwidth}{@{} c c c >{\centering\arraybackslash}X @{}}
    \toprule
    \textbf{Benchmark} & \textbf{Language} & \textbf{Size} & \textbf{Method} \\
    \midrule
    \benchmark{BLiMP}{warstadt-etal-2020-blimp-benchmark} & English & 67k & Dictionary \& templates \\
    \addlinespace
    \benchmark{SyntaxGym}{gauthier-etal-2020-syntaxgym} & English & \multirow{3}{*}{—} & \multirow{3}{*}{Online platform for evaluation} \\
    \benchmark{SyntaxGymES}{perez-mayos-etal-2021-assessing} & Spanish & & \\
    \benchmark{SyntaxGymFR}{bladier-etal-2026-syntaxgym} & French & & \\
    \addlinespace
    \benchmark{CLAMPS}{mueller-etal-2020-cross}
      & \multiline{English \\ French \\ German \\ Hebrew \\ Russian}
      & \multiline{51.8k \\ 49.3k \\ 47.8k \\ 40.8k \\ 40.1k}
      & Templates \\
    \addlinespace
    \benchmark{Zorro}{huebner-etal-2021-babyberta} & English & 26k & Dictionary \& templates \\
    \benchmark{DistilLingEval}{vamvas-sennrich-2021-limits} & German & 82.7k & Machine-generated \\
    \benchmark{DaLAJ 1.0}{volodina-etal-2021-dalaj} & Swedish & 9.56k & L2 corpus error extraction \\
    \benchmark{CLiMP}{xiang-etal-2021-climp} & Chinese & 16k & Translation \& templates \\
    \benchmark{SLING}{song-etal-2022-sling} & Chinese & 38k & Treebank \& templates \\
    \benchmark{—}{alrajhi-etal-2022-assessing} & Arabic & 3k & Manually generated \\
    \benchmark{JBLiMP}{someya-oseki-2023-jblimp} & Japanese & 331 & Journal articles on syntax \\
    \benchmark{NoCoLA$_\text{zero}$}{jentoft-samuel-2023-nocola} & Norwegian & 99.1k & L2 corpus error extraction \\
    \benchmark{RuBLiMP}{taktasheva-etal-2024-rublimp} & Russian & 45k & Open text corpora, rules, automatic UD annotation \& pretraining data detection \\
    \benchmark{BL2MP}{urbizu-etal-2024-well} & Basque & 1.8k & L2 corpus error extraction \\
    \addlinespace
    \benchmark{LINDSEA}{susanto-etal-2025-sea}
      & \multiline{Indonesian \\ Tamil} & \multiline{380 \\ 200} & Manually generated \\
    \addlinespace
    \benchmark{BLiMP-NL}{suijkerbuijk-etal-2025-blimp} & Dutch & 8.4k & Manually \& LLM-generated \\
    \benchmark{—}{Pestel_Bloem_Alhama_2025} & Standard Dutch & 500 & Manually \& LLM-generated \\
    \addlinespace
    \benchmark{—}{kryvosheieva-levy-2025-controlled}
      & \multiline{Basque \\ Hindi \\ Swahili} & \multiline{1k \\ 1k \\ 1k} & Dictionary \& templates \\
    \addlinespace
    \benchmark{HeCLiMP}{gelboim-sulem-2025-tafberta} & Hebrew & 13.9k & Child-directed speech \& templates \\
    \benchmark{—}{jain-vaidya-2025-benchmark} & Hindi & 224 & Manually generated \\
    \benchmark{KBLiMP}{song-etal-2025-kblimp} & Korean & 1k & Linguistics literature \& manually generated \\
    \benchmark{TurBLiMP}{basar-etal-2025-turblimp} & Turkish & 16k & Manually \& LLM-generated \\
    \benchmark{—}{armannsson-etal-2025-icelandic} & Icelandic & 1.16k & Manually generated \\
    \benchmark{BLiMP-IT}{barbini-etal-2025-blimp} & Italian & 2.89k & Dictionary \& templates \\
    \benchmark{BLiSS 1.0}{gao-etal-2025-bliss} & English & 1.5M & L2 corpus error extraction \\
    \benchmark{ZhoBLiMP}{10.1162/TACL.a.648} & Chinese & 35k & Dictionary \& templates \\
    \benchmark{UrBLiMP}{adeeba-etal-2026-urblimp} & Urdu & 5.69k & Treebank rules \\
    \benchmark{MultiBLiMP 1.0}{jumelet-etal-2026-multiblimp} & 101 languages & 128k & UD Treebank \& UniMorph \\
    \benchmark{QFrBLiMP}{beauchemin-etal-2026-qfrblimp} & Quebec French & 1.7k & Manually generated \\
    \benchmark{—}{gallagher-heyer-2026-targeted} & Georgian & 370 & UD Treebank \\
    \benchmark{—}{jakubauskaite-alhama-2026-evaluating} & Lithuanian & 305 & Manually \& LLM-generated \\
    \benchmark{Irish-BLiMP}{mcgiff-etal-2026-irish} & Irish & 1k & Books \& manually crafted \\
    \benchmark{DaLA}{barmina-etal-2026-dala} & Danish & 3.3k & UD Treebank \& corruptions \\
    \benchmark{Swe-BLiMP}{sjons-etal-2026-swedish} & Swedish & 2.5k & Manually \& LLM-generated \\
    \benchmark{BLiMP-RO}{popa2026blimprobenchmarklinguisticminimal} & Romanian & 6.4k & Manually \& LLM-generated \\
    \benchmark{TatBLiMP}{saetov2026tatblimpbenchmarklinguisticminimal} & Tatar & 1.2k & Manually generated \& rules \\
    \addlinespace
    \benchmark{MALINDO}{NomotoEtAl26}
      & \multiline{Malay \\ Indonesian} & \multiline{174 \\ 189} & Linguistics literature \& translation \\
    \addlinespace
    \benchmark{BLiMPPI}{güven2026blimppibenchmarklinguisticminimal} & 33 languages & 12.9k & UD Treebank \& rules \\
    \bottomrule
  \end{tabularx}
  \caption{Comparison of benchmarks of linguistic minimal pairs across different languages. Adapted and expanded from \citet{taktasheva-etal-2024-rublimp}.}
  \label{tab:minimal-pair-benchmarks}
\end{table}

\end{document}